\RequirePackage{fix-cm}
\documentclass{jingdong}
\usepackage[utf8]{inputenc}
\usepackage[T1]{fontenc}

\usepackage{amsfonts}
\usepackage{amsmath}
\usepackage{amssymb}
\usepackage{dsfont}
\usepackage{algorithm}
\usepackage{algpseudocode}
\usepackage{booktabs}
\usepackage{tabularx}
\usepackage{colortbl}
\usepackage{xcolor}
\usepackage{enumitem}
\usepackage{inconsolata}
\usepackage{listings}
\usepackage{nicefrac}
\usepackage{siunitx}
\usepackage{url}
\usepackage{xspace}
\usepackage{wrapfig}

\crefformat{section}{\S#2#1#3}
\Crefformat{section}{\S#2#1#3}
\crefmultiformat{section}{\S#2#1#3}{ and \S#2#1#3}{, \S#2#1#3}{ and \S#2#1#3}
\Crefmultiformat{section}{\S#2#1#3}{ and \S#2#1#3}{, \S#2#1#3}{ and \S#2#1#3}
\crefrangeformat{section}{\S#3#1#4 to \S#5#2#6}
\Crefrangeformat{section}{\S#3#1#4 to \S#5#2#6}

\definecolor{templatekeyword}{HTML}{E1251B}
\definecolor{templatestring}{HTML}{0B7A75}
\definecolor{templatecomment}{HTML}{6B7280}
\definecolor{templatecodebg}{HTML}{F7F7F8}
\definecolor{tableink}{HTML}{282322}
\definecolor{tablemuted}{HTML}{706765}
\definecolor{tableclay}{HTML}{B7483D}
\definecolor{tablepaper}{HTML}{F5F0ED}
\definecolor{tablefocus}{HTML}{F9EAE7}
\definecolor{tableline}{HTML}{D9CFCC}

\lstdefinestyle{templatecode}{
  basicstyle=\ttfamily\small,
  columns=fullflexible,
  backgroundcolor=\color{templatecodebg},
  frame=single,
  rulecolor=\color{black!15},
  numberstyle=\tiny\color{gray},
  keywordstyle=\color{templatekeyword},
  commentstyle=\color{templatecomment},
  stringstyle=\color{templatestring},
  showstringspaces=false,
  tabsize=2,
  breaklines=true,
  breakatwhitespace=true,
  captionpos=b,
  xleftmargin=3.4pt,
  xrightmargin=3.4pt
}

\usepackage{xfp}
\usepackage{tabularx}
\usepackage{enumitem}
\usepackage{inconsolata}
\usepackage{float}

\crefformat{section}{\S#2#1#3}
\Crefformat{section}{\S#2#1#3}
\crefmultiformat{section}{\S#2#1#3}{ and \S#2#1#3}{, \S#2#1#3}{ and \S#2#1#3}
\Crefmultiformat{section}{\S#2#1#3}{ and \S#2#1#3}{, \S#2#1#3}{ and \S#2#1#3}

\newcommand{\TODO}[1]{\textbf{\color{red}[TODO: #1]}}

\usepackage{xspace}
\usepackage{booktabs}
\usepackage{placeins}
\usepackage{needspace}
\usepackage{adjustbox}
\usepackage{array}
\usepackage{multirow}
\usepackage{amsmath,amssymb}
\usepackage{graphicx}
\usepackage{colortbl}
\usepackage{bm}
\DeclareMathOperator*{\argmax}{arg\,max}

\definecolor{plannerblue}{HTML}{0072B2}
\definecolor{plannertint}{HTML}{DCEAF5}
\definecolor{decisionorange}{HTML}{E69F00}
\definecolor{decisiontint}{HTML}{FCEFD2}
\definecolor{runtimegreen}{HTML}{009E73}
\definecolor{runtimetint}{HTML}{D5F0E7}
\definecolor{streamgray}{HTML}{6E6E6E}
\definecolor{baselinepurple}{HTML}{CC79A7}
\definecolor{errorvermillion}{HTML}{D55E00}
\definecolor{oursgray}{HTML}{E2E2E2}
\definecolor{tabA}{HTML}{EEF2F8}\definecolor{tabAm}{HTML}{DCE4F0}
\definecolor{tabB}{HTML}{EEF5EF}\definecolor{tabBm}{HTML}{DAEADD}
\definecolor{tabC}{HTML}{F8F3EA}\definecolor{tabCm}{HTML}{EEE3CF}
\definecolor{tabD}{HTML}{F7EFF2}\definecolor{tabDm}{HTML}{EBDCE2}
\definecolor{tabAll}{HTML}{E8E8E8}
\newcolumntype{A}{>{\columncolor{tabA}}c}\newcolumntype{E}{>{\columncolor{tabAm}}c}
\newcolumntype{B}{>{\columncolor{tabB}}c}\newcolumntype{F}{>{\columncolor{tabBm}}c}
\newcolumntype{C}{>{\columncolor{tabC}}c}\newcolumntype{H}{>{\columncolor{tabCm}}c}
\newcolumntype{D}{>{\columncolor{tabD}}c}\newcolumntype{I}{>{\columncolor{tabDm}}c}
\newcolumntype{G}{>{\columncolor{tabAll}}c}
\newcolumntype{Y}{>{\centering\arraybackslash}X}
\newcolumntype{R}{>{\raggedleft\arraybackslash}X}
\newcolumntype{Z}[1]{>{\columncolor{#1}\centering\arraybackslash}X}
\newcommand{\wrapneed}[1]{\Needspace{#1\textheight}}
\newcommand{\oursrow}{\rowcolor{oursgray}}
\newcommand{\oursrowlight}{\rowcolor{oursgray!55}}   

\newcommand{\sdm}{StreamDecision\xspace}          
\newcommand{\sdbench}{StreamD-Bench\xspace}       
\newcommand{\sdharness}{StreamD-Harness\xspace}   

\input{generated/results}

\newcommand{\IPIWindow}{30.78 & 41.00 & 26.23}

\newcommand{\IBLongPollTasks}{79.20 & 77.62 & 40.66 & 42.83 & 25.38 & 60.12 & \IBLongPollTotal}

\newcommand{\IBVTMatchedTasks}{87.99 & 85.61 & 46.46 & 48.31 & 30.77 & 60.89 & \IBVTMatchedTotal}

\newcommand{\IBVTMatchedTotal}{\res{ib.full.official.h55-ml12}}
\newcommand{\IBLongPollTotal}{51.96}
\newcommand{\IBPrimaryGain}{5.91}

\newcommand{\IBPrimaryCI}{[3.82, 8.05]}

\newcommand{\IBMatchedShortTotal}{49.94}
\newcommand{\IBMatchedShortTasks}{78.99 & 68.70 & 42.78 & 40.58 & 24.39 & 59.80 & \IBMatchedShortTotal}

\newcommand{\SDBMatchedRows}{%
  \sdm{} & Full prefix & 0.933 & 0.947 & 0.623 & 0.697 & 0.893 & 0.592 & 0.942 & 0.720 & 0.826 & 0.915 & 0.898 \\
  \sdm{} & Last 16 & 0.930 & 0.949 & 0.609 & 0.667 & 0.888 & 0.530 & 0.935 & 0.637 & 0.523 & 0.520 & 0.903 \\
  \addlinespace[2pt] Qwen3.6 base & Full prefix & 0.853 & 0.770 & 0.248 & 0.521 & 0.678 & 0.300 & 0.806 & 0.502 & 0.675 & 0.728 & 0.902 \\
  Qwen3.6 base & Last 16 & 0.861 & 0.799 & 0.266 & 0.552 & 0.688 & 0.299 & 0.831 & 0.492 & 0.580 & 0.562 & 0.919 \\
}

\newcommand{\SDBDeadlineOriginalRows}{%
\oursrow \sdm{} & Full prefix & \textbf{59.2} & \textbf{58.9} & 0.690 \\
Qwen3.6 base & Full prefix & 30.0 & 30.0 & 0.595 \\
D3-Turbo v1.1 & Last 16 & 33.7 & 33.7 & 0.798 \\
D3 Ultra & Last 16 & 29.5 & 29.5 & 0.794 \\
D3 Mini & Last 16 & 20.9 & 20.9 & \textbf{0.275} \\
Clef-Flash & Last 16 & 12.5 & 12.5 & 0.730 \\
VideoJev & Last 16 & 33.9 & 33.9 & 0.295 \\
OneJev & Last 16 & 30.3 & 30.2 & 0.704 \\
}

\newcommand{\BackfillIPITauRows}{%
0.55 & 31.03 & 40.68 & 25.25 & \res{ipibench.mean3.evidence-window.h55-tau55} \\
0.60 & 29.48 & 38.93 & 25.45 & \res{ipibench.mean3.evidence-window.h55-tau60} \\
0.65 & 28.34 & 36.90 & 24.16 & \res{ipibench.mean3.evidence-window.h55-tau65} \\
0.70 & 26.08 & 34.67 & 23.49 & \res{ipibench.mean3.evidence-window.h55-tau70} \\
0.75 & 25.84 & 30.05 & 23.94 & \res{ipibench.mean3.evidence-window.h55-tau75} \\
0.80 & 23.65 & 27.36 & 22.20 & \res{ipibench.mean3.evidence-window.h55-tau80} \\
0.85 & 20.00 & 22.09 & 19.45 & \res{ipibench.mean3.evidence-window.h55-tau85} \\
}

\newcommand{\BackfillFPSRows}{%
0.5 & 72.67 & 86.48 & 87.79 \\
1.0 & 73.57 & 87.00 & 88.81 \\
2.0 & 73.40 & 87.00 & 89.24 \\
4.0 & 73.25 & 87.28 & 89.24 \\
}

\newcommand{\BackfillOracleRows}{%
L0 & Recorded system & 56.79 \\
L1 & Oracle readings at recorded ticks; plans and install times fixed & 78.23 \\
L2 & Read at every 1 fps tick after installation & 79.11 \\
L3 & Install recorded plans when the request is revealed & 80.70 \\
L4 & Repair failed compilation & 81.27 \\
L4u & Repair unmappable plans & 81.41 \\
L5 & Replace all plans with canonical reference plans & 83.68 \\
L6 & Emit the reference answer at the first event tick; retain service latency & 86.53 \\
L7 & Remove service and delivery latency & 87.95 \\
L8 & Emit the reference answer at its annotated time & 89.88 \\
}

\newcommand{\SDBGeneralizationRows}{%
  Paraphrase & \sdm{} & 0.929 & 0.940 & 0.579 & 0.690 & 0.887 & 0.600 & 0.939 & 0.712 & 0.843 & 0.919 & 0.877 & 0.811 \\
  Paraphrase & Qwen3.6 base & 0.847 & 0.730 & 0.204 & 0.507 & 0.668 & 0.284 & 0.825 & 0.542 & 0.676 & 0.768 & 0.862 & 0.628 \\
  Paraphrase & D3-Turbo & 0.869 & 0.823 & 0.355 & 0.615 & 0.721 & 0.342 & 0.840 & 0.554 & 0.586 & 0.555 & 0.706 & 0.633 \\
  Paraphrase & Clef-Flash & 0.872 & 0.782 & 0.296 & 0.576 & 0.716 & 0.114 & 0.842 & 0.502 & 0.593 & 0.520 & 0.888 & 0.609 \\
  Paraphrase & VideoJev & 0.835 & 0.752 & 0.212 & 0.496 & 0.618 & 0.341 & 0.812 & 0.481 & 0.541 & 0.490 & 0.722 & 0.573 \\
  Unseen templates & \sdm{} & 0.933 & 0.943 & 0.623 & 0.672 & 0.913 & 0.592 & 0.942 & 0.727 & 0.826 & 0.922 & 0.892 & 0.817 \\
  Unseen templates & Qwen3.6 base & 0.862 & 0.766 & 0.248 & 0.503 & 0.703 & 0.300 & 0.806 & 0.508 & 0.675 & 0.731 & 0.871 & 0.634 \\
  Unseen templates & D3-Turbo & 0.871 & 0.868 & 0.407 & 0.606 & 0.773 & 0.337 & 0.862 & 0.580 & 0.591 & 0.513 & 0.711 & 0.647 \\
  Unseen templates & Clef-Flash & 0.890 & 0.820 & 0.312 & 0.593 & 0.770 & 0.125 & 0.833 & 0.482 & 0.593 & 0.484 & 0.922 & 0.620 \\
  Unseen templates & VideoJev & 0.850 & 0.788 & 0.224 & 0.507 & 0.619 & 0.339 & 0.803 & 0.426 & 0.551 & 0.446 & 0.663 & 0.565 \\
  Held-out sources & \sdm{} & 0.784 & 0.869 & 0.339 & 0.444 & 0.805 & 0.565 & 0.871 & 0.550 & 0.689 & 0.893 & 0.849 & 0.696 \\
  Held-out sources & Qwen3.6 base & 0.692 & 0.638 & 0.119 & 0.432 & 0.609 & 0.374 & 0.685 & 0.337 & 0.602 & 0.693 & 0.906 & 0.553 \\
  Held-out sources & D3-Turbo & 0.724 & 0.771 & 0.248 & 0.503 & 0.657 & 0.287 & 0.761 & 0.432 & 0.543 & 0.546 & 0.563 & 0.549 \\
  Held-out sources & D3-Turbo (full prefix) & 0.715 & 0.734 & 0.202 & 0.530 & 0.694 & 0.418 & 0.749 & 0.410 & 0.727 & 0.824 & 0.558 & 0.596 \\
  Held-out sources & Clef-Flash & 0.750 & 0.744 & 0.220 & 0.479 & 0.692 & 0.211 & 0.747 & 0.394 & 0.575 & 0.498 & 0.879 & 0.563 \\
  Held-out sources & Clef-Flash (full prefix) & 0.738 & 0.706 & 0.193 & 0.482 & 0.703 & 0.244 & 0.726 & 0.384 & 0.673 & 0.561 & 0.863 & 0.570 \\
  Held-out sources & VideoJev & 0.704 & 0.721 & 0.174 & 0.438 & 0.538 & 0.281 & 0.696 & 0.269 & 0.536 & 0.431 & 0.633 & 0.493 \\
  Held-out sources & VideoJev (full prefix) & 0.680 & 0.658 & 0.128 & 0.444 & 0.526 & 0.400 & 0.685 & 0.229 & 0.637 & 0.920 & 0.617 & 0.539 \\
  Held-out sources & Uniform & 0.500 & 0.500 & 0.000 & 0.127 & 0.500 & 0.000 & 0.500 & 0.243 & 0.246 & 0.500 & 0.000 & 0.283 \\
  Full-prefix baselines & \sdm{} & 0.933 & 0.947 & 0.623 & 0.697 & 0.893 & 0.592 & 0.942 & 0.720 & 0.826 & 0.915 & 0.898 & 0.817 \\
  Full-prefix baselines & Qwen3.6 base & 0.853 & 0.770 & 0.248 & 0.521 & 0.678 & 0.300 & 0.806 & 0.502 & 0.675 & 0.728 & 0.902 & 0.635 \\
  Full-prefix baselines & D3-Turbo (full prefix) & 0.872 & 0.864 & 0.415 & 0.636 & 0.729 & 0.347 & 0.854 & 0.596 & 0.784 & 0.819 & 0.723 & 0.695 \\
  Full-prefix baselines & Clef-Flash (full prefix) & 0.875 & 0.788 & 0.304 & 0.548 & 0.723 & 0.125 & 0.808 & 0.501 & 0.673 & 0.668 & 0.902 & 0.629 \\
  Full-prefix baselines & VideoJev (full prefix) & 0.835 & 0.733 & 0.212 & 0.488 & 0.601 & 0.361 & 0.779 & 0.438 & 0.682 & 0.899 & 0.710 & 0.612 \\
}

\newcommand{\SDBBySourceRows}{%
  perceptiontest & 1966 & 18648 & 10 & 0.839 & 0.665 & 0.683 & 0.637 & 0.586 & 0.293 \\
  coin & 1630 & 27753 & 9 & 0.836 & 0.682 & 0.662 & 0.673 & 0.609 & 0.341 \\
  epic & 683 & 8102 & 9 & 0.818 & 0.651 & 0.631 & 0.613 & 0.538 & 0.271 \\
  ego4d\_mq & 266 & 4863 & 5 & 0.891 & 0.795 & 0.818 & 0.818 & 0.777 & 0.348 \\
  repcount & 112 & 1684 & 1 & 0.638 & 0.226 & 0.286 & 0.079 & 0.277 & 0.000 \\
  goalstep & 109 & 5964 & 2 & 0.605 & 0.424 & 0.485 & 0.495 & 0.442 & 0.204 \\
  qvh & 88 & 1969 & 1 & 0.977 & 0.816 & 0.871 & 0.872 & 0.807 & 0.500 \\
  anet & 66 & 484 & 1 & 0.802 & 0.643 & 0.587 & 0.593 & 0.541 & 0.219 \\
  lasot & 19 & 459 & 2 & 0.841 & 0.676 & 0.785 & 0.715 & 0.563 & 0.500 \\
  All (11 tasks) & 4939 & 69926 & 11 & 0.817 & 0.635 & 0.647 & 0.619 & 0.572 & 0.283 \\
}

\newcommand{\SDBTaskLabels}{C1 & C2 & C3 & C4 & M1 & M2 & M3 & H1 & H2 & R1 & R2}
\newcommand{\SDBTaskShortLabels}{Onset & Persist. & Action & Multi-state & Recur. & Count & Gating & Order & Recall & Abstain & Hard neg.}

\makeatletter
\newcommand{\roundone}[1]{\fpeval{trunc(round((#1)*10,0)/10,0)}.\fpeval{round((#1)*10,0)-10*trunc(round((#1)*10,0)/10,0)}}
\newcommand{\resr}[1]{\@ifundefined{res@#1}{\textbf{??#1}}{\roundone{\@nameuse{res@#1}}}}
\newcommand{\resv}[1]{\@nameuse{res@#1}}   
\newcommand{\dlt}[2]{\textsubscript{\ifx-#1\textcolor{red!70!black}{$-$#2}\else\textcolor{green!40!black}{$+$#2}\fi}}   
\makeatother
\newcommand{\IBMainVal}{\resv{ib.full.official.h55-base}}
\newcommand{\IBStrongestProactiveVal}{\resv{ib.full.official.wall.mmduet2-3b-native}}  
\newcommand{\IPIMainVal}{((\resv{ipibench.pm.evidence-window.h55-base}+\resv{ipibench.ptm.evidence-window.h55-base}+\resv{ipibench.irp.evidence-window.h55-base})/3)}
\newcommand{\LPBMainKey}{liveprobench.full.avg.1fps.system-vt6t50-cov55}
\newcommand{\sddata}{StreamD-340K\xspace}  

\newcommand{\figorplaceholder}[2]{\IfFileExists{#1.pdf}{\includegraphics[width=\linewidth]{#1}}{\fbox{\parbox[c][#2][c]{0.95\linewidth}{\centering\TODO{\detokenize{#1}.pdf not yet exported}}}}}
\newcommand{\SDBAtomIDs}{C1 & C2 & C3 & C4 & M1 & M2 & M3 & H1 & H2 & R1 & R2}
\newcommand{\SDBAtomLabels}{Onset & Persist. & Action discr. & Multi-state & Recur. & Count & Gating & Order & Recall & Abstain & Hard neg.}

\renewcommand{\topfraction}{0.95}

\renewcommand{\textfraction}{0.03}
\renewcommand{\floatpagefraction}{0.85}
\newcommand{\projectpagefont}{\fontsize{10}{12}\selectfont}
\newcommand\projectpagelist{}
\newcommand{\projectpage}[1]{\def\projectpagelist{{\projectpagefont Project Page: \url{#1}}}}

\renewcommand{\mymaketitle}{%
  {\setlength{\parskip}{0pt}\centering\nohyphens
    {\color{jingdongred}\hrule height 0.5pt}\vskip 2mm
    {\titlelist\par}
    \vskip 2mm{\color{jingdongred}\hrule height 0.5pt}
    \vskip 2mm{\authorfont\authorlist\par}
    \ifdefempty{\affiliationlist}{}{\vskip 2mm{\affiliationfont\affiliationlist}\ifdefempty{\contributionlist}{}{\quad\contributionlist}\par}
    \ifdefempty{\projectpagelist}{}{\vskip 2mm{\projectpagelist}\par}
  }
  \vskip 3mm
  \begin{tcolorbox}[enhanced,colback=white,colframe=jingdongbg,boxrule=0.5pt,
    arc=2.5mm,left=5mm,right=5mm,top=2mm,bottom=2mm,before skip=0pt,after skip=0pt]
    \setlength{\parindent}{0pt}\setlength{\parskip}{0pt}
    {\centering\beginabstract}\vskip 2mm
    \abstractlist\par
    \ifdefempty{\checkdatalist}{}{\vskip 2mm\checkdatalist\par}
  \end{tcolorbox}
  \thispagestyle{firststyle}
}
\renewcommand{\maketitle}{\mymaketitle\vskip 2mm}

\renewcommand{\titlefont}{\sffamily\fontsize{16}{19}\selectfont}
\title{Typed Streaming Decisions for\\Proactive Video Interaction}
\renewcommand{\authorfont}{\fontsize{9.5}{11.5}\selectfont}
\author[1,*]{Yifei Li}
\author[2,*]{Pengyiang Liu}
\author[3]{Dingyu Yao}
\author[4]{Yuhan Zhu}
\author[4]{Xiangyu Zeng}
\author[5,\dagger]{Qingyi Si}
\author[3]{Chenxu Yang}
\author[3]{Junhao Zhou}
\author[4,5]{Jun Zhang}
\author[6]{Tianyu Zhang}
\author[2]{Zhuoxuan Li}
\author[2]{Yiyi Wang}
\author[2]{Qi Fu}
\author[2]{He Tianyang}
\author[2]{Canyu Li}
\author[5]{Nan Duan}
\author[5]{Jiaqi Wang}
\affiliation[1]{THU}
\affiliation[2]{BUAA}
\affiliation[3]{CAS}
\affiliation[4]{NJU}
\affiliation[5]{JD}
\affiliation[6]{USTC}
\contribution[*]{Equal contribution}
\contribution[\dagger]{Project Leader}
\projectpage{https://joeleelyf.github.io/StreamDecision/}
\abstract{
Proactive requests such as ``tell me at every new cup lift'' ask a streaming video assistant to decide when to respond.
Polling an offline video model re-encodes the video for every request at every check. Speak-or-wait triggers couple event recognition with reporting decisions, so requests with different reporting rules cannot share recognition results and require separate inference.
We observe that such requests can be served by closed questions with explicit rules over their evolving answers: ``Is a cup being lifted?'' supports reporting the first lift, every lift, or a count.
We introduce \textbf{\sdm}, a family of streaming decision models. Given the video so far and a closed question, \sdm returns in one forward pass a probability for each candidate answer, such as \emph{lifted} or \emph{resting}; we call this distribution a typed decision.
Trained on \textbf{\sddata}, which asks each question at many cutoffs along a stream, the models follow how answers change as events begin, recur, and end.
Each frame is encoded once into a shared cache that concurrent questions read without modification.
\textbf{\sdharness} compiles each request into questions and rules, and \textbf{\sdbench} evaluates atomic streaming decisions.
With a 27B planner, \sdharness scores \roundone{\IBMainVal} on InteractionBench and leads every evaluated proactive model there and on IPIBench; with the planner, workload, and GPU budget fixed, it outperforms polling the same planner by \roundone{\IBPrimaryGain} points.
With a 2B decision model and an 8B planner, it still exceeds every evaluated proactive model on InteractionBench by \roundone{\resv{ib.full.official.sys8b-2b-cur}-\IBStrongestProactiveVal} points.
Models, data, and code will be released.
}

\newcommand{\maketitlesupplementary}{%
  {\setlength{\parskip}{0pt}\centering\nohyphens
    {\color{jingdongred}\hrule height 0.5pt}\vskip 2mm
    {\sffamily\fontsize{16}{19}\selectfont Supplementary Material\par}
    \vskip 2mm{\color{jingdongred}\hrule height 0.5pt}
  }
  \vskip 4mm
}

\begin{document}
\maketitle
\begin{figure}[H]
\centering
\includegraphics[width=0.9\textwidth]{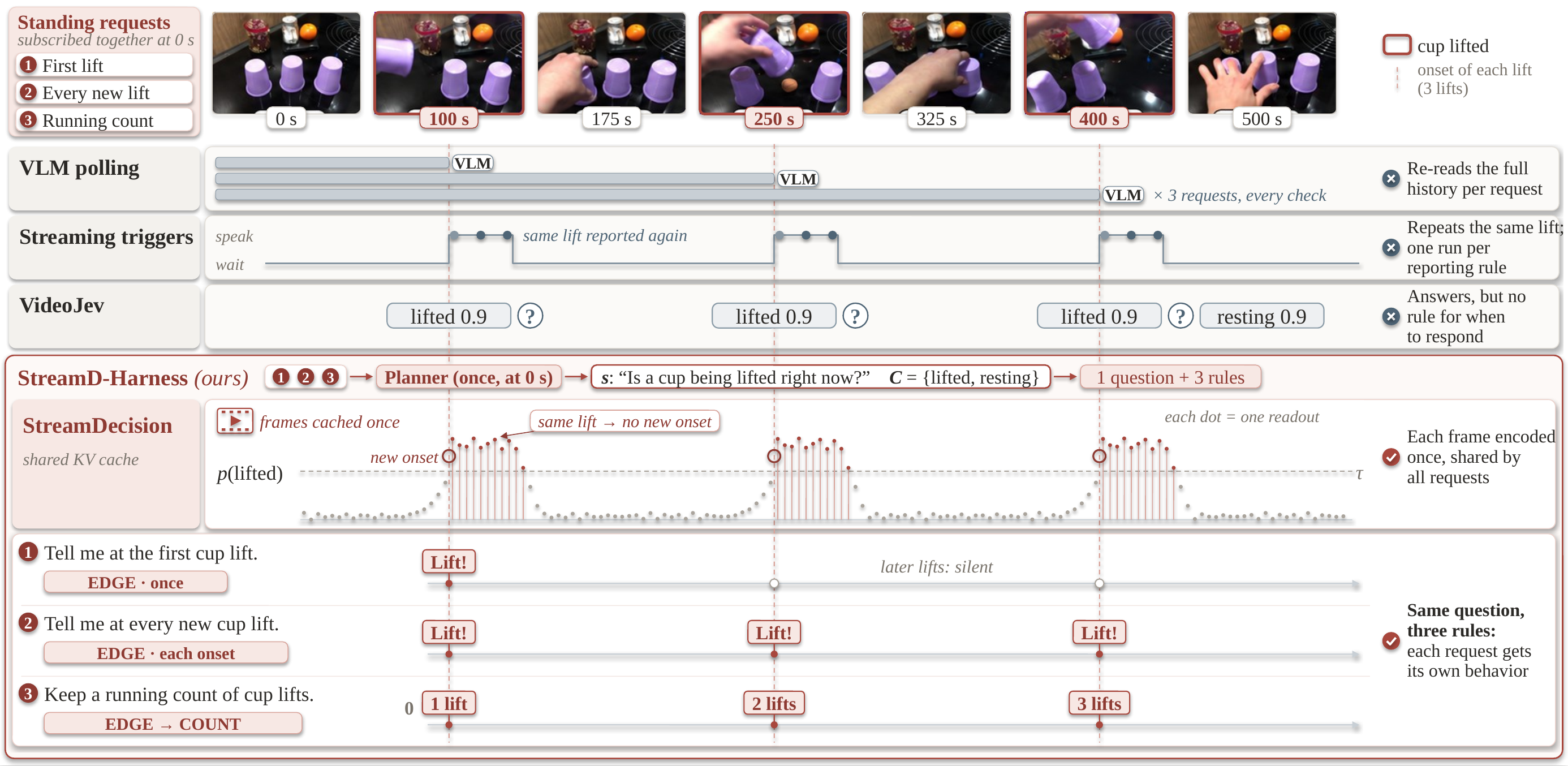}

\caption{\textbf{One question, three response rules.} Each baseline (top) misses part of the task: polling re-encodes video per request, a trigger can repeat alerts during a lift, and VideoJev~\cite{zhu2026videojev} has scores but no response rule. \sdharness (bottom) serves all three requests with one closed question and three rules.}
\label{fig:teaser}
\end{figure}

\clearpage
\section{Introduction}
\label{sec:intro}

Streaming video assistants watch live video with a user, as in live-stream companionship or home monitoring.
Questions about what has been seen so far can be answered by an offline video model that reads the video up to the moment of asking~\cite{li2025ovobench}.
A proactive request is different: the assistant has to keep the request in mind and decide whether to respond as each frame arrives.
Consider a person lifting cups on a kitchen counter (\cref{fig:teaser}).
``Tell me at the first cup lift'' calls for one response, ``tell me at every new cup lift'' calls for one response per lift and silence while a cup stays raised, and ``keep a running count of cup lifts'' calls for an updated total at each lift.
To serve these requests, the assistant must notice when the evidence suffices, tell a new lift from one still under way, and do this for several requests at once.

Existing systems decide when to respond in one of two ways.
Polling calls a vision-language model on the recent video at fixed intervals~\cite{song2026interactionbench,zhang2026streamarena}.
Every call re-encodes the video it reads, so under a fixed compute budget, frequent checks compete with longer histories and with additional requests.
Streaming methods instead learn when to speak as frames arrive, through separate decision modules~\cite{qian2025dispider,wang2025streambridge} or control tokens~\cite{chen2024videollmonline,zeng2026onestreamer,yao2026joyai,lu2026aura}.
Their supervision marks when a response is due, so the learned trigger couples event recognition with the reporting rule it was trained for, and a request with a different rule needs its own run.
On InteractionBench, such systems can repeat reports while an event continues and respond to similar events that do not match the request~\cite{song2026interactionbench}.
What is missing is a way to judge events at streaming speed and apply a separate response rule for each concurrent request.

We observe that the three cup requests differ only in their response rules.
The same closed question, “Is a cup being lifted right now?”, serves all three: report the first time its answer turns to lifted, report every time it does, or count these turns and report the total (\cref{fig:teaser}).
In general, we express a proactive request as a few closed questions with explicit candidate answers and apply response rules to how those answers evolve.
We introduce \textbf{\sdm}, a family of streaming decision models from 0.8B to 35B-A3B.
Given the observed video, a closed question, and its candidates, a model returns a typed decision, a probability for each candidate in a single forward pass.

Judging an event while it unfolds requires labels that change along the stream.
We build \textbf{StreamD-340K} from human temporal annotations by asking each question at many cutoffs: before, during, and after an event, and again when it recurs. Each answer is labeled from what the frames observed so far support, rather than from whether a response is due.
Cutoffs whose frames cannot yet answer the question are labeled cannot tell, which teaches the model to abstain when evidence is missing.
The same construction gives \textbf{\sdbench}, which asks closed questions at cutoffs along 4,939 test streams and covers 11 atomic tasks used by proactive requests, including onset, recurrence, counting, temporal order, and abstention.

Because questions only read the video, concurrent requests can share one video state.
Each processed frame is encoded once into a persistent cache, and each question reads it through a short suffix that is never written back, so prefix caching reuses one stream encoding across requests (\cref{fig:decision_model}).
Questions about earlier events can therefore read the cached history rather than only the latest frames: limiting \sdm to the latest 16 frames lowers recall on \sdbench from 0.83 to 0.52.
\textbf{\sdharness} serves live requests on top of this state (\cref{fig:pipeline}; \cref{sec:harness}).
A planner compiles each request once into closed questions and response rules, and a deterministic runtime applies the rules to the probabilities from \sdm, calling the planner only when a response needs open-ended content.

With a 27B planner, \sdharness scores \roundone{\IBMainVal} on InteractionBench and \roundone{\IPIMainVal} on IPIBench, ahead of every evaluated proactive model (at most \roundone{\IBStrongestProactiveVal} and \resr{ipibench.mean3.evidence-window.onestreamer-4b-native}; \cref{tab:main}).
With the planner, workload, and GPU budget held fixed, it outperforms polling the same planner by \roundone{\IBPrimaryGain} points.
Both parts of the design contribute.
Training the decision model adds 4.7 points over its base when both read the latest 16 frames, and one \sdm trajectory serves first-occurrence, every-occurrence, and counting requests for the same event with a third of the model calls (\cref{tab:rule_reuse}).
On \sdbench, \sdm{}-35B-A3B outperforms its base model on 10 of the 11 tasks and nearly doubles counting accuracy. Without the planner, it also leads the compared streaming models on OVO-Bench (\resr{s1.ovo.overall.vt6t50}) and SVCBench (\resr{s1.svcbench.gpa.vt6t50}).
The models also transfer: plugged into the released JoyAI-VL-Interaction, \sdm raises its InteractionBench score from \resr{ib.full.official.joyai-alone} to \resr{ib.full.official.joyai-plugin}, and a 2B model with an 8B planner scores \resr{ib.full.official.sys8b-2b-cur}, above every evaluated proactive model.

\section{Related Work}
\label{sec:related}

\paragraph{Typed Decision Models.}
Typed decision models express tasks as choices over caller-supplied candidates and return probabilities directly to programs~\cite{typesafe2026jev}.
Decision readouts score the available options from language model activations~\cite{bespokelabs2026nimblev4max,fastino2026glide,li2026llmasjev}.
They can be used with frozen models or adapted on supervised decision tasks~\cite{li2026llmasjev,geuter2026innerjev,bespokelabs2026nimblev4max}.
Designs also address computation shared across questions and probability calibration~\cite{cloudflare2026clef,baseten2026mammoth,perplexity2026decider}.
Multimodal extensions carry this interface into image and video understanding~\cite{cloudflare2026clef,d3turbo2026,zhu2026videojev}.
VideoJev, closest to our setting, reuses encoded video context for temporal grounding and multiple-choice QA.
These models score questions over a given video.
\sdm is trained on temporal annotations to answer over successive video prefixes as events unfold, including when the observed frames cannot yet answer.

\paragraph{Streaming Video Understanding.}
Streaming video understanding requires preserving evidence that later queries may need while processing incoming observations~\cite{di2025rekv,zeng2025streamforest,xu2025streamingvlm,yao2026harnessing}.
Prior work compresses visual representations~\cite{ovbench2025,xie2026fluxmem} and manages the video KV cache~\cite{zhang2026hermes,kim2025infinipotv}.
Complementary work maintains retrievable histories through event memories or explicit scene and caption records~\cite{zeng2025streamforest,ma2026responseg1,zeng2026onestreamer}.
Evaluation spans online QA, historical recall, and changing states such as running counts~\cite{lin2024streamingbench,ovbench2025,li2025ovobench,zeng2025streamforest,svcbench2026,li-etal-2026-ovo}.
Rather than compressing visual tokens, \sdm keeps cached states of recent frames and reads them through question suffixes that are never written back.
\sdbench evaluates the candidate judgments needed by monitoring programs at each cutoff.

\paragraph{Proactive Video Interaction.}
Proactive interaction couples streaming perception with deciding when a request calls for a response.
Early systems introduced interleaved video-language modeling and separate activation modules~\cite{chen2024videollmonline,qian2025dispider,wang2025streambridge}.
Subsequent work trains for multi-turn interaction, alerts, and live commentary, including reinforcement learning of when to speak~\cite{lu2026aura,wang2025mmduet2,yan2026proactvl,xia2025streamo}.
Em-Garde derives visual conditions from a query and triggers replies on matching observations~\cite{zheng2026emgarde}, while ProAgent uses StreamingJev to predict silence or response for a separate response model~\cite{proagent2026}.
PACE verifies observed events and records accepted occurrences in a ledger for deduplication and counting~\cite{pace2026}.
Other designs model triggers over a temporal window, track ongoing intents, or schedule model calls with layered memory~\cite{kim2026stride,liu2026streamvibe,provmem2026}.
Recent designs support perception during responses~\cite{wang2026mossvl,cui2026minicpmo} and background task delegation~\cite{yao2026joyai,gander2026}.
Interaction benchmarks assess response quality, timing, and sustained interaction~\cite{song2026interactionbench,ipibench2026,wang2025proactivevideoqa,river2026,liveprobench2026,spotbench2026,omnimmi2025}.
Em-Garde and PACE check visual conditions.
In \sdharness, these checks are closed questions with candidate probabilities, and rules compiled per request decide when to respond, so requests that differ only in their rules share one question.

\section{Problem Formulation}
\label{sec:formulation}
\label{sec:typed_decisions}

At time $t$, a streaming assistant has observed only the frames $x_{\le t}$.
For a closed question $s$ with a finite candidate set $C$, a typed streaming decision is the distribution
\begin{equation}
  p_t = D\!\left(x_{\le t}, s, C\right) \in \Delta(C),
  \label{eq:decision}
\end{equation}
where $\Delta(C)$ is the set of distributions over $C$.
The query time $t$ fixes the evidence cutoff, and the reading becomes available at completion time $r_t$ on the playback clock.
For ``tell me at every new cup lift,'' $s$ asks whether a cup is being lifted right now and $C=\{\text{lifted},\text{resting}\}$; for ``tell me when the water boils,'' $C$ lists the states of the water from a flat surface to a full boil; for a counting request, $C$ contains the possible count values.

A standing request $u$ issued at $t_0$ is served by a program
\begin{equation}
  \begin{aligned}
    P &= \operatorname{Compile}(u,x_{\le t_0})
         =(\mathcal M,\mathcal R,\mathcal U),\\
    \mathcal M &= \{(s_i,C_i)\}_{i=1}^{m}.
  \end{aligned}
  \label{eq:harness_program}
\end{equation}
Here, $\mathcal M$ contains the monitor questions and their candidates, $\mathcal R$ the temporal reducers, and $\mathcal U$ the publication rules, which specify the response text, whether to respond once or on each event, and any conditions on other monitors.
At each processed cutoff $t$, the program reads $p_t^i=D(x_{\le t},s_i,C_i)$ for every monitor and updates its state:
\begin{equation}
  (z_t,\mathcal A_t)
  =\operatorname{Exec}_{P}(z_{t^-},\mathcal L_t).
  \label{eq:harness_execution}
\end{equation}
The state $z_{t^-}$ holds the reducer state and publication history before the update, $\mathcal L_t$ contains the monitor probabilities with their evidence and timing metadata, and $\mathcal A_t$ are the resulting actions.
Because $D$ returns probabilities rather than a response, $\operatorname{Exec}$ can apply a confidence threshold and combine successive answers over time.

Separating questions from rules lets requests that differ only in when to respond share a question.
The three cup requests in \cref{fig:teaser} use the same monitor, ``Is a cup being lifted right now?'': one publishes at the first onset, one at every onset, and one adds each onset to a count and reports it.
A proactive system then needs two parts: a model that returns $p_t$ reliably as frames arrive (\cref{sec:decision_model}) and a runtime that compiles and executes $P$ (\cref{sec:harness}).

\section{StreamDecision}
\label{sec:decision_model}

\begin{figure}[t]
  \centering
  \includegraphics[width=\linewidth]{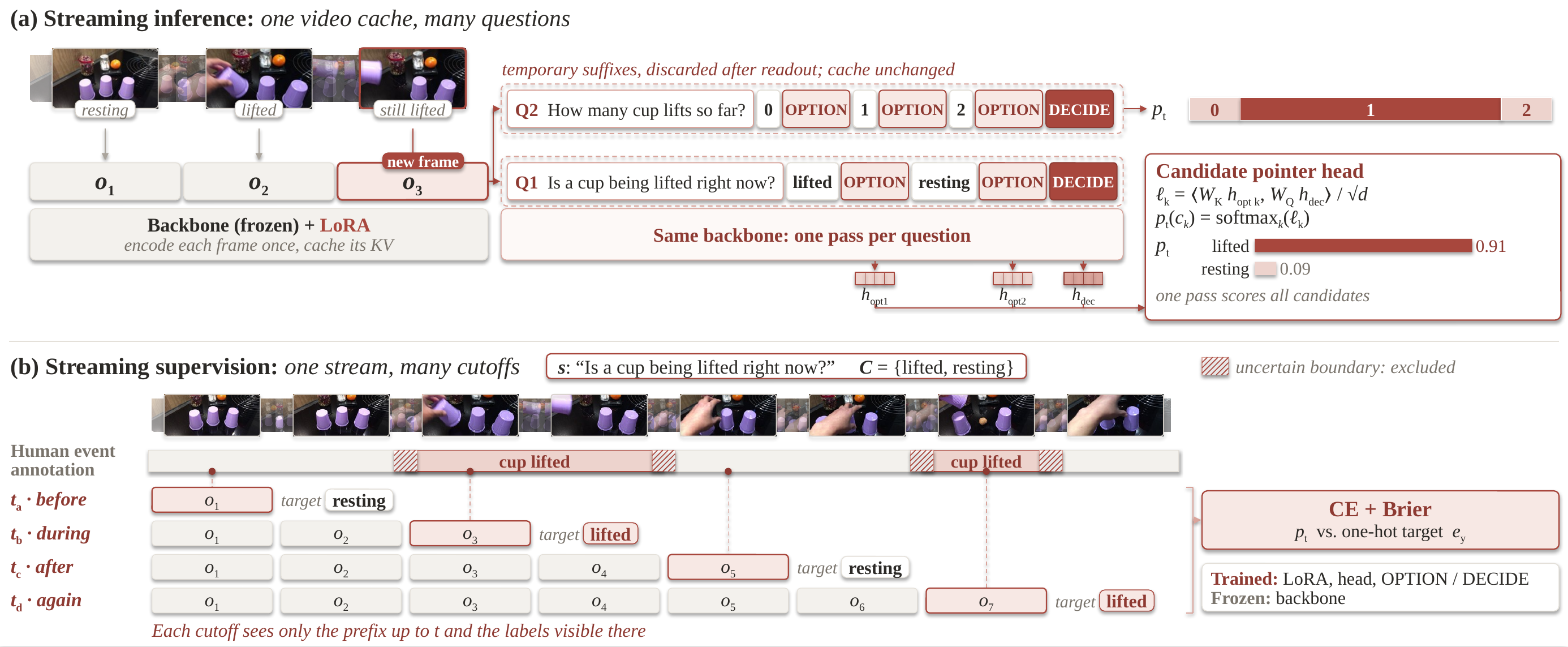}

  \caption{\textbf{StreamDecision.} (a) Each frame is appended once to a persistent video cache; each closed question reads it through a temporary suffix of candidates and readout tokens, and a pointer head scores all candidates in one pass. (b) Training asks each question at many cutoffs along a stream, each labeled from the annotations observed up to that cutoff.}
  \label{fig:decision_model}
\end{figure}

\sdm implements $D$ in \cref{eq:decision} (\cref{fig:decision_model}).
It reads each processed frame once into a shared video cache and is trained to follow how answers change along a stream; \sdbench evaluates these decisions directly (\cref{sec:bench}).

\subsection{Architecture and shared video cache}
\label{sec:dm_arch}

\sdm is built on Qwen3.6-35B-A3B~\cite{qwen36}.
We train LoRA adapters~\cite{hu2022lora} on the attention and Gated DeltaNet projections, a pointer head, and the embeddings of two new readout tokens, while keeping the pretrained weights frozen.
Each candidate is followed by an \texttt{OPTION} token, and the candidate list ends with a \texttt{DECIDE} token.
Let $h_{\mathrm{opt}_k}$ and $h_{\mathrm{dec}}$ denote the final-layer hidden states at these positions.
The pointer head computes
\begin{equation}
  \ell_k = \frac{\left\langle W_K\, h_{\mathrm{opt}_k},\; W_Q\, h_{\mathrm{dec}} \right\rangle}{\sqrt{d}},
  \qquad
  p_t(c_k) = \operatorname{softmax}_k(\ell_k),
  \label{eq:pointer}
\end{equation}
where $W_K$ and $W_Q$ are learned projections with output dimension $d$.
A single forward pass returns probabilities for all candidates.

As frames arrive, we append their timestamps and image tokens to the video prefix, and vLLM~\cite{kwon2023vllm} with automatic prefix caching reuses earlier computation.
Each readout processes only the question, candidates, and readout tokens, which are not appended to the history.
The cached video state $K_t$ thus depends only on $x_{\le t}$, and each readout $p_t = D(K_t, s, C)$ reads $K_t$ without modifying it, so concurrent requests share one $K_t$.
Each readout still attends over the cached prefix; caching avoids recomputing it.

\subsection{Streaming supervision and training}
\label{sec:dm_supervision}
\label{sec:dm_training}

We construct streaming examples from human temporal annotations in datasets such as Ego4D~\cite{grauman2022ego4d} and Charades~\cite{sigurdsson2016charades}.
Each example pairs a question and its candidates with a video prefix ending at query time $t$.
The target answer is derived from annotations of events observed up to $t$.

We ask the same question at multiple times before, during, and after an annotated event (\cref{fig:decision_model}b).
For a question asking whether an action is happening, the target is negative before onset, positive while the action lasts, and negative after it ends.
Recurring actions provide repeated transitions within the same stream.
Other questions ask about counts, temporal order, or earlier observations.
We also include near misses that alter one detail of a true description.
When the frames needed for an answer have not been observed, for example an interval before the stream began or an event that has not yet happened, the target is \emph{cannot tell}; this separates a negative answer from missing evidence.
Query times near uncertain annotation boundaries are left unsupervised.

The training mixture also includes image and text decision examples to support general decision tasks.
The resulting training set, \sddata, contains 338,265 decision points. The 35B-A3B model trains on all of them with 10,954 optimizer updates, and the compact models use 288,276 visual points with 2,354 updates.
The training set uses only the training splits of its sources, and \sdbench only their validation and test splits.

We train \sdm with the sum of cross-entropy and the Brier score~\cite{brier1950verification} on each supervised candidate distribution.
During training, we randomly permute candidate order and update any option labels in the question accordingly.

\subsection{StreamD-Bench}
\label{sec:bench}
\sdbench applies the same cutoff construction to held-out splits, drawing on sources such as Perception Test~\cite{patraucean2023perception} and COIN~\cite{tang2019coin}.
Each probe specifies a query time $t$, a question $s$, and a candidate set $C$; the model receives only $x_{\le t}$, and the reference answer follows the source annotations and the evidence available at $t$.

\begin{table}[t]
\centering
\caption{\textbf{Tasks and example probes in \sdbench.}}

\label{tab:atoms}
\small
\setlength{\tabcolsep}{2.5pt}
\begin{tabular}{@{}>{\raggedright\arraybackslash}p{0.18\linewidth}>{\raggedright\arraybackslash}p{0.34\linewidth}>{\raggedright\arraybackslash}p{0.44\linewidth}@{}}
\toprule
Group & Tasks & Representative probe \\
\midrule
Current state & Onset (C1), Persistence (C2), Action discr.\ (C3), Multi-state (C4) & Which action is the person performing with the marker: opening it or writing with it? \\
Monitoring & Recurrence (M1)\newline Count (M2)\newline Gating (M3) & How many times has the person lifted the glass and placed it back down? \\
History & Order (H1)\newline Recall (H2) & Has the person tried to close the door, hit it with a chair, or done both, and in what order? \\
Reliability & Abstention (R1)\newline Hard negatives (R2) & What happened in the earlier interval? Answer \emph{cannot tell} when its frames are missing. \\
\bottomrule
\end{tabular}
\end{table}

\paragraph{Decision tasks.}
\Cref{tab:atoms} groups the 11 tasks into current state, monitoring, history, and reliability.
Current-state questions test event onset, persistence, action discrimination, and multi-state tracking.
Monitoring tasks cover recurrence, counting, and request-conditioned gating; history tasks cover event order and recall.
Abstention questions pair missing-evidence cases with answerable controls, while hard-negative streams test false positives.

\paragraph{Construction and quality checks.}
Human annotators manually verify every probe in the test split and correct any inconsistency before the benchmark is frozen.
The frozen v1 test split contains 4,939 streams and 69,926 scored probes; probes within the boundary tolerance of an annotation are left unscored.

\paragraph{Evaluation.}
We score predictions at annotated query times without a deadline (O), which all \sdbench{} results below use. For cumulative counts we also apply a one-second budget (L) that credits a query only when its reading is correct and arrives by $t+1\,\mathrm{s}$.
We report task-specific metrics and compare against a \emph{Uniform} baseline that assigns equal probability to every candidate.

\section{StreamD-Harness}
\label{sec:harness}

\begin{table}[t]
\centering
\caption{\textbf{Temporal reducers in \sdharness.}}

\label{tab:reducers}
\small
\setlength{\tabcolsep}{2.5pt}
\begin{tabularx}{\linewidth}{@{}l>{\raggedright\arraybackslash}X>{\raggedright\arraybackslash}p{0.36\linewidth}@{}}
\toprule
Reducer & Semantics & Typical request \\
\midrule
EDGE & Emits a confirmed target-state event and rearms for the next occurrence. & ``Tell me when the water boils.'' \\
COUNT & Accumulates detected event instances. & ``Count each time the person jumps.'' \\
FIRST\_OF & Selects the earliest observed onset among its inputs. & ``Which action happens first?'' \\
VALUE\_CHANGE & Emits changes in the accepted value. & ``Report the current state.'' \\
\bottomrule
\end{tabularx}
\end{table}

\wrapneed{0.40}
\begin{wrapfigure}{r}{0.46\textwidth}
  \centering
  \vspace{-8pt}
  \includegraphics[width=\linewidth]{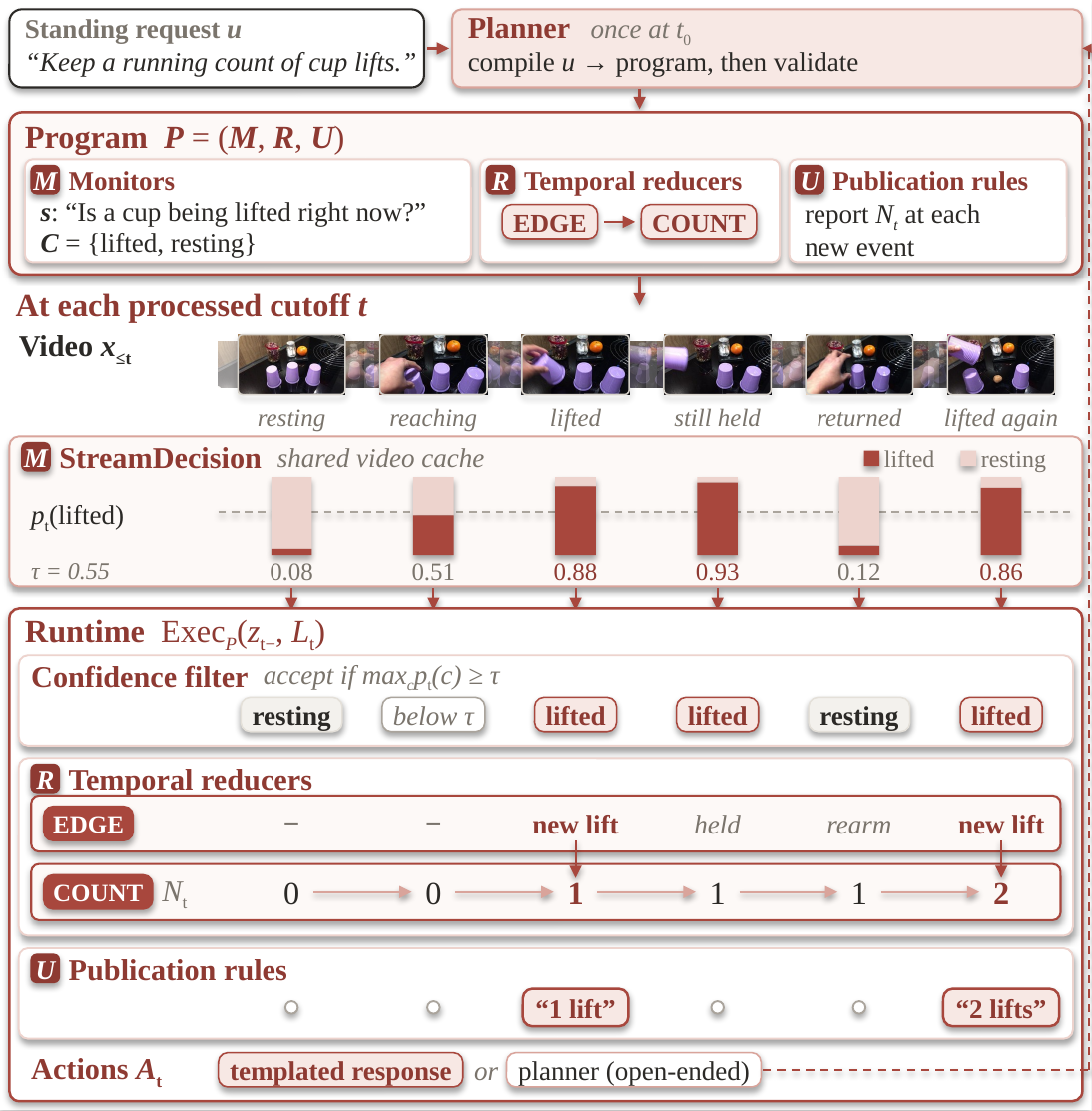}
  \caption{\textbf{\sdharness.} The planner compiles a request once into monitors, reducers, and publication rules; at each cutoff, the runtime applies them to the readings of \sdm and responds when a rule fires.}

  \label{fig:pipeline}
  \vspace{-6pt}
\end{wrapfigure}

\sdharness uses \sdm to respond to standing requests (\cref{fig:pipeline}).
A planner translates each request into a program that specifies what to ask the model and how to combine its answers over time.

\paragraph{Request compilation.}
\label{sec:compiler}
We use Qwen3.8-27B without fine-tuning as the planner.
Given a request $u$ and the observations available at $t_0$, it produces the program $P$ of \cref{eq:harness_program}.
A validator checks the program before execution.

\paragraph{Program execution.}
\label{sec:runtime}
At each processed cutoff $t$, \sdm returns $p_t^i$ for every monitor, and the runtime applies \cref{eq:harness_execution}.
It keeps a reading only when its highest candidate probability reaches a threshold $\tau$, then applies the temporal reducers (\cref{tab:reducers}) and publication rules.
We select $\tau$ once on held-out development streams to maximize first-alert timing and fix it to 0.55 for all benchmarks.
The resulting actions $\mathcal A_t$ either emit a templated response or request planner-generated content.

For ``count each time the person in blue enters the center of the frame,'' a monitor asks whether the person is currently in the center.
Let $\mathcal E_t^{\mathrm{new}}$ denote the new event instances detected by EDGE.
COUNT updates the running total as
\begin{equation}
  N_t=N_{t^-}+|\mathcal E_t^{\mathrm{new}}|.
  \label{eq:harness_count}
\end{equation}
The publication rule reports the updated count whenever a new event is recorded.
A program can also query \sdm for a running total and use VALUE\_CHANGE to report increases.

When an event requires open-ended content, the program asks the planner to compose the response from available observations.
For responses from publication rules, the runtime records the supporting readings and the rule that fired.

\paragraph{Other requests.}
For immediate questions with supplied candidates, the harness first queries \sdm and returns an accepted answer when the required history is covered.
Otherwise, the planner answers using recent frames and retrieved earlier observations.
Open-ended questions are answered by the planner, and commentary requests use a separate loop that periodically describes the latest frames.

\paragraph{Real-time execution.}
\label{sec:deploy}
The video clock keeps running during inference.
Until the planner installs a program, a generic monitor covers the request. A bounded queue buffers decision-model updates.

\section{Experiments}
\label{sec:experiments}

\newcommand{\SDBOGroupedRows}{%
  Uniform & -- & 0.500 & 0.500 & 0.002 & 0.182 & 0.296 & 0.500 & 0.000 & 0.500 & 0.333 & 0.207 & 0.222 & 0.215 & 0.500 & 0.000 & 0.250 & 0.283 \\
  \midrule
  D3 Mini & 4B & 0.867 & 0.759 & 0.228 & 0.516 & 0.592 & 0.694 & 0.209 & 0.847 & 0.584 & 0.547 & 0.583 & 0.565 & 0.548 & 0.738 & 0.643 & 0.594 \\
  OneJev & 4B & 0.873 & 0.813 & 0.315 & 0.591 & 0.648 & 0.702 & 0.303 & 0.837 & 0.614 & 0.484 & 0.571 & 0.527 & 0.580 & 0.739 & 0.659 & 0.619 \\
  Clef-Flash & 9B & 0.880 & 0.825 & 0.312 & 0.587 & 0.651 & 0.740 & 0.125 & 0.833 & 0.566 & 0.483 & 0.593 & 0.538 & 0.516 & \textbf{0.915} & 0.715 & 0.619 \\
  D3-Turbo v1.1 & 27B & 0.871 & 0.865 & 0.407 & 0.620 & 0.691 & 0.707 & 0.337 & 0.862 & 0.636 & 0.571 & 0.591 & 0.581 & 0.556 & 0.729 & 0.642 & 0.647 \\
  D3 Ultra & 27B & 0.868 & 0.859 & 0.395 & 0.611 & 0.683 & 0.694 & 0.295 & 0.844 & 0.611 & 0.558 & 0.580 & 0.569 & 0.550 & 0.720 & 0.635 & 0.634 \\
  VideoJev & 35B-A3B & 0.839 & 0.782 & 0.224 & 0.512 & 0.589 & 0.599 & 0.339 & 0.803 & 0.581 & 0.424 & 0.551 & 0.488 & 0.496 & 0.718 & 0.607 & 0.572 \\
  \midrule
  Qwen3.6 base & 35B-A3B & 0.853 & 0.770 & 0.248 & 0.521 & 0.598 & 0.678 & 0.300 & 0.806 & 0.595 & 0.502 & 0.675 & 0.588 & 0.728 & \underline{0.902} & 0.815 & 0.635 \\
  \oursrow \sdm{} & 35B-A3B & \textbf{0.933} & \textbf{0.947} & \textbf{0.623} & \textbf{0.697} & \textbf{0.800} & \textbf{0.893} & \textbf{0.592} & \textbf{0.942} & \textbf{0.809} & \textbf{0.720} & \textbf{0.826} & \textbf{0.773} & 0.915 & 0.898 & \textbf{0.907} & \textbf{0.817} \\
  \oursrow \quad\sdm{} & 4B & \underline{0.916} & \underline{0.915} & \underline{0.468} & \underline{0.668} & \underline{0.742} & \underline{0.884} & \underline{0.534} & \underline{0.917} & \underline{0.778} & \underline{0.658} & \underline{0.783} & \underline{0.721} & \textbf{0.932} & 0.862 & \underline{0.897} & \underline{0.776} \\
  \oursrow \quad\sdm{} & 2B & 0.892 & 0.883 & 0.423 & 0.637 & 0.709 & 0.853 & 0.426 & 0.896 & 0.725 & 0.596 & 0.727 & 0.661 & \underline{0.919} & 0.872 & 0.895 & 0.739 \\
  \oursrow \quad\sdm{} & 0.8B & 0.856 & 0.834 & 0.371 & 0.544 & 0.651 & 0.825 & 0.388 & 0.864 & 0.692 & 0.451 & 0.644 & 0.548 & 0.864 & 0.881 & 0.873 & 0.684 \\
}

\newcommand{\SDBJDPanelStateMonitoring}{%
Uniform & -- & 0.500 & 0.500 & 0.002 & 0.182 & 0.296 & 0.500 & 0.000 & 0.500 & 0.333 \\
  \midrule
D3 Mini & 4B & 0.867 & 0.759 & 0.228 & 0.516 & 0.592 & 0.694 & 0.209 & 0.847 & 0.584 \\
OneJev & 4B & 0.873 & 0.813 & 0.315 & 0.591 & 0.648 & 0.702 & 0.303 & 0.837 & 0.614 \\
Clef-Flash & 9B & 0.880 & 0.825 & 0.312 & 0.587 & 0.651 & 0.740 & 0.125 & 0.833 & 0.566 \\
D3-Turbo v1.1 & 27B & 0.871 & 0.865 & 0.407 & 0.620 & 0.691 & 0.707 & 0.337 & 0.862 & 0.636 \\
D3 Ultra & 27B & 0.868 & 0.859 & 0.395 & 0.611 & 0.683 & 0.694 & 0.295 & 0.844 & 0.611 \\
VideoJev & 35B-A3B & 0.839 & 0.782 & 0.224 & 0.512 & 0.589 & 0.599 & 0.339 & 0.803 & 0.581 \\
  \midrule
Qwen3.6 base & 35B-A3B & 0.853 & 0.770 & 0.248 & 0.521 & 0.598 & 0.678 & 0.300 & 0.806 & 0.595 \\
\oursrow \sdm{} & 35B-A3B & \textbf{0.933} & \textbf{0.947} & \textbf{0.623} & \textbf{0.697} & \textbf{0.800} & \textbf{0.893} & \textbf{0.592} & \textbf{0.942} & \textbf{0.809} \\
\oursrow \quad\sdm{} & 4B & \underline{0.916} & \underline{0.915} & \underline{0.468} & \underline{0.668} & \underline{0.742} & \underline{0.884} & \underline{0.534} & \underline{0.917} & \underline{0.778} \\
\oursrow \quad\sdm{} & 2B & 0.892 & 0.883 & 0.423 & 0.637 & 0.709 & 0.853 & 0.426 & 0.896 & 0.725 \\
\oursrow \quad\sdm{} & 0.8B & 0.856 & 0.834 & 0.371 & 0.544 & 0.651 & 0.825 & 0.388 & 0.864 & 0.692 \\
}
\newcommand{\SDBJDPanelHistoryReliability}{%
Uniform & -- & 0.207 & 0.222 & 0.215 & 0.500 & 0.000 & 0.250 & 0.283 \\
  \midrule
D3 Mini & 4B & 0.547 & 0.583 & 0.565 & 0.548 & 0.738 & 0.643 & 0.594 \\
OneJev & 4B & 0.484 & 0.571 & 0.527 & 0.580 & 0.739 & 0.659 & 0.619 \\
Clef-Flash & 9B & 0.483 & 0.593 & 0.538 & 0.516 & \textbf{0.915} & 0.715 & 0.619 \\
D3-Turbo v1.1 & 27B & 0.571 & 0.591 & 0.581 & 0.556 & 0.729 & 0.642 & 0.647 \\
D3 Ultra & 27B & 0.558 & 0.580 & 0.569 & 0.550 & 0.720 & 0.635 & 0.634 \\
VideoJev & 35B-A3B & 0.424 & 0.551 & 0.488 & 0.496 & 0.718 & 0.607 & 0.572 \\
  \midrule
Qwen3.6 base & 35B-A3B & 0.502 & 0.675 & 0.588 & 0.728 & \underline{0.902} & 0.815 & 0.635 \\
\oursrow \sdm{} & 35B-A3B & \textbf{0.720} & \textbf{0.826} & \textbf{0.773} & 0.915 & 0.898 & \textbf{0.907} & \textbf{0.817} \\
\oursrow \quad\sdm{} & 4B & \underline{0.658} & \underline{0.783} & \underline{0.721} & \textbf{0.932} & 0.862 & \underline{0.897} & \underline{0.776} \\
\oursrow \quad\sdm{} & 2B & 0.596 & 0.727 & 0.661 & \underline{0.919} & 0.872 & 0.895 & 0.739 \\
\oursrow \quad\sdm{} & 0.8B & 0.451 & 0.644 & 0.548 & 0.864 & 0.881 & 0.873 & 0.684 \\
}

\subsection{Setup}
\label{sec:setup}

\paragraph{Benchmarks and protocol.}
We evaluate \sdharness on InteractionBench (IB)~\cite{song2026interactionbench}, IPIBench~\cite{ipibench2026}, RIVER~\cite{river2026}, and LiveProBench~\cite{liveprobench2026}. On ProactiveVideoQA (PVQA)~\cite{wang2025proactivevideoqa}, we report planner-only references for open-ended responses.
\sdm answers five perception and memory benchmarks from frames available at question time: OVO-Bench~\cite{li2025ovobench}, StreamingBench's real-time split~\cite{lin2024streamingbench}, OVBench~\cite{ovbench2025}, ODV-Bench~\cite{zeng2025streamforest}, and SVCBench~\cite{svcbench2026}.
For wall-clock scoring, the stream plays in real time and the evaluator timestamps utterances at delivery.
Frames are sampled at 1\,fps, and the video cache holds up to 256 frames, which covers most requests in the evaluated benchmarks. Both the frame rate and the cache length are configurable; the supplement evaluates longer caches and higher frame rates.
By default, \sdharness uses \sdm{}-35B-A3B, a Qwen3.8-27B planner, and $\tau=0.55$.

\paragraph{Baselines.}
We compare offline video models queried at fixed intervals, native streaming models, and interaction systems. The matched-load polling controls use the same planner as \sdharness. Implementation details and additional results are provided in the supplement.

\subsection{Main results}
\label{sec:exp_main}

\begin{table}[t]
\centering
\caption{\textbf{Results on streaming interaction benchmarks.} \sdharness is evaluated on interaction. Bold and underline mark the best and second-best results.}
\label{tab:main}
\small
\setlength{\tabcolsep}{3pt}
\renewcommand{\arraystretch}{1.12}
\begin{tabularx}{\linewidth}{@{}>{\raggedright\arraybackslash}XlAAAAA@{}}
\toprule
Method & Size & IB & IPIBench & PVQA & RIVER & LiveProB. \\
& & Overall & Avg. & PAUC & MC Avg. & Avg. \\
\midrule
\multicolumn{7}{@{}l}{\emph{Reference}} \\
Text only (Qwen3.6) & 35B-A3B & \res{ib.full.official.ref36-blind-poll2} & \res{ipibench.mean3.evidence-window.ref36-blind-poll1} & \res{pvqa.mean.pauc05.qwen3judge.ref36-blind-poll1} & \res{river.mcq-mean.acc.ref36-blind-poll1} & \res{liveprobench.full.avg.1fps.ref36-blind-poll1} \\
SimpleStream-style~\cite{shen2026simplestream} (Qwen3.6) & 35B-A3B & \res{ib.full.official.ref36-ss4-poll2} & \res{ipibench.mean3.evidence-window.ref36-ss4-poll1} & \textbf{\res{pvqa.mean.pauc05.qwen3judge.ref36-ss4-poll1}} & \res{river.mcq-mean.acc.ref36-ss4-poll1} & \res{liveprobench.full.avg.1fps.ref36-ss4-poll1} \\
\midrule
\multicolumn{7}{@{}l}{\emph{Offline video understanding models}} \\
Qwen3.5~\cite{qwen2026qwen35} & 4B & \res{ib.full.official.qwen3.5-4b-poll1} & \res{ipibench.mean3.evidence-window.qwen3.5-4b-poll1} & \res{pvqa.mean.pauc05.qwen3judge.qwen3.5-4b-poll1} & \res{river.mcq-mean.acc.qwen3.5-4b-poll1} & \res{liveprobench.full.avg.1fps.qwen3.5-4b-poll1} \\
Qwen3.5~\cite{qwen2026qwen35} & 9B & \res{ib.full.official.qwen3.5-9b-poll1} & \res{ipibench.mean3.evidence-window.qwen3.5-9b-poll1} & \res{pvqa.mean.pauc05.qwen3judge.qwen3.5-9b-poll1} & \res{river.mcq-mean.acc.qwen3.5-9b-poll1} & \res{liveprobench.full.avg.1fps.qwen3.5-9b-poll1} \\
Qwen3-VL-Instruct~\cite{qwen3vl2025} & 4B & \res{ib.full.official.qwen3-vl-4b-poll1} & \res{ipibench.mean3.evidence-window.qwen3-vl-4b-poll1} & \res{pvqa.mean.pauc05.qwen3judge.qwen3-vl-4b-poll1} & \res{river.mcq-mean.acc.qwen3-vl-4b-poll1} & \res{liveprobench.full.avg.1fps.qwen3-vl-4b} \\
Qwen3-VL-Instruct~\cite{qwen3vl2025} & 8B & \res{ib.full.official.qwen3-vl-8b-poll1} & \res{ipibench.mean3.evidence-window.qwen3-vl-8b-poll1} & \res{pvqa.mean.pauc05.qwen3judge.qwen3-vl-8b-poll1} & \res{river.mcq-mean.acc.qwen3-vl-8b-poll1} & \res{liveprobench.full.avg.1fps.qwen3-vl-8b} \\
MiniCPM-o~4.5~\cite{cui2026minicpmo} & 9B & \res{ib.full.official.minicpm-o-45-poll1} & \res{ipibench.mean3.evidence-window.minicpm-o-45-poll1} & \res{pvqa.mean.pauc05.qwen3judge.minicpm-o-45-poll1} & \res{river.mcq-mean.acc.minicpm-o-45-poll1} & \res{liveprobench.full.avg.1fps.minicpm-o-45} \\
Qwen3.8~\cite{qwen2026qwen38} & 27B & \underline{\res{ib.full.official.qwen38-27b-poll1}} & \res{ipibench.mean3.evidence-window.qwen38-27b-poll1} & \res{pvqa.mean.pauc05.qwen3judge.qwen38-27b-poll1} & \res{river.mcq-mean.acc.qwen38-27b-poll1} & \res{liveprobench.full.avg.1fps.qwen38-27b-poll1} \\
\midrule
\multicolumn{7}{@{}l}{\emph{Native streaming models}} \\
Mage-VL~\cite{mage2026} & 4B & \res{ib.full.official.wall.mage-vl-4b-native} & \res{ipibench.mean3.evidence-window.mage-vl-4b-native} & \res{pvqa.mean.pauc05.qwen3judge.mage-vl-4b-native} & \res{river.mcq-mean.acc.mage-vl-4b-native} & \res{liveprobench.full.avg.1fps.mage-vl-4b-native} \\
VideoChat3~\cite{wang2026videochat3} & 4B & \res{ib.full.official.wall.videochat3-4b-native} & \res{ipibench.mean3.evidence-window.videochat3-4b-native} & \res{pvqa.mean.pauc05.qwen3judge.videochat3-4b-native} & \res{river.mcq-mean.acc.videochat3-4b-native} & \res{liveprobench.full.avg.1fps.videochat3-4b-native} \\
AURA~\cite{lu2026aura} & 8B & \res{ib.full.official.wall.aura-8b-native} & \res{ipibench.mean3.evidence-window.aura-8b-native} & \res{pvqa.mean.pauc05.qwen3judge.aura-8b-native} & \underline{\res{river.mcq-mean.acc.aura-8b-native}} & \res{liveprobench.full.avg.1fps.aura-8b-official-backend} \\
MOSS-VL-Realtime~\cite{wang2026mossvl} & 11B & \res{ib.full.official.wall.moss-vl-realtime-native} & \res{ipibench.mean3.evidence-window.moss-vl-realtime-native} & \res{pvqa.mean.pauc05.qwen3judge.moss-vl-realtime-native} & \res{river.mcq-mean.acc.moss-vl-realtime-native} & \res{liveprobench.full.avg.1fps.moss-vl-realtime-official-backend} \\
OneStreamer~\cite{zeng2026onestreamer} & 4B & \res{ib.full.official.wall.onestreamer-4b-native} & \res{ipibench.mean3.evidence-window.onestreamer-4b-native} & \res{pvqa.mean.pauc05.qwen3judge.onestreamer-4b-native} & \res{river.mcq-mean.acc.onestreamer-4b-native} & \underline{\res{liveprobench.full.avg.1fps.onestreamer-4b-native}} \\
MMDuet2~\cite{wang2025mmduet2} & 3B & \res{ib.full.official.wall.mmduet2-3b-native} & \res{ipibench.mean3.evidence-window.mmduet2-3b-native} & \res{pvqa.mean.pauc05.qwen3judge.mmduet2-3b-native} & \res{river.mcq-mean.acc.mmduet2-3b-native} & \res{liveprobench.full.avg.1fps.mmduet2-3b-native} \\
Streamo~\cite{xia2025streamo} & 3B & \res{ib.full.official.wall.streamo-3b-native} & \res{ipibench.mean3.evidence-window.streamo-3b-native} & \res{pvqa.mean.pauc05.qwen3judge.streamo-3b-native} & \res{river.mcq-mean.acc.streamo-3b-native} & \res{liveprobench.full.avg.1fps.streamo-3b-native} \\
Gander~\cite{gander2026} & 9B & \res{ib.full.official.wall.gander-native} & \res{ipibench.mean3.evidence-window.gander-native} & \res{pvqa.mean.pauc05.qwen3judge.gander-native} & \res{river.mcq-mean.acc.gander-native} & \res{liveprobench.full.avg.1fps.gander-native} \\
\midrule
\multicolumn{7}{@{}l}{\emph{Interaction systems}} \\
JoyAI-VL-Interaction~\cite{yao2026joyai} & 8B (+4B) & \res{ib.full.official.wall.joyai-vl-interaction-native} & \res{ipibench.mean3.evidence-window.joyai-vl-interaction-native} & \res{pvqa.mean.pauc05.qwen3judge.joyai-vl-interaction-native} & \res{river.mcq-mean.acc.joyai-vl-interaction-native} & \res{liveprobench.full.avg.1fps.joyai-vl-interaction-official-backend} \\
JoyAI-VL System (Qwen3.5) & 9B (+4B) & \res{ib.full.official.wall.joyai-vl-interaction-qwen3.5-9b} & \res{ipibench.mean3.evidence-window.joyai-vl-interaction-qwen3.5-9b} & \res{pvqa.mean.pauc05.qwen3judge.joyai-vl-interaction-qwen3.5-9b} & \res{river.mcq-mean.acc.joyai-vl-interaction-qwen3.5-9b} & \res{liveprobench.full.avg.1fps.joyai-vl-interaction-qwen3.5-9b} \\
JoyAI-VL System (Qwen3.8) & 27B (+4B) & \res{ib.full.official.wall.joyai-vl-interaction-qwen3.8-27b} & \res{ipibench.mean3.evidence-window.joyai-vl-interaction-qwen3.8-27b} & \res{pvqa.mean.pauc05.qwen3judge.joyai-vl-interaction-qwen3.8-27b} & \res{river.mcq-mean.acc.joyai-vl-interaction-qwen3.8-27b} & \textbf{\res{liveprobench.full.avg.1fps.joyai-vl-interaction-qwen3.8-27b}} \\
Em-Garde~\cite{zheng2026emgarde} & 7B+2B & \res{ib.full.official.wall.em-garde-native} & \res{ipibench.mean3.evidence-window.em-garde-native} & \res{pvqa.mean.pauc05.qwen3judge.em-garde-native} & \res{river.mcq-mean.acc.em-garde-native} & \res{liveprobench.full.avg.1fps.em-garde-native} \\
Em-Garde (Qwen3.8) & 27B+2B & \res{ib.full.official.wall.emgarde-q3827b} & \res{ipibench.mean3.evidence-window.emgarde-q3827b} & \res{pvqa.mean.pauc05.qwen3judge.emgarde-q3827b} & \res{river.mcq-mean.acc.emgarde-q3827b} & \res{liveprobench.full.avg.1fps.emgarde-q3827b} \\
Response-G1~\cite{ma2026responseg1} & 8B & \res{ib.full.official.wall.response-g1-kv} & \res{ipibench.mean3.evidence-window.response-g1-kv} & \res{pvqa.mean.pauc05.qwen3judge.response-g1-kv} & \res{river.mcq-mean.acc.response-g1-kv} & \res{liveprobench.full.avg.1fps.response-g1-kv} \\
\midrule
\multicolumn{7}{@{}l}{\emph{Ours}} \\
\oursrow \sdharness & 27B+35B-A3B & \textbf{\res{ib.full.official.h55-base}} & \textbf{\fpeval{round(\IPIMainVal,2)}} & \underline{\res{pvqa.mean.pauc05.qwen3judge}} & \textbf{\res{river.mcq-mean.acc.h55-base}} & \res{\LPBMainKey} \\
\oursrow \quad\sdharness (Qwen3-VL-8B planner) & 8B+4B & \res{ib.full.official.sys8b-4b-cur} & \underline{\fpeval{round((\resv{ipibench.pm.evidence-window.sys8b-4b-cur}+\resv{ipibench.ptm.evidence-window.sys8b-4b-cur}+\resv{ipibench.irp.evidence-window.sys8b-4b-cur})/3,2)}} & \res{pvqa.mean.pauc05.qwen3judge.sys8b-planner-only} & \res{river.mcq-mean.acc.sys8b-4b-cur} & \res{liveprobench.full.avg.1fps.system-sys8b-4b-cur} \\
\oursrow \quad\sdharness (Qwen3-VL-8B planner) & 8B+2B & \res{ib.full.official.sys8b-2b-cur} & \fpeval{round((\resv{ipibench.pm.evidence-window.sys8b-2b-cur}+\resv{ipibench.ptm.evidence-window.sys8b-2b-cur}+\resv{ipibench.irp.evidence-window.sys8b-2b-cur})/3,2)} & \res{pvqa.mean.pauc05.qwen3judge.sys8b-planner-only} & \res{river.mcq-mean.acc.sys8b-2b-cur} & \res{liveprobench.full.avg.1fps.system-sys8b-2b-cur} \\
\oursrow \quad\sdharness (Qwen3-VL-8B planner) & 8B+0.8B & \res{ib.full.official.sys8b-08b-cur} & \fpeval{round((\resv{ipibench.pm.evidence-window.sys8b-08b-cur}+\resv{ipibench.ptm.evidence-window.sys8b-08b-cur}+\resv{ipibench.irp.evidence-window.sys8b-08b-cur})/3,2)} & \res{pvqa.mean.pauc05.qwen3judge.sys8b-planner-only} & \res{river.mcq-mean.acc.sys8b-08b-cur} & \res{liveprobench.full.avg.1fps.system-sys8b-08b-cur} \\
\oursrow \quad\sdharness (Qwen3.5-9B planner) & 9B+4B & \res{ib.full.official.sys9b-4b-cur} & \res{ipibench.mean3.evidence-window.sys9b-4b-cur} & \res{pvqa.mean.pauc05.qwen3judge.sys9b-planner-only} & \res{river.mcq-mean.acc.sys9b-4b-cur} & \res{liveprobench.full.avg.1fps.system-sys9b-4b-cur} \\
\oursrow \quad\sdharness (Qwen3.5-9B planner) & 9B+2B & \res{ib.full.official.sys9b-2b-cur} & \res{ipibench.mean3.evidence-window.sys9b-2b-cur} & \res{pvqa.mean.pauc05.qwen3judge.sys9b-planner-only} & \res{river.mcq-mean.acc.sys9b-2b-cur} & \res{liveprobench.full.avg.1fps.system-sys9b-2b-cur} \\
\bottomrule
\end{tabularx}
\end{table}

\begin{table}[t]
\centering
\ContinuedFloat
\caption{\textbf{Results on streaming perception and memory benchmarks.} \sdm is evaluated alone at question time. Bold and underline mark the best and second-best results.}
\small
\setlength{\tabcolsep}{3pt}
\renewcommand{\arraystretch}{1.12}
\begin{tabularx}{\linewidth}{@{}>{\raggedright\arraybackslash}XlCCCCC@{}}
\toprule
Method & Size & OVO & StreamingB. & OVBench & ODV & SVCB. \\
& & Overall & Real-Time & Avg. & Overall & GPA \\
\midrule
\multicolumn{7}{@{}l}{\emph{Reference}} \\
Text only (Qwen3.6) & 35B-A3B & \res{ovo.overall.ref36-blind} & \res{streamingbench.rtvu.ref36-blind} & \res{ovbench.macro16.ref36-blind} & \res{odv.acc.ref36-blind} & \res{svcbench.query.gpa.ref36-blind-poll1} \\
SimpleStream-style~\cite{shen2026simplestream} (Qwen3.6) & 35B-A3B & \res{ovo.overall.ref36-simplestream} & \res{streamingbench.rtvu.ref36-simplestream} & \res{ovbench.macro16.ref36-simplestream} & \res{odv.acc.ref36-simplestream} & \res{svcbench.query.gpa.ref36-ss4-poll1} \\
\midrule
\multicolumn{7}{@{}l}{\emph{Offline video understanding models}} \\
Qwen3.5~\cite{qwen2026qwen35} & 4B & \res{ovo.overall.qwen3.5-4b-prefix64} & \res{streamingbench.rtvu.qwen3.5-4b-prefix64} & \res{ovbench.macro16.qwen3.5-4b-prefix64} & \res{odv.acc.qwen3.5-4b-prefix64} & \res{svcbench.query.gpa.qwen3.5-4b-poll1} \\
Qwen3.5~\cite{qwen2026qwen35} & 9B & \res{ovo.overall.qwen3.5-9b-prefix64} & \res{streamingbench.rtvu.qwen3.5-9b-prefix64} & \res{ovbench.macro16.qwen3.5-9b-prefix64} & \res{odv.acc.qwen3.5-9b-prefix64} & \res{svcbench.query.gpa.qwen3.5-9b-poll1} \\
Qwen3-VL-Instruct~\cite{qwen3vl2025} & 4B & \res{ovo.overall.qwen3-vl-4b-prefix64} & \res{streamingbench.rtvu.qwen3-vl-4b-prefix64} & \res{ovbench.macro16.qwen3-vl-4b-prefix64} & \res{odv.acc.qwen3-vl-4b-prefix64} & \res{svcbench.query.gpa.qwen3-vl-4b-poll1} \\
Qwen3-VL-Instruct~\cite{qwen3vl2025} & 8B & \res{ovo.overall.qwen3-vl-8b-prefix64} & \res{streamingbench.rtvu.qwen3-vl-8b-prefix64} & \res{ovbench.macro16.qwen3-vl-8b-prefix64} & \res{odv.acc.qwen3-vl-8b-prefix64} & \res{svcbench.query.gpa.qwen3-vl-8b-poll1} \\
MiniCPM-o~4.5~\cite{cui2026minicpmo} & 9B & 57.9 & 78.2 & 49.3 & 47.7 & \res{svcbench.query.gpa.minicpm-o-45-poll1} \\
Qwen3.8~\cite{qwen2026qwen38} & 27B & \res{ovo.overall.qwen38-27b-prefix64} & \res{streamingbench.rtvu.qwen38-27b-prefix64} & \res{ovbench.macro16.qwen38-27b-prefix64} & \res{odv.acc.qwen38-27b-prefix64} & \res{svcbench.query.gpa.qwen38-27b-poll1} \\
\midrule
\multicolumn{7}{@{}l}{\emph{Native streaming models}} \\
Mage-VL~\cite{mage2026} & 4B & 58.5 & 82.1 & 57.5 & 64.1 & \res{svcbench.query.gpa.mage-vl-4b-native} \\
VideoChat3~\cite{wang2026videochat3} & 4B & 57.8 & 83.0 & 60.0 & \textbf{72.3} & \res{svcbench.query.gpa.videochat3-4b-native} \\
AURA~\cite{lu2026aura} & 8B & 65.3 & 83.2 & 58.3 & 58.8 & \res{svcbench.query.gpa.aura-8b-native} \\
MOSS-VL-Realtime~\cite{wang2026mossvl} & 11B & 70.2 & 82.9 & 53.7 & 63.9 & \res{svcbench.query.gpa.moss-vl-realtime-native} \\
OneStreamer~\cite{zeng2026onestreamer} & 4B & \underline{72.1} & \underline{86.9} & \textbf{66.8} & \underline{71.3} & \res{svcbench.query.gpa.onestreamer-4b-native} \\
MMDuet2~\cite{wang2025mmduet2} & 3B & \res{ovo.overall.mmduet2-3b-native} & \res{streamingbench.rtvu.mmduet2-3b-native} & \res{ovbench.macro16.mmduet2-3b-native} & \res{odv.acc.mmduet2-3b-native} & \res{svcbench.query.gpa.mmduet2-3b-native} \\
Streamo~\cite{xia2025streamo} & 3B & \res{ovo.overall.streamo-3b-native} & \res{streamingbench.rtvu.streamo-3b-native} & \res{ovbench.macro16.streamo-3b-native} & \res{odv.acc.streamo-3b-native} & \res{svcbench.query.gpa.streamo-3b-native} \\
Gander~\cite{gander2026} & 9B & \res{ovo.overall.gander-native} & \res{streamingbench.rtvu.gander-native} & \res{ovbench.macro16.gander-native} & \res{odv.acc.gander-native} & \res{svcbench.query.gpa.gander-native} \\
\midrule
\multicolumn{7}{@{}l}{\emph{Interaction systems}} \\
JoyAI-VL-Interaction~\cite{yao2026joyai} & 8B (+4B) & \res{ovo.overall.joyai-vl-interaction-native} & \res{streamingbench.rtvu.joyai-vl-interaction-native} & \res{ovbench.macro16.joyai-vl-interaction-native} & \res{odv.acc.joyai-vl-interaction-native} & \res{svcbench.query.gpa.joyai-vl-interaction-native} \\
JoyAI-VL System (Qwen3.5) & 9B (+4B) & \res{ovo.overall.joyai-vl-interaction-qwen3.5-9b} & \res{streamingbench.rtvu.joyai-vl-interaction-qwen3.5-9b} & \res{ovbench.macro16.joyai-vl-interaction-qwen3.5-9b} & \res{odv.acc.joyai-vl-interaction-qwen3.5-9b} & \res{svcbench.query.gpa.joyai-vl-interaction-qwen3.5-9b} \\
JoyAI-VL System (Qwen3.8) & 27B (+4B) & \res{ovo.overall.joyai-vl-interaction-qwen3.8-27b} & \res{streamingbench.rtvu.joyai-vl-interaction-qwen3.8-27b} & \res{ovbench.macro16.joyai-vl-interaction-qwen3.8-27b} & \res{odv.acc.joyai-vl-interaction-qwen3.8-27b} & \res{svcbench.query.gpa.joyai-vl-interaction-qwen3.8-27b} \\
Em-Garde~\cite{zheng2026emgarde} & 7B+2B & \res{ovo.overall.em-garde-native} & \res{streamingbench.rtvu.em-garde-native} & \res{ovbench.macro16.em-garde-native} & \res{odv.acc.em-garde-native} & \res{svcbench.query.gpa.em-garde-native} \\
Em-Garde (Qwen3.8) & 27B+2B & \res{ovo.overall.emgarde-q3827b} & \res{streamingbench.rtvu.emgarde-q3827b} & \res{ovbench.macro16.emgarde-q3827b} & \res{odv.acc.emgarde-q3827b} & \res{svcbench.query.gpa.emgarde-q3827b} \\
Response-G1~\cite{ma2026responseg1} & 8B & 61.3 & 77.5 & \res{ovbench.macro16.response-g1-kv} & \res{odv.acc.response-g1-kv} & \res{svcbench.query.gpa.response-g1-kv} \\
\midrule
\multicolumn{7}{@{}l}{\emph{Ours}} \\
\oursrowlight \sdm & 35B-A3B & \textbf{\res{s1.ovo.overall.vt6t50}} & \textbf{\res{s1.streamingbench.rtvu.vt6t50}} & \underline{\res{s1.ovbench.macro16.vt6t50}} & \res{s1.odv.acc.vt6t50} & \textbf{\res{s1.svcbench.gpa.vt6t50}} \\
\oursrowlight \quad\sdm & 4B & \res{s1.ovo.overall.vt6t50v4b} & \res{s1.streamingbench.rtvu.vt6t50v4b} & \res{s1.ovbench.macro16.vt6t50v4b} & \res{s1.odv.acc.vt6t50v4b} & \underline{\res{s1.svcbench.gpa.vt6t50v4b}} \\
\oursrowlight \quad\sdm & 2B & \res{s1.ovo.overall.vt6t50v2b} & \res{s1.streamingbench.rtvu.vt6t50v2b} & \res{s1.ovbench.macro16.vt6t50v2b} & \res{s1.odv.acc.vt6t50v2b} & \res{s1.svcbench.gpa.vt6t50v2b} \\
\oursrowlight \quad\sdm & 0.8B & \res{s1.ovo.overall.vt6t50v08b} & \res{s1.streamingbench.rtvu.vt6t50v08b} & \res{s1.ovbench.macro16.vt6t50v08b} & \res{s1.odv.acc.vt6t50v08b} & \res{s1.svcbench.gpa.vt6t50v08b} \\
\bottomrule
\end{tabularx}
\end{table}

\paragraph{Interaction.}
\sdharness scores \res{ib.full.official.h55-base} on InteractionBench with wall-clock playback, ahead of every evaluated proactive model run the same way.
It averages \fpeval{round(\IPIMainVal,2)} over the three IPIBench task families, against \res{ipibench.mean3.evidence-window.onestreamer-4b-native} for OneStreamer, and reaches \res{river.mcq-mean.acc.h55-base} on RIVER, against \res{river.mcq-mean.acc.aura-8b-native} for AURA.
On LiveProBench, \sdharness scores \res{\LPBMainKey} with wall-clock playback.
With an 8B planner, the 4B and 2B decision models score \res{ib.full.official.sys8b-4b-cur} and \res{ib.full.official.sys8b-2b-cur} on InteractionBench, above every evaluated proactive model.

\paragraph{Perception and memory.}
Used alone, \sdm scores \res{s1.ovo.overall.vt6t50} on OVO-Bench and \res{s1.svcbench.gpa.vt6t50} on SVCBench, the highest among the compared models, and \res{s1.streamingbench.rtvu.vt6t50} on StreamingBench real-time.
The 4B model scores \res{s1.svcbench.gpa.vt6t50v4b} on SVCBench, above every compared model, and the 0.8B model still reaches \res{s1.ovo.overall.vt6t50v08b} on OVO-Bench.

\begin{table}[t]
\centering
\caption{\textbf{Decision quality on \sdbench{} v1 test (O; no response deadline).} Baselines see the latest 16 frames; Qwen3.6 and \sdm see the full prefix. All metrics are higher-is-better.}
\label{tab:sdb}
\small
\setlength{\tabcolsep}{2pt}
\renewcommand{\arraystretch}{1.08}
\begin{tabularx}{\linewidth}{@{}>{\raggedright\arraybackslash}XlAAAAEBBBF@{}}
\toprule
& & \multicolumn{5}{>{\columncolor{tabAm}}c}{Current State} & \multicolumn{4}{>{\columncolor{tabBm}}c}{Monitoring} \\
\cmidrule(lr){3-7}\cmidrule(l){8-11}
Model & Params & C1 & C2 & C3 & C4 & Avg & M1 & M2 & M3 & Avg \\
& & Onset & Persist. & Action & Multi-st. & & Recur. & Count & Gating & \\
\midrule
\SDBJDPanelStateMonitoring
\bottomrule
\end{tabularx}
\par\medskip
\begin{tabularx}{\linewidth}{@{}>{\raggedright\arraybackslash}XlCCHDDIG@{}}
\toprule
& & \multicolumn{3}{>{\columncolor{tabCm}}c}{History} & \multicolumn{3}{>{\columncolor{tabDm}}c}{Reliability} & Overall \\
\cmidrule(lr){3-5}\cmidrule(lr){6-8}\cmidrule(l){9-9}
Model & Params & H1 & H2 & Avg & R1 & R2 & Avg & Avg \\
& & Order & Recall & & Abstain & Hard neg. & & \\
\midrule
\SDBJDPanelHistoryReliability
\bottomrule
\end{tabularx}
\end{table}

\subsection{\sdm on \sdbench}
\label{sec:exp_sdb}

\sdm{}-35B-A3B leads all baselines on 10 of the 11 tasks; on R2, Clef-Flash and the Qwen3.6 base reach higher specificity (\cref{tab:sdb}).
With both restricted to the latest 16 frames, it exceeds its base on eight tasks.
Restricting it to that history lowers H2 recall from 0.826 to 0.523.
The lead holds on paraphrased questions (\res{sdb.v1para.atommean.vt6t50} against at most \res{sdb.v1para.atommean.d3-turbo}), on unseen templates (\res{sdb.v1tmpl.unseen.atommean.vt6t50} against \res{sdb.v1tmpl.unseen.atommean.d3-turbo}), on two source datasets held out from training (\res{sdb.v1heldout.atommean.vt6t50} against \res{sdb.v1heldout.atommean.d3-turbo-full}), and when every baseline reads the full prefix (best baseline \res{sdb.v1.atommean.d3-turbo-full}).

Under the one-second budget (L), \sdm keeps 58.9\% cumulative-count accuracy (59.2\% without a deadline), against 33.9\% for the best baseline.

\subsection{Mechanisms, efficiency, and transfer}
\label{sec:exp_analysis}
\label{sec:ablation}
\label{sec:exp_controlled}

\paragraph{Decomposition beats polling at matched load.}
In the matched-load setting, where the planner, workload, and GPU budget are held fixed, \sdharness scores \IBVTMatchedTotal{}. Two-second polling scores \IBLongPollTotal{} with a long history and \IBMatchedShortTotal{} with a short history. \sdharness gains \IBPrimaryGain{} points over long-history polling (95\% CI \IBPrimaryCI{}, \cref{tab:ablation}).
\sdharness matches 899 of the 2,328 annotated Alert and Track events, on par with polling (900), with a shorter median delay (0.66\,s against 0.89\,s) and a much higher precision (\roundone{\resv{ib.events.precision.h55-matched12}}\% against \roundone{\resv{ib.events.precision.long-poll}}\%).

\begin{table}[t]
\centering
\caption{\textbf{Ablations on InteractionBench.} Matched load fixes the planner and GPU budget; its second block swaps the decision model, all reading the latest 16 frames. SDB is the decision model's \sdbench{} mean under the same history.}

\label{tab:ablation}
\small
\setlength{\tabcolsep}{1.5pt}
\setlength{\aboverulesep}{0pt}\setlength{\belowrulesep}{0pt}
\renewcommand{\arraystretch}{1.12}
\begin{tabularx}{\linewidth}{@{}lZ{tabAll}|Z{tabA}Z{tabA}Z{tabA}Z{tabA}Z{tabA}!{\vrule width 0.9pt}Z{tabC}@{}}
\toprule
Variant & IB & Look & Recall & Time & Alert & Track & SDB \\
\midrule
\multicolumn{8}{@{}l}{\emph{Matched load: decomposition vs.\ polling}} \\
\oursrow \sdharness & \res{ib.full.official.h55-ml12} & \res{ib.full.look.official.h55-ml12} & \res{ib.full.recall.official.h55-ml12} & \res{ib.full.time.official.h55-ml12} & \res{ib.full.alert.official.h55-ml12} & \res{ib.full.track.official.h55-ml12} & \res{sdb.v1.atommean.vt6t50} \\
\quad polling, long history & \IBLongPollTotal & 79.20 & 77.62 & 40.66 & 42.83 & 25.38 & -- \\
\quad polling, short history & \IBMatchedShortTotal & 78.99 & 68.70 & 42.78 & 40.58 & 24.39 & -- \\
\midrule
\multicolumn{8}{@{}l}{\emph{Matched load: decision model on the latest 16 frames}} \\
\oursrowlight \sdm & \res{ib.full.official.h55-s1-vt6t50-stateless} & \res{ib.full.look.official.h55-s1-vt6t50-stateless} & \res{ib.full.recall.official.h55-s1-vt6t50-stateless} & \res{ib.full.time.official.h55-s1-vt6t50-stateless} & \res{ib.full.alert.official.h55-s1-vt6t50-stateless} & \res{ib.full.track.official.h55-s1-vt6t50-stateless} & 0.736 \\
\quad untrained base & \res{ib.full.official.h55-s1-base} & \res{ib.full.look.official.h55-s1-base} & \res{ib.full.recall.official.h55-s1-base} & \res{ib.full.time.official.h55-s1-base} & \res{ib.full.alert.official.h55-s1-base} & \res{ib.full.track.official.h55-s1-base} & 0.623 \\
\quad D3-Turbo & \res{ib.full.official.h55-s1-d3turbo} & \res{ib.full.look.official.h55-s1-d3turbo} & \res{ib.full.recall.official.h55-s1-d3turbo} & \res{ib.full.time.official.h55-s1-d3turbo} & \res{ib.full.alert.official.h55-s1-d3turbo} & \res{ib.full.track.official.h55-s1-d3turbo} & 0.647 \\
\quad Clef-Flash & \res{ib.full.official.h55-s1-clefflash} & \res{ib.full.look.official.h55-s1-clefflash} & \res{ib.full.recall.official.h55-s1-clefflash} & \res{ib.full.time.official.h55-s1-clefflash} & \res{ib.full.alert.official.h55-s1-clefflash} & \res{ib.full.track.official.h55-s1-clefflash} & 0.619 \\
\quad VideoJev & \res{ib.full.official.h55-s1-videojev35b} & \res{ib.full.look.official.h55-s1-videojev35b} & \res{ib.full.recall.official.h55-s1-videojev35b} & \res{ib.full.time.official.h55-s1-videojev35b} & \res{ib.full.alert.official.h55-s1-videojev35b} & \res{ib.full.track.official.h55-s1-videojev35b} & 0.572 \\
\midrule
\multicolumn{8}{@{}l}{\emph{Main configuration: one component changed}} \\
\oursrow \sdharness & \res{ib.full.official.h55-base} & \res{ib.full.look.official.h55-base} & \res{ib.full.recall.official.h55-base} & \res{ib.full.time.official.h55-base} & \res{ib.full.alert.official.h55-base} & \res{ib.full.track.official.h55-base} & \res{sdb.v1.atommean.vt6t50} \\
\quad \sdm-4B & \res{ib.full.official.h55-s1v-4b} & \res{ib.full.look.official.h55-s1v-4b} & \res{ib.full.recall.official.h55-s1v-4b} & \res{ib.full.time.official.h55-s1v-4b} & \res{ib.full.alert.official.h55-s1v-4b} & \res{ib.full.track.official.h55-s1v-4b} & \res{sdb.v1.atommean.vt6t50v4b} \\
\quad \sdm-2B & \res{ib.full.official.h55-s1v-2b} & \res{ib.full.look.official.h55-s1v-2b} & \res{ib.full.recall.official.h55-s1v-2b} & \res{ib.full.time.official.h55-s1v-2b} & \res{ib.full.alert.official.h55-s1v-2b} & \res{ib.full.track.official.h55-s1v-2b} & \res{sdb.v1.atommean.vt6t50v2b} \\
\quad \sdm-0.8B & \res{ib.full.official.h55-s1v-08b} & \res{ib.full.look.official.h55-s1v-08b} & \res{ib.full.recall.official.h55-s1v-08b} & \res{ib.full.time.official.h55-s1v-08b} & \res{ib.full.alert.official.h55-s1v-08b} & \res{ib.full.track.official.h55-s1v-08b} & \res{sdb.v1.atommean.vt6t50v08b} \\
\quad single binary monitor & \res{ib.full.official.h55-binmon} & \res{ib.full.look.official.h55-binmon} & \res{ib.full.recall.official.h55-binmon} & \res{ib.full.time.official.h55-binmon} & \res{ib.full.alert.official.h55-binmon} & \res{ib.full.track.official.h55-binmon} & -- \\
\quad no routing & \res{ib.full.official.h55-norv2} & \res{ib.full.look.official.h55-norv2} & \res{ib.full.recall.official.h55-norv2} & \res{ib.full.time.official.h55-norv2} & \res{ib.full.alert.official.h55-norv2} & \res{ib.full.track.official.h55-norv2} & -- \\
\quad host monitors only & \res{ib.full.official.h55-nos2} & \res{ib.full.look.official.h55-nos2} & \res{ib.full.recall.official.h55-nos2} & \res{ib.full.time.official.h55-nos2} & \res{ib.full.alert.official.h55-nos2} & \res{ib.full.track.official.h55-nos2} & -- \\
\bottomrule
\end{tabularx}
\end{table}

\paragraph{Training on streaming decisions drives the model gain.}
With the input history, serving, and planner held fixed at matched load and every decision model restricted to the latest 16 frames, \sdm scores \res{ib.full.official.h55-s1-vt6t50-stateless} on InteractionBench against \res{ib.full.official.h55-s1-base} for its untrained base, a gain of 4.70 points (95\% CI [2.96, 6.49]) concentrated on Time and Alert (\cref{tab:ablation}).
Other typed decision models in the same slot score lower: D3-Turbo \res{ib.full.official.h55-s1-d3turbo}, Clef-Flash \res{ib.full.official.h55-s1-clefflash}, and VideoJev-35B-A3B \res{ib.full.official.h55-s1-videojev35b}.
The InteractionBench ranking of the five decision models follows their \sdbench{} means, from 0.736 for \sdm to 0.572 for VideoJev (\cref{tab:ablation}).
Retraining the 4B model with the same videos, base, readout head, and number of updates, but asking each question at a single cutoff, lowers the \sdbench{} mean from \res{sdb.v1.atommean.vt6t50v4b} to \res{sdb.v1.atommean.vt6t50v4bsc}, counting accuracy from \res{sdb.v1.o.a4.exact-acc.vt6t50v4b} to \res{sdb.v1.o.a4.exact-acc.vt6t50v4bsc}, and OVO-Bench from \res{s1.ovo.overall.vt6t50v4b} to \res{s1.ovo.overall.vt6t50v4bsc} (\cref{tab:supervision_variants}). It reports the event at almost every tick, which accounts for its drops on InteractionBench and LiveProBench.
Removing the insufficient-evidence labels lowers abstention AUROC from \res{sdb.v1.o.a7.auroc-answerable.vt6t50v4b} to \res{sdb.v1.o.a7.auroc-answerable.vt6t50v4bnie}.
In the main configuration, the 4B, 2B, and 0.8B models score \res{ib.full.official.h55-s1v-4b}, \res{ib.full.official.h55-s1v-2b}, and \res{ib.full.official.h55-s1v-08b}, in the order of their \sdbench{} means.
With ground-truth readings in place of \sdm, the same harness scores \roundone{\resv{ib.oracle.official.h55-l1}}; the remaining gap lies mostly in decision quality.

\begin{table}[t]
\centering
\caption{\textbf{Supervision variants.} All variants share the 4B base, videos, readout head, and update budget; SDB reports the v1 O atom mean, and subscripts give the change from prefix labels.}

\label{tab:supervision_variants}
\small
\setlength{\tabcolsep}{1.5pt}
\begin{tabularx}{\linewidth}{@{}lYYYYY@{}}
\toprule
Variant & SDB & Count & OVO & IB & LivePro \\
\midrule
\oursrow Prefix labels & \res{sdb.v1.atommean.vt6t50v4b} & \res{sdb.v1.o.a4.exact-acc.vt6t50v4b} & \res{s1.ovo.overall.vt6t50v4b} & \res{ib.full.official.h55-s1v-4b} & \res{liveprobench.full.avg.1fps.system-h55-s1v-4b} \\
Single cutoff & \res{sdb.v1.atommean.vt6t50v4bsc}\dlt{-}{.085} & \res{sdb.v1.o.a4.exact-acc.vt6t50v4bsc}\dlt{-}{.182} & \res{s1.ovo.overall.vt6t50v4bsc}\dlt{-}{2.1} & \res{ib.full.official.h55-s1v-4bsc}\dlt{-}{17.7} & \res{liveprobench.full.avg.1fps.system-h55-s1v-4bsc}\dlt{-}{41.1} \\
No abstention & \res{sdb.v1.atommean.vt6t50v4bnie}\dlt{-}{.004} & \res{sdb.v1.o.a4.exact-acc.vt6t50v4bnie}\dlt{-}{.007} & \res{s1.ovo.overall.vt6t50v4bnie}\dlt{-}{8.3} & \res{ib.full.official.h55-s1v-4bnie}\dlt{-}{1.7} & \res{liveprobench.full.avg.1fps.system-h55-s1v-4bnie}\dlt{+}{1.0} \\
Action labels & \res{sdb.v1.atommean.vt6t50v4bact}\dlt{-}{.254} & \res{sdb.v1.o.a4.exact-acc.vt6t50v4bact}\dlt{-}{.339} & \res{s1.ovo.overall.vt6t50v4bact}\dlt{-}{29.8} & \res{ib.full.official.h55-s1v-4bact}\dlt{-}{8.8} & \res{liveprobench.full.avg.1fps.system-h55-s1v-4bact}\dlt{-}{13.0} \\
\bottomrule
\end{tabularx}
\end{table}

Action labels predict whether to respond, so this variant runs with a binary trigger monitor, which accounts for most of its InteractionBench drop. Under the same monitor, prefix labels still raise LiveProBench from \res{liveprobench.full.avg.1fps.system-h55-s1v-4bact} to \res{liveprobench.full.avg.1fps.system-h55-s1v-4b-binmon}.

\paragraph{One question serves several rules.}
We build 321 request triples from \sdbench{} test streams in which an event recurs: ``tell me when,'' ``tell me each time,'' and ``count how many times'' for the same event, all answered by one closed question (\cref{tab:rule_reuse}).
A single \sdm trajectory reads the benchmark's closed question once per frame and serves all three requests: an EDGE reducer publishes once for the first request and at every event for the each request, and a COUNT over the same EDGE answers the count request.
It uses a third of the model calls of compiling each request separately (\res{rulereuse.count.calls.sd35-shared} against \res{rulereuse.count.calls.sd35-separate}) and scores higher on every request type: first-occurrence hits \res{rulereuse.first.hit.sd35-shared} against \res{rulereuse.first.hit.sd35-separate}, each-occurrence F1 \res{rulereuse.each.f1.sd35-shared} against \res{rulereuse.each.f1.sd35-separate}, and final-count accuracy \res{rulereuse.count.acc.sd35-shared} against \res{rulereuse.count.acc.sd35-separate}.
Separate compilation paraphrases the closed question for each request, which adds early and repeated alerts, and installs counting programs about 6\,s after the request, which misses early occurrences.
The shared trajectory also leads the trigger models, whose final-count accuracy is at most \res{rulereuse.count.acc.onestreamer-4b-native}, and with ground-truth readings the same rules answer every request correctly.
The program structure also matters on InteractionBench (\cref{tab:ablation}). In the main configuration, replacing the program with a single binary ``respond now?'' monitor lowers Track from \res{ib.full.track.official.h55-base} to \res{ib.full.track.official.h55-binmon}, removing the routing of closed questions to \sdm lowers Recall from \res{ib.full.recall.official.h55-base} to \res{ib.full.recall.official.h55-norv2}, and generic host monitors without a planner score \res{ib.full.official.h55-nos2} against \res{ib.full.official.h55-base}.
Four other planners, from 8B to 31B, reach \res{ib.full.official.h55-s2-9b} to \res{ib.full.official.h55-s2-gemma} with the same \sdm.

\begin{table}[t]
\centering
\caption{\textbf{One question, several rules.} 321 streams, each with a first, an each, and a count request over one closed question. Calls are model calls per request.}

\label{tab:rule_reuse}
\small
\setlength{\tabcolsep}{2.2pt}
\begin{tabularx}{\linewidth}{@{}lZ{tabA}Z{tabA}Z{tabB}Z{tabB}Z{tabC}Z{tabC}Z{tabAll}@{}}
\toprule
& \multicolumn{2}{>{\columncolor{tabAm}}c}{First} & \multicolumn{2}{>{\columncolor{tabBm}}c}{Each} & \multicolumn{2}{>{\columncolor{tabCm}}c}{Count} & \\
\cmidrule(lr){2-3}\cmidrule(lr){4-5}\cmidrule(lr){6-7}
Method & Hit $\uparrow$ & Early $\downarrow$ & F1 $\uparrow$ & Rep. $\downarrow$ & Acc. $\uparrow$ & MAE $\downarrow$ & Calls $\downarrow$ \\
\midrule
OneStreamer-4B & \underline{\res{rulereuse.first.hit.onestreamer-4b-native}} & \underline{\res{rulereuse.first.early-fp.onestreamer-4b-native}} & \res{rulereuse.each.f1.onestreamer-4b-native} & \res{rulereuse.each.repeat.onestreamer-4b-native} & \underline{\res{rulereuse.count.acc.onestreamer-4b-native}} & \res{rulereuse.count.mae.onestreamer-4b-native} & \res{rulereuse.count.calls.onestreamer-4b-native} \\
JoyAI-VL-Interaction & \res{rulereuse.first.hit.joyai-vl-interaction-native} & \res{rulereuse.first.early-fp.joyai-vl-interaction-native} & \res{rulereuse.each.f1.joyai-vl-interaction-native} & \res{rulereuse.each.repeat.joyai-vl-interaction-native} & \res{rulereuse.count.acc.joyai-vl-interaction-native} & \res{rulereuse.count.mae.joyai-vl-interaction-native} & \res{rulereuse.count.calls.joyai-vl-interaction-native} \\
AURA-8B & \res{rulereuse.first.hit.aura-8b-native} & \textbf{\res{rulereuse.first.early-fp.aura-8b-native}} & \res{rulereuse.each.f1.aura-8b-native} & \textbf{\res{rulereuse.each.repeat.aura-8b-native}} & \res{rulereuse.count.acc.aura-8b-native} & \res{rulereuse.count.mae.aura-8b-native} & \res{rulereuse.count.calls.aura-8b-native} \\
MOSS-VL-Realtime & \res{rulereuse.first.hit.moss-vl-realtime-native} & \res{rulereuse.first.early-fp.moss-vl-realtime-native} & \res{rulereuse.each.f1.moss-vl-realtime-native} & \res{rulereuse.each.repeat.moss-vl-realtime-native} & \res{rulereuse.count.acc.moss-vl-realtime-native} & \res{rulereuse.count.mae.moss-vl-realtime-native} & \res{rulereuse.count.calls.moss-vl-realtime-native} \\
Qwen3.8-27B, 2\,s polling & \underline{\res{rulereuse.first.hit.qwen38-27b-poll2}} & \res{rulereuse.first.early-fp.qwen38-27b-poll2} & \res{rulereuse.each.f1.qwen38-27b-poll2} & \res{rulereuse.each.repeat.qwen38-27b-poll2} & \res{rulereuse.count.acc.qwen38-27b-poll2} & \textbf{\res{rulereuse.count.mae.qwen38-27b-poll2}} & \res{rulereuse.count.calls.qwen38-27b-poll2} \\
\midrule
\sdm, separate compilation & \res{rulereuse.first.hit.sd35-separate} & \res{rulereuse.first.early-fp.sd35-separate} & \res{rulereuse.each.f1.sd35-separate} & \res{rulereuse.each.repeat.sd35-separate} & \res{rulereuse.count.acc.sd35-separate} & \res{rulereuse.count.mae.sd35-separate} & \res{rulereuse.count.calls.sd35-separate} \\
\oursrow \sdm, one trajectory & \textbf{\res{rulereuse.first.hit.sd35-shared}} & \textbf{\res{rulereuse.first.early-fp.sd35-shared}} & \textbf{\res{rulereuse.each.f1.sd35-shared}} & \res{rulereuse.each.repeat.sd35-shared} & \textbf{\res{rulereuse.count.acc.sd35-shared}} & \underline{\res{rulereuse.count.mae.sd35-shared}} & \textbf{\res{rulereuse.count.calls.sd35-shared}} \\
\quad 4B, one trajectory & \res{rulereuse.first.hit.sd4b-shared} & \res{rulereuse.first.early-fp.sd4b-shared} & \underline{\res{rulereuse.each.f1.sd4b-shared}} & \underline{\res{rulereuse.each.repeat.sd4b-shared}} & \res{rulereuse.count.acc.sd4b-shared} & \res{rulereuse.count.mae.sd4b-shared} & \underline{\res{rulereuse.count.calls.sd4b-shared}} \\
Ground-truth readings & \res{rulereuse.first.hit.oracle-rules} & \res{rulereuse.first.early-fp.oracle-rules} & \res{rulereuse.each.f1.oracle-rules} & \res{rulereuse.each.repeat.oracle-rules} & \res{rulereuse.count.acc.oracle-rules} & \res{rulereuse.count.mae.oracle-rules} & -- \\
\bottomrule
\end{tabularx}
\end{table}

\paragraph{The shared video state is cheap and request-independent.}
Questions about earlier events need the cached history: restricting \sdm to the latest 16 frames lowers \sdbench{} recall from 0.826 to 0.523 and IB Recall from 85.61 to 77.57 in the same harness.
Sharing that history is inexpensive. With prefix caching, a single request costs \res{cost.sd35-seg256.gpus-per-min.n1.h1} GPU-seconds per stream-minute at one minute of history and \res{cost.sd35-seg256.gpus-per-min.n1.h30} at thirty minutes, and one GPU serves \fpeval{round(\resv{cost.sd35-seg256.max-realtime-n.h30},0)} concurrent requests in real time on a thirty-minute stream.
This cost is 50--230$\times$ lower than without prefix caching, and one GPU serves twice as many concurrent requests as polling the 27B planner.
Running a request alongside others changes its decisions no more than re-running it alone.

\paragraph{\sdm transfers to another interaction system.}
We plug \sdm into the released JoyAI-VL-Interaction system, routing alerts, timers, and counts to \sdm with explicit rules and leaving the rest of the system unchanged.
Under JoyAI's own harness, whose baseline differs from \cref{tab:main}, its InteractionBench score rises from \res{ib.full.official.joyai-alone} to \res{ib.full.official.joyai-plugin} with its native model, and by 4.5 to 15.8 points with Qwen3.5-9B, Qwen3-VL-8B, and Qwen3.8-27B as the main model.
With the same Qwen3.8-27B planner, Em-Garde scores \res{ib.full.official.wall.emgarde-q3827b} on InteractionBench, against \res{ib.full.official.qwen38-27b-poll1} for polling that planner.

\paragraph{Operating point.}
Raising $\tau$ from 0.55 to 0.85 lowers the IB score from 56.8 to 52.7 as event coverage falls from 36.9\% to 17.1\% and negative items with speech fall from 28 to 9.

\wrapneed{0.42}
\subsection{Qualitative comparison}
\label{sec:exp_qualitative}

\begin{wrapfigure}{r}{0.5\textwidth}
  \vspace{-10pt}
  \centering
  \includegraphics[width=\linewidth]{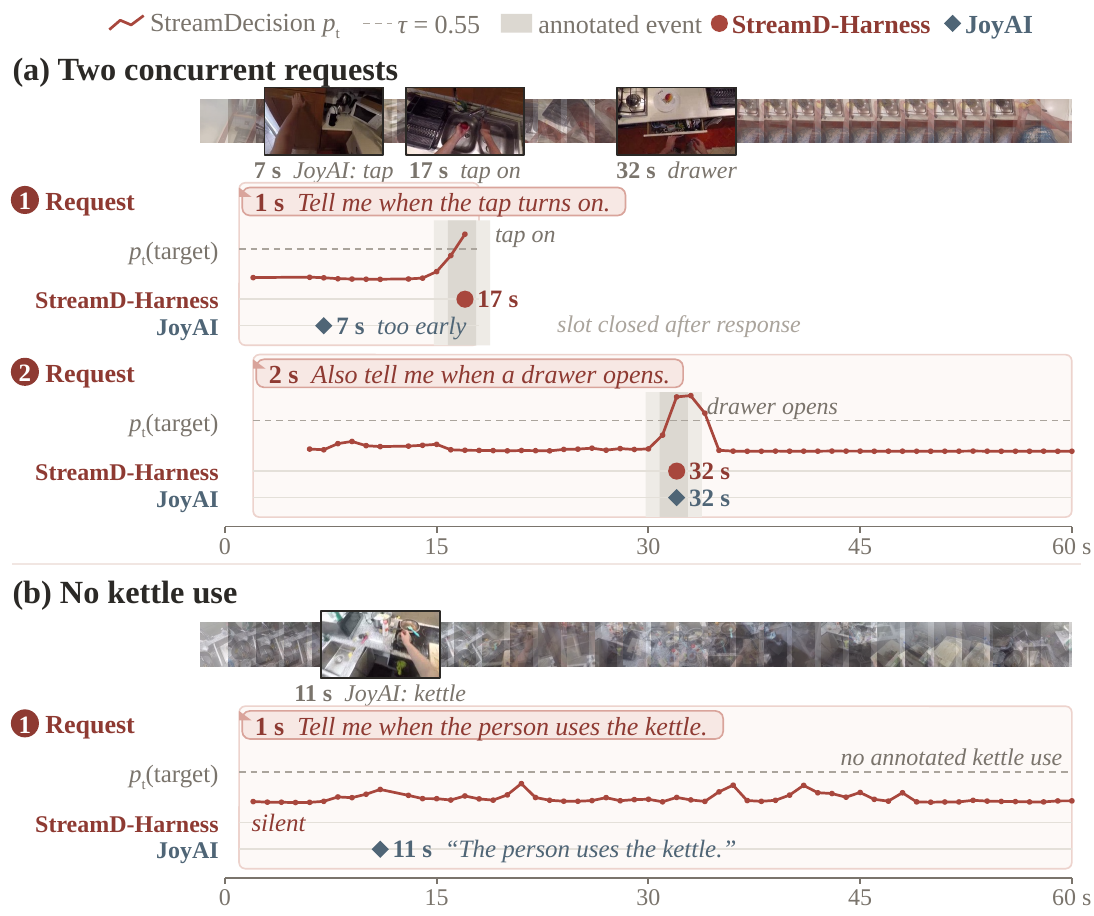}

  \caption{\textbf{\sdharness and JoyAI on the same streams.} Curves show the \sdm probability of each request's target; markers show responses; grey bands mark annotated events.}
  \label{fig:qualitative}
  \vspace{-8pt}
\end{wrapfigure}
We run \sdharness and JoyAI-VL-Interaction~\cite{yao2026joyai} side by side on the same EPIC-KITCHENS-100 validation videos~\cite{damen2022epic} and timed user requests, with a shared 1\,fps frame schedule (\cref{fig:qualitative}).
In (a), two requests issued a second apart become two monitors on the same cache; \sdharness reports the tap at 17\,s and the drawer at 32\,s, inside the annotated events, while JoyAI reports the tap at 7\,s, before it turns on.
In (b), with no kettle use, the kettle probability stays below $\tau$ and \sdharness stays silent, while JoyAI announces kettle use at 11\,s.
Across 70 scored scenarios, \sdharness has the better timing F1 on 29 and JoyAI on 7.

\section{Conclusion}
\label{sec:conclusion}

Proactive video requests can be served by tracking a few closed questions and applying explicit response rules to their evolving answers.
\sdm makes these judgments as frames arrive; it learns from supervision over successive prefixes and reads one video cache shared by concurrent requests.
With these decisions, \sdharness leads the evaluated proactive systems on InteractionBench and IPIBench, gains \roundone{\IBPrimaryGain} points over polling the same planner, and lifts an existing interaction system from \resr{ib.full.official.joyai-alone} to \resr{ib.full.official.joyai-plugin} when plugged in for its alerts, timers, and counts.

\FloatBarrier
\setlength{\bibsep}{2.5pt plus 0.5pt}
\bibliographystyle{assets/plainnat}
\bibliography{references}

\begin{thebibliography}{86}
\providecommand{\natexlab}[1]{#1}
\providecommand{\url}[1]{\texttt{#1}}
\expandafter\ifx\csname urlstyle\endcsname\relax
  \providecommand{\doi}[1]{doi: #1}\else
  \providecommand{\doi}{doi: \begingroup \urlstyle{rm}\Url}\fi

\bibitem[Almeida(2026)]{typesafe2026jev}
Diogo Almeida.
\newblock Introducing {System One Models} \& {Jev}.
\newblock TypeSafe AI Blog, \url{https://typesafe.ai/blog/introducing-system-one-models-and-jev}, 2026.
\newblock Blog post, 2026.

\bibitem[Bai et~al.(2025)Bai, Cai, Chen, Chen, Chen, Cheng, Deng, Ding, Gao, Ge, et~al.]{qwen3vl2025}
Shuai Bai, Yuxuan Cai, Ruizhe Chen, Keqin Chen, Xionghui Chen, Zesen Cheng, Lianghao Deng, Wei Ding, Chang Gao, Chunjiang Ge, et~al.
\newblock {Qwen3-VL} technical report.
\newblock \emph{arXiv preprint arXiv:2511.21631}, 2025.

\bibitem[Brier(1950)]{brier1950verification}
Glenn~W. Brier.
\newblock Verification of forecasts expressed in terms of probability.
\newblock \emph{Mon. Weather Rev.}, 78\penalty0 (1):\penalty0 1--3, 1950.
\newblock \doi{10.1175/1520-0493(1950)078<0001:VOFEIT>2.0.CO;2}.

\bibitem[Chatterjee et~al.(2026)Chatterjee, Pang, Sener, Song, and Yao]{spotbench2026}
Dibyadip Chatterjee, Zhanzhong Pang, Fadime Sener, Yale Song, and Angela Yao.
\newblock Don't pause! {E}very prediction matters in a streaming video.
\newblock \emph{arXiv preprint arXiv:2604.24317}, 2026.

\bibitem[Chen et~al.(2024)Chen, Lv, Wu, Lin, Song, Gao, Liu, Gao, Mao, and Shou]{chen2024videollmonline}
Joya Chen, Zhaoyang Lv, Shiwei Wu, Kevin~Qinghong Lin, Chenan Song, Difei Gao, Jia-Wei Liu, Ziteng Gao, Dongxing Mao, and Mike~Zheng Shou.
\newblock {VideoLLM-online}: {O}nline video large language model for streaming video.
\newblock In \emph{CVPR}, 2024.

\bibitem[Chen et~al.(2025)Chen, Zeng, Lin, Li, Ma, and Shou]{chen2025livecc}
Joya Chen, Ziyun Zeng, Yiqi Lin, Wei Li, Zejun Ma, and Mike~Zheng Shou.
\newblock {LiveCC}: {L}earning video {LLM} with streaming speech transcription at scale.
\newblock In \emph{CVPR}, 2025.

\bibitem[Chen et~al.(2026)Chen, Reneau, and Flansburg]{cloudflare2026clef}
Michelle Chen, Alex Reneau, and Kevin Flansburg.
\newblock Introducing {Clef}: {O}ur open-source decision models, and new {RL} fine-tuning platform.
\newblock Cloudflare Blog, \url{https://blog.cloudflare.com/clef-decision-models/}, 2026.

\bibitem[Cui et~al.(2026{\natexlab{a}})Cui, Luo, Wang, Chen, Li, Zhang, Wang, and Wei]{cui2026p3ibench}
Boyu Cui, Junhao Luo, Zhihao Wang, Linghan Chen, Zejun Li, Jiwen Zhang, Siyuan Wang, and Zhongyu Wei.
\newblock From perception to prediction and intervention: {B}enchmarking proactive video assistants in real-life scenarios.
\newblock \emph{arXiv preprint arXiv:2610.21568}, 2026{\natexlab{a}}.

\bibitem[Cui et~al.(2026{\natexlab{b}})Cui, Xu, Wang, Yu, Sun, Xu, Wang, He, Ma, Cai, Gui, Zhang, Sun, Huang, Chen, Lin, Liu, Gui, Han, Wen, Liu, Wang, Zhang, Wei, Chen, Li, Fang, Zhou, Li, Zeng, Xiao, Lin, Han, Sun, Liu, and Yao]{cui2026minicpmo}
Junbo Cui, Bokai Xu, Chongyi Wang, Tianyu Yu, Weiyue Sun, Yingjing Xu, Tianran Wang, Zhihui He, Wenshuo Ma, Tianchi Cai, Jiancheng Gui, Luoyuan Zhang, Xian Sun, Fuwei Huang, Moye Chen, Zhuo Lin, Hanyu Liu, Qingxin Gui, Qingzhe Han, Yuyang Wen, Huiping Liu, Rongkang Wang, Yaqi Zhang, Hongliang Wei, Chi Chen, You Li, Kechen Fang, Jie Zhou, Yuxuan Li, Guoyang Zeng, Chaojun Xiao, Yankai Lin, Xu~Han, Maosong Sun, Zhiyuan Liu, and Yuan Yao.
\newblock {MiniCPM-o 4.5}: {T}owards real-time full-duplex omni-modal interaction.
\newblock \emph{arXiv preprint arXiv:2604.27393}, 2026{\natexlab{b}}.

\bibitem[Damen et~al.(2022)Damen, Doughty, Farinella, Furnari, Kazakos, Ma, Moltisanti, Munro, Perrett, Price, and Wray]{damen2022epic}
Dima Damen, Hazel Doughty, Giovanni~Maria Farinella, Antonino Furnari, Evangelos Kazakos, Jian Ma, Davide Moltisanti, Jonathan Munro, Toby Perrett, Will Price, and Michael Wray.
\newblock Rescaling egocentric vision: {C}ollection, pipeline and challenges for {EPIC-KITCHENS-100}.
\newblock \emph{IJCV}, 130\penalty0 (1):\penalty0 33--55, 2022.
\newblock \doi{10.1007/s11263-021-01531-2}.

\bibitem[Di et~al.(2025)Di, Yu, Zhang, Li, Zhong, Cheng, Li, He, Shu, and Jiang]{di2025rekv}
Shangzhe Di, Zhelun Yu, Guanghao Zhang, Haoyuan Li, Tao Zhong, Hao Cheng, Bolin Li, Wanggui He, Fangxun Shu, and Hao Jiang.
\newblock Streaming video question-answering with in-context video {KV}-cache retrieval.
\newblock In \emph{ICLR}, 2025.

\bibitem[Ding et~al.(2025)Ding, Wu, Yang, Jiang, Zhang, Bai, Chen, and Cao]{ding2025streammind}
Xin Ding, Hao Wu, Yifan Yang, Shiqi Jiang, Qianxi Zhang, Donglin Bai, Zhibo Chen, and Ting Cao.
\newblock {StreamMind}: {U}nlocking full frame rate streaming video dialogue through event-gated cognition.
\newblock In \emph{ICCV}, 2025.

\bibitem[Du et~al.(2026{\natexlab{a}})Du, Wan, Guan, Chen, Jiang, and Jiang]{du2026liveopsd}
Kaixuan Du, Xin Wan, Dai Guan, Ming Chen, Xiaoxi Jiang, and Guanjun Jiang.
\newblock {Live-OPSD}: {O}n-policy self-distillation for proactive streaming large video models.
\newblock \emph{arXiv preprint arXiv:2610.36959}, 2026{\natexlab{a}}.

\bibitem[Du et~al.(2026{\natexlab{b}})Du, Wan, Zhang, Cao, Guan, Chen, and Wang]{liveprobench2026}
Kaixuan Du, Xin Wan, Hang Zhang, Meng Cao, Dai Guan, Ming Chen, and YuKun Wang.
\newblock {LiveProBench}: {C}an streaming video models really interact like humans?
\newblock \emph{arXiv preprint arXiv:2609.12658}, 2026{\natexlab{b}}.

\bibitem[{Fastino}(2026)]{fastino2026glide}
{Fastino}.
\newblock {GLiDE}.
\newblock Model card, \url{https://huggingface.co/fastino/GLiDE-27B/tree/glide-v1.2}, 2026.
\newblock Version 1.2.

\bibitem[Geuter et~al.(2026)Geuter, Cheng, and Alvarez-Melis]{geuter2026innerjev}
Jonathan Geuter, Andrew Cheng, and David Alvarez-Melis.
\newblock Releasing the inner {Jev}: A simple recipe for open decision models.
\newblock \emph{arXiv preprint arXiv:2610.17205}, 2026.

\bibitem[Gong et~al.(2026)Gong, Kang, Yan, Chen, Zheng, Zhang, Zhuge, Ruan, Lu, and Huang]{gong2026grove}
Sitong Gong, Caixin Kang, Tianyu Yan, Guo Chen, Bo~Zheng, Kaipeng Zhang, Yunzhi Zhuge, Xiang Ruan, Huchuan Lu, and Yifei Huang.
\newblock {GROVE}: {G}rowing and reasoning over temporally stratified memory from streaming video experience.
\newblock \emph{arXiv preprint arXiv:2608.02392}, 2026.

\bibitem[Grauman et~al.(2022)Grauman, Westbury, Byrne, Chavis, Furnari, Girdhar, Hamburger, Jiang, Liu, Liu, Martin, Nagarajan, Radosavovic, Ramakrishnan, Ryan, Sharma, Wray, Xu, Xu, Zhao, Bansal, Batra, Cartillier, Crane, Do, Doulaty, Erapalli, Feichtenhofer, Fragomeni, Fu, Gebreselasie, Gonz{\'a}lez, Hillis, Huang, Huang, Jia, Khoo, Kol{\'a}{\v r}, Kottur, Kumar, Landini, Li, Li, Li, Mangalam, Modhugu, Munro, Murrell, Nishiyasu, Price, Ruiz~Puentes, Ramazanova, Sari, Somasundaram, Southerland, Sugano, Tao, Vo, Wang, Wu, Yagi, Zhao, Zhu, Arbel{\'a}ez, Crandall, Damen, Farinella, Fuegen, Ghanem, Ithapu, Jawahar, Joo, Kitani, Li, Newcombe, Oliva, Park, Rehg, Sato, Shi, Shou, Torralba, Torresani, Yan, and Malik]{grauman2022ego4d}
Kristen Grauman, Andrew Westbury, Eugene Byrne, Zachary Chavis, Antonino Furnari, Rohit Girdhar, Jackson Hamburger, Hao Jiang, Miao Liu, Xingyu Liu, Miguel Martin, Tushar Nagarajan, Ilija Radosavovic, Santhosh~Kumar Ramakrishnan, Fiona Ryan, Jayant Sharma, Michael Wray, Mengmeng Xu, Eric~Zhongcong Xu, Chen Zhao, Siddhant Bansal, Dhruv Batra, Vincent Cartillier, Sean Crane, Tien Do, Morrie Doulaty, Akshay Erapalli, Christoph Feichtenhofer, Adriano Fragomeni, Qichen Fu, Abrham Gebreselasie, Cristina Gonz{\'a}lez, James Hillis, Xuhua Huang, Yifei Huang, Wenqi Jia, Weslie Khoo, J{\'a}chym Kol{\'a}{\v r}, Satwik Kottur, Anurag Kumar, Federico Landini, Chao Li, Yanghao Li, Zhenqiang Li, Karttikeya Mangalam, Raghava Modhugu, Jonathan Munro, Tullie Murrell, Takumi Nishiyasu, Will Price, Paola Ruiz~Puentes, Merey Ramazanova, Leda Sari, Kiran Somasundaram, Audrey Southerland, Yusuke Sugano, Ruijie Tao, Minh Vo, Yuchen Wang, Xindi Wu, Takuma Yagi, Ziwei Zhao, Yunyi Zhu, Pablo Arbel{\'a}ez, David Crandall, Dima Damen,
  Giovanni~Maria Farinella, Christian Fuegen, Bernard Ghanem, Vamsi~Krishna Ithapu, C.~V. Jawahar, Hanbyul Joo, Kris Kitani, Haizhou Li, Richard Newcombe, Aude Oliva, Hyun~Soo Park, James~M. Rehg, Yoichi Sato, Jianbo Shi, Mike~Zheng Shou, Antonio Torralba, Lorenzo Torresani, Mingfei Yan, and Jitendra Malik.
\newblock {Ego4D}: {A}round the world in 3,000 hours of egocentric video.
\newblock In \emph{CVPR}, 2022.
\newblock \doi{10.1109/CVPR52688.2022.01842}.

\bibitem[Guo et~al.(2026)Guo, Chen, Zhu, Ji, Jiang, Zhong, and Zhang]{pace2026}
Siqi Guo, Yuxia Chen, Wenbo Zhu, Yangguang Ji, Zhenxiang Jiang, Teng Zhong, and Yu~Zhang.
\newblock {PACE}: {P}lan, attend, check, and emit for training-free response timing in streaming video understanding.
\newblock \emph{arXiv preprint arXiv:2610.28323}, 2026.

\bibitem[Gupta and Kembhavi(2023)]{gupta2023visprog}
Tanmay Gupta and Aniruddha Kembhavi.
\newblock {Visual Programming}: {C}ompositional visual reasoning without training.
\newblock In \emph{CVPR}, 2023.

\bibitem[Hendricks et~al.(2017)Hendricks, Wang, Shechtman, Sivic, Darrell, and Russell]{hendricks2017localizing}
Lisa~Anne Hendricks, Oliver Wang, Eli Shechtman, Josef Sivic, Trevor Darrell, and Bryan Russell.
\newblock Localizing moments in video with natural language.
\newblock In \emph{ICCV}, 2017.
\newblock \doi{10.1109/ICCV.2017.618}.

\bibitem[Hu et~al.(2022)Hu, Shen, Wallis, Allen-Zhu, Li, Wang, Wang, and Chen]{hu2022lora}
Edward~J. Hu, Yelong Shen, Phillip Wallis, Zeyuan Allen-Zhu, Yuanzhi Li, Shean Wang, Lu~Wang, and Weizhu Chen.
\newblock {LoRA}: {L}ow-rank adaptation of large language models.
\newblock In \emph{ICLR}, 2022.

\bibitem[Huang et~al.(2025)Huang, Li, Li, Wang, Zeng, Liang, Wu, Chen, Li, and Wang]{ovbench2025}
Zhenpeng Huang, Xinhao Li, Jiaqi Li, Jing Wang, Xiangyu Zeng, Cheng Liang, Tao Wu, Xi~Chen, Liang Li, and Limin Wang.
\newblock Online video understanding: {OVBench} and {VideoChat-Online}.
\newblock In \emph{CVPR}, 2025.

\bibitem[Huang et~al.(2026)Huang, Bao, Li, Gao, Liu, Li, Shen, Li, Wang, Wang, and He]{huang2026wti}
Ziheng Huang, Yicheng Bao, Xueheng Li, Zhenkun Gao, Bangwei Liu, Kunquan Li, Yuxiang Shen, Bangyan Li, Xuejiao Wang, Changbo Wang, and Gaoqi He.
\newblock {Watch-Think-Interact}: {B}ootstrapping long-horizon multi-turn streaming video reasoning with reinforcement learning.
\newblock \emph{arXiv preprint arXiv:2609.37035}, 2026.

\bibitem[Kim et~al.(2026)Kim, Lee, Rehg, Kim, and Ro]{kim2026stride}
Junho Kim, Hosu Lee, James~M. Rehg, Minsu Kim, and Yong~Man Ro.
\newblock {STRIDE}: {W}hen to speak meets sequence denoising for streaming video understanding.
\newblock In \emph{ECCV}, 2026.
\newblock \doi{10.1007/978-3-032-37602-2_3}.

\bibitem[Kim et~al.(2025)Kim, Shim, Choi, and Chang]{kim2025infinipotv}
Minsoo Kim, Kyuhong Shim, Jungwook Choi, and Simyung Chang.
\newblock {InfiniPot-V}: {M}emory-constrained {KV} cache compression for streaming video understanding.
\newblock In \emph{NeurIPS}, 2025.
\newblock \doi{10.52202/085713-4639}.

\bibitem[Kirkby et~al.(2026)Kirkby, Psenka, Villeneuve, Sharma, and O'Neill]{baseten2026mammoth}
Max Kirkby, Michael Psenka, Thomas Villeneuve, Aaryam Sharma, and Charles O'Neill.
\newblock {mammoth-1} and {elephant-1}: {F}rontier decision models.
\newblock Technical report, \url{https://labs.baseten.co/articles/mammoth-1-and-elephant-1-frontier-decision-models}, 2026.

\bibitem[Kwon et~al.(2023)Kwon, Li, Zhuang, Sheng, Zheng, Yu, Gonzalez, Zhang, and Stoica]{kwon2023vllm}
Woosuk Kwon, Zhuohan Li, Siyuan Zhuang, Ying Sheng, Lianmin Zheng, Cody~Hao Yu, Joseph~E. Gonzalez, Hao Zhang, and Ion Stoica.
\newblock Efficient memory management for large language model serving with {PagedAttention}.
\newblock In \emph{SOSP}, 2023.
\newblock \doi{10.1145/3600006.3613165}.

\bibitem[Lei et~al.(2021)Lei, Berg, and Bansal]{lei2021qvhighlights}
Jie Lei, Tamara~L. Berg, and Mohit Bansal.
\newblock Detecting moments and highlights in videos via natural language queries.
\newblock In \emph{NeurIPS}, 2021.

\bibitem[Li et~al.(2026{\natexlab{a}})Li, Xiao, Yue, Xu, Yao, Li, Fu, Ju, Luan, and Jin]{li2026streampro}
Ao~Li, Zihan Xiao, Zihao Yue, Boshen Xu, Linli Yao, Jiaze Li, Pei Fu, Jianzhong Ju, Jian Luan, and Qin Jin.
\newblock {StreamPro}: {F}rom reactive perception to proactive decision-making in streaming video.
\newblock \emph{arXiv preprint arXiv:2605.16381}, 2026{\natexlab{a}}.

\bibitem[Li et~al.(2026{\natexlab{b}})Li, Chen, Song, Lei, Zhang, Yan, Pan, and Liu]{ipibench2026}
Jinzhao Li, Yinuo Chen, Wenxuan Song, Yijia Lei, Yichi Zhang, Honglei Yan, Panwang Pan, and Miao Liu.
\newblock {IPIBench}: {E}valuating interactive proactive intelligence of {MLLMs} under continuous streams.
\newblock \emph{arXiv preprint arXiv:2605.27074}, 2026{\natexlab{b}}.

\bibitem[Li et~al.(2026{\natexlab{c}})Li, Xu, Wu, Wang, Lei, Ji, Chen, Huang, Zhang, Ye, Zhong, Yan, Pan, Wang, Li, and Liu]{li2026alive}
Jinzhao Li, Yuan Xu, Jinxuan Wu, Yukun Wang, Yijia Lei, Hanyu Ji, Yinuo Chen, Zining Huang, Chi Zhang, Hang Ye, Yiwu Zhong, Honglei Yan, Panwang Pan, Yizhou Wang, Yin Li, and Miao Liu.
\newblock {ALIVE}: {M}aking streaming video models interactive.
\newblock \emph{arXiv preprint arXiv:2611.21366}, 2026{\natexlab{c}}.

\bibitem[Li et~al.(2026{\natexlab{d}})Li, Zhu, Zeng, Dong, Wu, Zhang, Yang, Ma, Zhang, Shi, Chen, Chen, Huang, Zhang, Ouyang, Sui, Yan, Xu, Wang, He, Zhang, Wang, Qiao, Wang, Liu, Chen, and Wang]{wang2026videochat3}
Xinhao Li, Yuhan Zhu, Xiangyu Zeng, Yuhao Dong, Haoning Wu, Zhiqiu Zhang, Yuandong Yang, Changlian Ma, Qingyu Zhang, Yansong Shi, Xinyu Chen, Haoran Chen, Zizheng Huang, Jun Zhang, Kun Ouyang, Lin Sui, Ziang Yan, Yicheng Xu, Chenting Wang, Yinan He, Hongjie Zhang, Yi~Wang, Yu~Qiao, Yali Wang, Ziwei Liu, Kai Chen, and Limin Wang.
\newblock {VideoChat3}: {F}ully open video {MLLM} for efficient and generalist video understanding.
\newblock \emph{arXiv preprint arXiv:2607.14935}, 2026{\natexlab{d}}.

\bibitem[Li et~al.(2026{\natexlab{e}})Li, Liu, Zang, Shi, Fu, Hao, and Lu]{li-etal-2026-ovo}
Yifei Li, Pengyiang Liu, Yuhang Zang, Zhongyue Shi, Qi~Fu, Hongye Hao, and Jiwen Lu.
\newblock {OVO}-{S}-bench: A hierarchical benchmark for streaming spatial intelligence in multimodal {LLM}s.
\newblock In \emph{Proceedings of the 2026 Conference on Empirical Methods in Natural Language Processing}, pages 53894--53941, Budapest, Hungary, 2026{\natexlab{e}}. Association for Computational Linguistics.
\newblock \doi{10.18653/2026.emnlp-main.2374}.
\newblock \url{https://aclanthology.org/2026.emnlp-main.2374/}.

\bibitem[Li and Wagle(2026)]{li2026llmasjev}
Yinheng Li and Justin Wagle.
\newblock {LLM-as-Jev}: {LLMs} are already {Jev}-style decision models -- when and how to fine-tune them.
\newblock \emph{arXiv preprint arXiv:2610.02076}, 2026.

\bibitem[Lin et~al.(2026)Lin, Fang, Chen, Cheng, Wan, Luo, Wang, Li, Liu, and Sun]{lin2024streamingbench}
Junming Lin, Zheng Fang, Chi Chen, Haoxuan Cheng, Zihao Wan, Fuwen Luo, Ziyue Wang, Peng Li, Yang Liu, and Maosong Sun.
\newblock {StreamingBench}: {A}ssessing the gap for {MLLMs} to achieve streaming video understanding.
\newblock In \emph{ICASSP}, 2026.
\newblock \doi{10.1109/ICASSP55912.2026.11463959}.

\bibitem[Liu et~al.(2026{\natexlab{a}})Liu, Lai, Yang, Liu, Hou, Cao, Wang, Fan, Wang, Liu, Peng, Song, Lin, Wang, Lai, and Tang]{liu2026streamvibe}
Chengzhi Liu, Yuxiang Lai, Yuzhe Yang, Yanqing Liu, Jiheng Hou, Yue Cao, Haonan Wang, Ruixi Fan, Lan Wang, Sheng Liu, Songyou Peng, Yale Song, Kevin~Qinghong Lin, Xin~Eric Wang, Jui-Hsin Lai, and Youbao Tang.
\newblock {StreamVibe}: {P}roactive video agents for evolving user intent.
\newblock \emph{arXiv preprint arXiv:2610.34662}, 2026{\natexlab{a}}.

\bibitem[Liu et~al.(2026{\natexlab{b}})Liu, Shi, Hao, Fu, Bi, Zhang, Hu, Wang, Huang, and Liu]{svcbench2026}
Pengyiang Liu, Zhongyue Shi, Hongye Hao, Qi~Fu, Xueting Bi, Siwei Zhang, Xiaoyang Hu, Zitian Wang, Linjiang Huang, and Si~Liu.
\newblock {SVCBench}: A streaming video counting benchmark for spatial-temporal state maintenance.
\newblock In \emph{ECCV}, 2026{\natexlab{b}}.
\newblock \doi{10.1007/978-3-032-37044-0_29}.

\bibitem[Liu et~al.(2026{\natexlab{c}})Liu, Guo, Li, Zhen, He, Ji, Ren, Zhang, Lu, and Liu]{liu2026thinkstream}
Zikang Liu, Longteng Guo, Handong Li, Ru~Zhen, Xingjian He, Ruyi Ji, Xiaoming Ren, Yanhao Zhang, Haonan Lu, and Jing Liu.
\newblock Thinking in streaming video.
\newblock In \emph{ECCV}, 2026{\natexlab{c}}.

\bibitem[Lu et~al.(2026)Lu, Bo, Chen, Li, Guo, Guan, Liu, Xu, Sun, Sun, Liu, and Li]{lu2026aura}
Xudong Lu, Yang Bo, Jinpeng Chen, Shuhan Li, Xintong Guo, Huankang Guan, Fang Liu, Dunyuan Xu, Peiwen Sun, Heyang Sun, Rui Liu, and Hongsheng Li.
\newblock {AURA}: {A}lways-on understanding and real-time assistance via video streams.
\newblock \emph{arXiv preprint arXiv:2604.04184}, 2026.

\bibitem[Ma et~al.(2026)Ma, Tang, Guo, Han, Xu, He, Wang, Wang, Chen, Yu, and Liu]{ma2026responseg1}
Ke~Ma, Jiaqi Tang, Bin Guo, Xueting Han, Ruonan Xu, Qingfeng He, Ziheng Wang, Xu~Wang, Qifeng Chen, Zhiwen Yu, and Yunhao Liu.
\newblock {Response-G1}: {E}xplicit scene graph modeling for proactive streaming video understanding.
\newblock In \emph{ACL}, 2026.
\newblock \doi{10.18653/v1/2026.acl-long.2042}.

\bibitem[Niu et~al.(2025)Niu, Li, Miao, Ge, Zhou, He, Dong, Duan, Ding, Qian, Zhang, Zang, Cao, He, and Wang]{li2025ovobench}
Junbo Niu, Yifei Li, Ziyang Miao, Chunjiang Ge, Yuanhang Zhou, Qihao He, Xiaoyi Dong, Haodong Duan, Shuangrui Ding, Rui Qian, Pan Zhang, Yuhang Zang, Yuhang Cao, Conghui He, and Jiaqi Wang.
\newblock {OVO-Bench}: {H}ow far is your {Video-LLMs} from real-world online video understanding?
\newblock In \emph{CVPR}, 2025.

\bibitem[Orantqing et~al.(2026)Orantqing, Ji, Tong, Zuo, Fu, Cao, Li, Wu, Franz, Evan, Veyra, Pan, Lu, Yang, Xie, Tan, Shen, Yang, Wang, Sun, Yves, and Zhao]{gander2026}
Orantqing, Shengpeng Ji, Junlong Tong, Jialong Zuo, Dongjie Fu, Di~Cao, Yangzhuo Li, Shangda Wu, Franz, Evan, Theron Veyra, Changhao Pan, Jingyu Lu, Dongchao Yang, Zhifei Xie, Yang Tan, Xiaoyu Shen, Xiaoda Yang, Wenfu Wang, Teddy Sun, Steve Yves, and Zhou Zhao.
\newblock Multimodal duplex interaction agent.
\newblock \emph{arXiv preprint arXiv:2609.08977}, 2026.

\bibitem[P{\u a}tr{\u a}ucean et~al.(2023)P{\u a}tr{\u a}ucean, Smaira, Gupta, Continente, Markeeva, Banarse, Koppula, Heyward, Malinowski, Yang, Doersch, Matejovicova, Sulsky, Miech, Frechette, Klimczak, Koster, Zhang, Winkler, Aytar, Osindero, Damen, Zisserman, and Carreira]{patraucean2023perception}
Viorica P{\u a}tr{\u a}ucean, Lucas Smaira, Ankush Gupta, Adri{\`a}~Recasens Continente, Larisa Markeeva, Dylan Banarse, Skanda Koppula, Joseph Heyward, Mateusz Malinowski, Yi~Yang, Carl Doersch, Tatiana Matejovicova, Yury Sulsky, Antoine Miech, Alex Frechette, Hanna Klimczak, Raphael Koster, Junlin Zhang, Stephanie Winkler, Yusuf Aytar, Simon Osindero, Dima Damen, Andrew Zisserman, and Jo{\~a}o Carreira.
\newblock {Perception Test}: A diagnostic benchmark for multimodal video models.
\newblock In \emph{NeurIPS Datasets and Benchmarks}, 2023.
\newblock \doi{10.52202/075280-1852}.

\bibitem[{Perplexity AI}(2026)]{perplexity2026decider}
{Perplexity AI}.
\newblock {pplx-decider-v1.2}.
\newblock Model card, \url{https://huggingface.co/perplexity-ai/pplx-decider-v1.2}, 2026.

\bibitem[Pimpalgaonkar et~al.(2026)Pimpalgaonkar, Devic, Kumar, Dalal, and Sathiamoorthy]{bespokelabs2026nimblev4max}
Shreyas Pimpalgaonkar, Sid Devic, Mrinal Kumar, Pratik Dalal, and Mahesh Sathiamoorthy.
\newblock {Nimble-v4-max}.
\newblock Bespoke Labs model card, \url{https://huggingface.co/bespokelabs/Nimble-v4-max/tree/v4.0}, 2026.
\newblock Version 4.0.

\bibitem[Qian et~al.(2025)Qian, Ding, Dong, Zhang, Zang, Cao, Lin, and Wang]{qian2025dispider}
Rui Qian, Shuangrui Ding, Xiaoyi Dong, Pan Zhang, Yuhang Zang, Yuhang Cao, Dahua Lin, and Jiaqi Wang.
\newblock {Dispider}: {E}nabling video {LLMs} with active real-time interaction via disentangled perception, decision, and reaction.
\newblock In \emph{CVPR}, 2025.

\bibitem[{Qwen Team}(2026{\natexlab{a}})]{qwen2026qwen35}
{Qwen Team}.
\newblock {Qwen3.5}: {T}owards native multimodal agents.
\newblock Qwen model cards, \url{https://huggingface.co/Qwen/Qwen3.5-4B} and \url{https://huggingface.co/Qwen/Qwen3.5-9B}, 2026{\natexlab{a}}.

\bibitem[{Qwen Team}(2026{\natexlab{b}})]{qwen2026qwen38}
{Qwen Team}.
\newblock {Qwen3.8-27B}.
\newblock Qwen model card, \url{https://huggingface.co/Qwen/Qwen3.8-27B}, 2026{\natexlab{b}}.

\bibitem[{Qwen Team}(2026{\natexlab{c}})]{qwen36}
{Qwen Team}.
\newblock {Qwen3.6-35B-A3B}: {A}gentic coding power, now open to all.
\newblock \url{https://qwen.ai/blog?id=qwen3.6-35b-a3b}, 2026{\natexlab{c}}.
\newblock Model card: \url{https://huggingface.co/Qwen/Qwen3.6-35B-A3B}.

\bibitem[Ranasinghe et~al.(2026)Ranasinghe, Zhou, Reilly, Xue, Yang, Niebles, Savarese, and Xu]{ranasinghe2026bliplive}
Kanchana Ranasinghe, Honglu Zhou, Dominick Reilly, Le~Xue, Shusheng Yang, Juan~Carlos Niebles, Silvio Savarese, and Ran Xu.
\newblock {BLIP-Live}: {B}alancing timeliness \& firing precision in proactive streaming video agents.
\newblock \emph{arXiv preprint arXiv:2611.21553}, 2026.

\bibitem[Shen et~al.(2026)Shen, Tian, Yang, and Liu]{shen2026simplestream}
Yujiao Shen, Shulin Tian, Jingkang Yang, and Ziwei Liu.
\newblock A simple baseline for streaming video understanding.
\newblock \emph{arXiv preprint arXiv:2604.02317}, 2026.

\bibitem[Shi et~al.(2026)Shi, Zhao, Jiang, Zeng, Wang, and Wang]{river2026}
Yansong Shi, Qingsong Zhao, Tianxiang Jiang, Xiangyu Zeng, Yi~Wang, and Limin Wang.
\newblock {RIVER}: A real-time interaction benchmark for video {LLMs}.
\newblock In \emph{ICLR}, 2026.

\bibitem[Sigurdsson et~al.(2016)Sigurdsson, Varol, Wang, Farhadi, Laptev, and Gupta]{sigurdsson2016charades}
Gunnar~A. Sigurdsson, G{\"u}l Varol, Xiaolong Wang, Ali Farhadi, Ivan Laptev, and Abhinav Gupta.
\newblock {Hollywood} in homes: {C}rowdsourcing data collection for activity understanding.
\newblock In \emph{ECCV}, 2016.
\newblock \doi{10.1007/978-3-319-46448-0_31}.

\bibitem[Song et~al.(2026)Song, Yu, Xu, Su, Xu, Chai, Tang, Deng, Xu, and Gu]{song2026interactionbench}
Enxin Song, Suhao Yu, Yifei Xu, Barbara Su, Weili Xu, Wenhao Chai, Yao Tang, Jie Deng, Haiyang Xu, and Jiatao Gu.
\newblock {InteractionBench}: A real-time interaction benchmark for streaming video systems.
\newblock \emph{arXiv preprint arXiv:2610.05775}, 2026.

\bibitem[Sur{\'\i}s et~al.(2023)Sur{\'\i}s, Menon, and Vondrick]{suris2023vipergpt}
D{\'\i}dac Sur{\'\i}s, Sachit Menon, and Carl Vondrick.
\newblock {ViperGPT}: {V}isual inference via {Python} execution for reasoning.
\newblock In \emph{ICCV}, 2023.

\bibitem[Tang et~al.(2019)Tang, Ding, Rao, Zheng, Zhang, Zhao, Lu, and Zhou]{tang2019coin}
Yansong Tang, Dajun Ding, Yongming Rao, Yu~Zheng, Danyang Zhang, Lili Zhao, Jiwen Lu, and Jie Zhou.
\newblock {COIN}: A large-scale dataset for comprehensive instructional video analysis.
\newblock In \emph{CVPR}, 2019.
\newblock \doi{10.1109/CVPR.2019.00130}.

\bibitem[{vLLM Semantic Router Team}(2026)]{d3turbo2026}
{vLLM Semantic Router Team}.
\newblock {d3-turbo}: A multimodal decision model that reads once.
\newblock Model card, \url{https://huggingface.co/vllm-sr/d3-turbo/tree/v1.1}, 2026.
\newblock Version 1.1.

\bibitem[Wang et~al.(2026{\natexlab{a}})Wang, Li, Gao, Lin, Xu, and He]{provmem2026}
Bingbing Wang, Jing Li, Han Gao, Yishi Lin, Ruifeng Xu, and Peng He.
\newblock {ProV-Mem}: {P}roactive memory for streaming video question answering.
\newblock \emph{arXiv preprint arXiv:2610.23998}, 2026{\natexlab{a}}.

\bibitem[Wang et~al.(2025{\natexlab{a}})Wang, Feng, Lai, Xu, Li, Ge, Dehghan, Cao, and Huang]{wang2025streambridge}
Haibo Wang, Bo~Feng, Zhengfeng Lai, Mingze Xu, Shiyu Li, Weifeng Ge, Afshin Dehghan, Meng Cao, and Ping Huang.
\newblock {StreamBridge}: {T}urning your offline video large language model into a proactive streaming assistant.
\newblock In \emph{NeurIPS}, 2025{\natexlab{a}}.
\newblock \doi{10.52202/085713-4406}.

\bibitem[Wang et~al.(2026{\natexlab{b}})Wang, Tan, Zhou, Zhou, Chen, He, Zeng, Cheng, Wang, Qian, Wang, Huang, Gao, Huang, Cao, Ran, Liu, Zhu, Wang, Tian, Liu, Ye, Wang, Jiang, Feng, Fei, Li, Chen, Gao, Cheng, Li, and Qiu]{wang2026mossvl}
Pengyu Wang, Chenkun Tan, Shaojun Zhou, Qirui Zhou, Yanxin Chen, Xingyang He, Huazheng Zeng, Jijun Cheng, Chenghao Wang, Xiaomeng Qian, Pengfei Wang, Zhan Huang, Shanqing Gao, Wei Huang, Longjun Cao, Wu~Ran, Jie Liu, Changtai Zhu, Hongkai Wang, Yixian Tian, Chenghao Liu, Zhen Ye, Xinghao Wang, Botian Jiang, Guoguo Feng, Zhaoye Fei, Ruixiao Li, Mingshu Chen, Yang Gao, Qinyuan Cheng, Shimin Li, and Xipeng Qiu.
\newblock {MOSS-VL} technical report.
\newblock \emph{arXiv preprint arXiv:2608.15045}, 2026{\natexlab{b}}.

\bibitem[Wang et~al.(2025{\natexlab{b}})Wang, Meng, Wang, Zhang, and Zhao]{wang2025proactivevideoqa}
Yueqian Wang, Xiaojun Meng, Yifan Wang, Huishuai Zhang, and Dongyan Zhao.
\newblock {ProactiveVideoQA}: A comprehensive benchmark evaluating proactive interactions in video large language models.
\newblock \emph{arXiv preprint arXiv:2507.09313}, 2025{\natexlab{b}}.

\bibitem[Wang et~al.(2026{\natexlab{c}})Wang, Liu, Wang, Xu, Wan, Zhang, and Zhao]{wang2025mmduet2}
Yueqian Wang, Songxiang Liu, Disong Wang, Nuo Xu, Guanglu Wan, Huishuai Zhang, and Dongyan Zhao.
\newblock {MMDuet2}: {E}nhancing proactive interaction of video {MLLMs} with multi-turn reinforcement learning.
\newblock In \emph{ICLR}, 2026{\natexlab{c}}.

\bibitem[Wang et~al.(2025{\natexlab{c}})Wang, Wang, Chen, Wu, Zhao, and Zheng]{omnimmi2025}
Yuxuan Wang, Yueqian Wang, Bo~Chen, Tong Wu, Dongyan Zhao, and Zilong Zheng.
\newblock {OmniMMI}: A comprehensive multi-modal interaction benchmark in streaming video contexts.
\newblock In \emph{CVPR}, 2025{\natexlab{c}}.

\bibitem[Xia et~al.(2026)Xia, Chen, Zhang, Sun, and Zhou]{xia2025streamo}
Jiaer Xia, Peixian Chen, Mengdan Zhang, Xing Sun, and Kaiyang Zhou.
\newblock Streaming video instruction tuning.
\newblock In \emph{CVPR}, 2026.

\bibitem[Xie et~al.(2026{\natexlab{a}})Xie, Huang, Tan, Wang, Zeng, Wu, Chen, Wang, and Fu]{xie2026streamov}
Ming Xie, Zizheng Huang, Xudong Tan, Chao Wang, Xiangyu Zeng, Wenxiao Wu, Tao Chen, Limin Wang, and Yanwei Fu.
\newblock {StreamOV}: {S}treaming omni-video understanding via evidence-guided memory and response triggering.
\newblock \emph{arXiv preprint arXiv:2605.25621}, 2026{\natexlab{a}}.

\bibitem[Xie et~al.(2026{\natexlab{b}})Xie, He, Wang, Zheng, Ye, and Wu]{xie2026fluxmem}
Yiweng Xie, Bo~He, Junke Wang, Xiangyu Zheng, Ziyi Ye, and Zuxuan Wu.
\newblock {FluxMem}: {A}daptive hierarchical memory for streaming video understanding.
\newblock In \emph{CVPR}, 2026{\natexlab{b}}.

\bibitem[Xu et~al.(2026)Xu, Xiao, Chen, He, Peng, Lu, and Han]{xu2025streamingvlm}
Ruyi Xu, Guangxuan Xiao, Yukang Chen, Liuning He, Kelly Peng, Yao Lu, and Song Han.
\newblock {StreamingVLM}: {R}eal-time understanding for infinite video streams.
\newblock In \emph{ICLR}, 2026.

\bibitem[Yan et~al.(2026{\natexlab{a}})Yan, Dai, Ran, Li, Lin, Jin, Xie, Liao, and Lian]{yan2026proactvl}
Weicai Yan, Yuhong Dai, Qi~Ran, Haodong Li, Wang Lin, Tao Jin, Xing Xie, Hao Liao, and Jianxun Lian.
\newblock {Proact-VL}: A proactive {VideoLLM} for real-time {AI} companions.
\newblock In \emph{ICML}, 2026{\natexlab{a}}.

\bibitem[Yan et~al.(2026{\natexlab{b}})Yan, Wang, Wang, Yang, Xu, Lin, Chen, Gao, Han, Chu, Yang, Cheng, Xu, and Wu]{yan2026omniinteractscope}
Yinsong Yan, Ling Wang, Yuxuan Wang, Yifan Yang, Ruiyang Xu, Junming Lin, Qi~Chen, Meng Gao, Minghao Han, Yunfei Chu, Qize Yang, Xize Cheng, Jin Xu, and Jibin Wu.
\newblock {Omni-InteractScope}: {B}enchmarking proactive and agentic interaction in continuous omnimodal streams.
\newblock \emph{arXiv preprint arXiv:2610.35439}, 2026{\natexlab{b}}.

\bibitem[Yang et~al.(2026{\natexlab{a}})Yang, Zhang, Jia, Guo, Shen, Zhang, Zhang, Wang, Li, Zhang, An, Xie, Liu, Guo, Li, Zheng, Wang, Guo, Xie, Zheng, Luo, Li, and Lu]{mage2026}
Senqiao Yang, Kaichen Zhang, Zhaoyang Jia, Jinghao Guo, Yifei Shen, Xinjie Zhang, Xiaoyi Zhang, Haoqing Wang, Xiao Li, Peng Zhang, Xiang An, Yin Xie, Zhening Liu, Xun Guo, Jiahao Li, Shicheng Zheng, Jinglu Wang, Zongyu Guo, Wenxuan Xie, Zihan Zheng, Yuxuan Luo, Bin Li, and Yan Lu.
\newblock {Mage-VL}: {A}n efficient codec-native streaming multimodal foundation model.
\newblock \emph{arXiv preprint arXiv:2607.24904}, 2026{\natexlab{a}}.

\bibitem[Yang et~al.(2025{\natexlab{a}})Yang, Kautz, and Hatamizadeh]{yang2025gateddeltanet}
Songlin Yang, Jan Kautz, and Ali Hatamizadeh.
\newblock Gated delta networks: {I}mproving {Mamba2} with delta rule.
\newblock In \emph{ICLR}, 2025{\natexlab{a}}.

\bibitem[Yang et~al.(2026{\natexlab{b}})Yang, Liang, Zhou, Jiang, Cao, Chen, Wang, Sun, Xiang, Li, Mu, Chi, Tong, Li, Ma, Yang, Ren, Ma, Zhu, Ji, Wang, Wang, Liu, Zixiang, Zhang, Liu, Feng, Tang, and Qin]{proagent2026}
Zhenhua Yang, Jiafeng Liang, Xingyu Zhou, Yi~Jiang, Xiayu Cao, Zui Chen, Luqi Wang, Haiyang Sun, Yufei Xiang, Chang Li, Rongchuan Mu, Bowen Chi, Zihe Tong, Mingyu Li, Huijie Ma, Yiqiao Yang, Baoqi Ren, Zhiming Ma, Zhihao Zhu, Jiahao Ji, Zhuoyao Wang, Qianyu Wang, Xiangyu Liu, Wang Zixiang, Shunliang Zhang, Ming Liu, Xiaocheng Feng, Duyu Tang, and Bing Qin.
\newblock Proactive physical {AI} through continuous observation and timely intervention.
\newblock \emph{arXiv preprint arXiv:2610.16967}, 2026{\natexlab{b}}.

\bibitem[Yang et~al.(2025{\natexlab{b}})Yang, Zhang, Hu, Wang, Qian, Wen, Yang, Gao, Dong, and Xu]{yang2025livestar}
Zhenyu Yang, Kairui Zhang, Yuhang Hu, Bing Wang, Shengsheng Qian, Bin Wen, Fan Yang, Tingting Gao, Weiming Dong, and Changsheng Xu.
\newblock {LiveStar}: {L}ive streaming assistant for real-world online video understanding.
\newblock In \emph{NeurIPS}, 2025{\natexlab{b}}.

\bibitem[Yang et~al.(2026{\natexlab{c}})Yang, Zhang, Liu, Liu, Ying, Xue, Hou, Qian, and Xu]{yang2026onlineinteractors}
Zhenyu Yang, Kairui Zhang, Qi~Liu, Tiancheng Liu, Long Ying, Dizhan Xue, Qibin Hou, Shengsheng Qian, and Changsheng Xu.
\newblock Towards online interactors: A comprehensive survey on streaming video understanding.
\newblock \emph{Preprints 202606.1674}, 2026{\natexlab{c}}.

\bibitem[Yao et~al.(2026{\natexlab{a}})Yao, Gu, Si, Zhou, Yang, Qin, Gu, Lin, Wang, Duan, and Wang]{yao2026harnessing}
Dingyu Yao, Shuhuan Gu, Qingyi Si, Junhao Zhou, Chenxu Yang, Chuanyu Qin, Naibin Gu, Zheng Lin, Weiping Wang, Nan Duan, and Jiaqi Wang.
\newblock Harnessing streaming video in the wild.
\newblock \emph{arXiv preprint arXiv:2606.08615}, 2026{\natexlab{a}}.

\bibitem[Yao et~al.(2026{\natexlab{b}})Yao, Gu, Si, Zhou, Yang, Qin, Gu, Lin, Wang, Duan, and Wang]{yao2026streamingharness}
Dingyu Yao, Shuhuan Gu, Qingyi Si, Junhao Zhou, Chenxu Yang, Chuanyu Qin, Naibin Gu, Zheng Lin, Weiping Wang, Nan Duan, and Jiaqi Wang.
\newblock Harnessing streaming video in the wild.
\newblock \emph{arXiv preprint arXiv:2606.08615}, 2026{\natexlab{b}}.

\bibitem[Yao et~al.(2026{\natexlab{c}})Yao, Zhou, Yang, Qin, Zeng, Li, Hou, Liang, Wang, Tuo, Zhang, Zhu, Cao, Ye, Xie, Gu, Huang, Si, Duan, and Wang]{yao2026joyai}
Dingyu Yao, Junhao Zhou, Chenxu Yang, Chuanyu Qin, Xiangyu Zeng, Yifei Li, Haowen Hou, Zheming Liang, Congcong Wang, Kaiwen Tuo, Jun Zhang, Yuhan Zhu, Yuhang Cao, Shenglong Ye, Shuai Xie, Shuhuan Gu, Haoyang Huang, Qingyi Si, Nan Duan, and Jiaqi Wang.
\newblock {JoyAI-VL-Interaction}: {R}eal-time vision-language interaction intelligence.
\newblock \emph{arXiv preprint arXiv:2606.14777}, 2026{\natexlab{c}}.

\bibitem[Yu et~al.(2025)Yu, Shi, Wang, and Yang]{zhang2025eyeswideopen}
Xueyang Yu, Cheng Shi, Yang Wang, and Sibei Yang.
\newblock Eyes wide open: {E}go proactive {Video-LLM} for streaming video.
\newblock In \emph{NeurIPS}, 2025.

\bibitem[Zeng et~al.(2025)Zeng, Qiu, Zhang, Li, Wang, Li, Yan, Tian, Tian, Zhao, Wang, and Wang]{zeng2025streamforest}
Xiangyu Zeng, Kefan Qiu, Qingyu Zhang, Xinhao Li, Jing Wang, Jiaxin Li, Ziang Yan, Kun Tian, Meng Tian, Xinhai Zhao, Yi~Wang, and Limin Wang.
\newblock {StreamForest}: {E}fficient online video understanding with persistent event memory.
\newblock In \emph{NeurIPS}, 2025.

\bibitem[Zeng et~al.(2026)Zeng, Yang, Zhang, Zhu, Li, Si, Yao, Ma, Chen, Chen, Shi, Zhou, Li, Zhang, Qin, Yang, Yu, Ouyang, Shao, Wei, Zhou, Gao, Wang, and Wang]{zeng2026onestreamer}
Xiangyu Zeng, Yuandong Yang, Zhiqiu Zhang, Yuhan Zhu, Xinhao Li, Qingyi Si, Dingyu Yao, Changlian Ma, Haoran Chen, Xinyu Chen, Yansong Shi, Junhao Zhou, Yifei Li, Jun Zhang, Chuanyu Qin, Chenxu Yang, Xinlei Yu, Kun Ouyang, Yuchen Shao, Qianshan Wei, Changhai Zhou, Jun Gao, Jiaqi Wang, and Limin Wang.
\newblock {OneStreamer}: {U}nifying perception, memory, and proactive response in streaming video interaction.
\newblock \emph{arXiv preprint arXiv:2610.01762}, 2026.

\bibitem[Zhang et~al.(2025)Zhang, Wang, Tang, Liu, Feng, and Jin]{zhang2025flashvstream}
Haoji Zhang, Yiqin Wang, Yansong Tang, Yong Liu, Jiashi Feng, and Xiaojie Jin.
\newblock {Flash-VStream}: {E}fficient real-time understanding for long video streams.
\newblock In \emph{ICCV}, 2025.

\bibitem[Zhang et~al.(2026{\natexlab{a}})Zhang, Yang, Fu, Ng, and Qiu]{zhang2026hermes}
Haowei Zhang, Shudong Yang, Jinlan Fu, See-Kiong Ng, and Xipeng Qiu.
\newblock {HERMES}: {KV} cache as hierarchical memory for efficient streaming video understanding.
\newblock In \emph{ACL}, 2026{\natexlab{a}}.
\newblock \doi{10.18653/v1/2026.acl-long.381}.

\bibitem[Zhang et~al.(2026{\natexlab{b}})Zhang, Li, Zhu, Wang, Wu, Yu, Chu, Lu, and Jia]{zhang2026streamarena}
Xichen Zhang, Guankai Li, Yinghao Zhu, Shijian Wang, Sitong Wu, Shaozuo Yu, Meng Chu, Yuan Lu, and Jiaya Jia.
\newblock {StreamArena}: {T}oward continuous, interactive, and long-horizon agentic streaming video understanding.
\newblock \emph{arXiv preprint arXiv:2608.05703}, 2026{\natexlab{b}}.

\bibitem[Zheng et~al.(2026)Zheng, Ding, Yang, Jiang, Wu, Zhang, Wang, Cao, and Liu]{zheng2026emgarde}
Yikai Zheng, Xin Ding, Yifan Yang, Shiqi Jiang, Hao Wu, Qianxi Zhang, Weijun Wang, Ting Cao, and Yunxin Liu.
\newblock {Em-Garde}: A propose-match framework for proactive streaming video understanding.
\newblock In \emph{ECCV}, 2026.
\newblock \doi{10.1007/978-3-032-37044-0_28}.

\bibitem[Zhu et~al.(2026)Zhu, Zeng, Si, Yang, Li, Qin, Zhou, Yao, Zhang, Qin, Zhang, Yang, Xu, Zhang, Guo, Wang, Duan, and Wang]{zhu2026videojev}
Yuhan Zhu, Xiangyu Zeng, Qingyi Si, Chenxu Yang, Yifei Li, Luozheng Qin, Junhao Zhou, Dingyu Yao, Jun Zhang, Chuanyu Qin, Zhiqiu Zhang, Yuandong Yang, Yuqi Xu, Tianyu Zhang, Hongcheng Guo, Jiaqi Wang, Nan Duan, and Limin Wang.
\newblock {VideoJev}: {System One} model for video understanding and interaction.
\newblock \emph{arXiv preprint arXiv:2610.18615}, 2026.

\end{thebibliography}

\clearpage
\maketitlesupplementary
\renewcommand{\topfraction}{0.9}
\renewcommand{\textfraction}{0.07}\renewcommand{\floatpagefraction}{0.85}\renewcommand{\dblfloatpagefraction}{0.85}
\setcounter{topnumber}{3}\setcounter{dbltopnumber}{3}\setcounter{totalnumber}{5}
\appendix
\renewcommand{\thesection}{\Alph{section}}
\counterwithin{table}{section}
\counterwithin{figure}{section}
\renewcommand{\thetable}{\thesection\arabic{table}}
\renewcommand{\thefigure}{\thesection\arabic{figure}}


\noindent\textbf{\large Appendix}

\medskip
\noindent\textbf{Contents of Appendices}

\noindent\textbf{Section~\ref{sec:supp_dm}.} StreamDecision.
\begin{itemize}[leftmargin=1.2em,itemsep=0pt,topsep=0pt]
  \item \S\,\ref{sec:supp_dm_train}. Architecture and Training.
  \item \S\,\ref{sec:supp_dm_data}. StreamD-340K.
\end{itemize}
\noindent\textbf{Section~\ref{sec:supp_sdb}.} StreamD-Bench.\\
\noindent\textbf{Section~\ref{sec:supp_runtime}.} StreamD-Harness.
\begin{itemize}[leftmargin=1.2em,itemsep=0pt,topsep=0pt]
  \item \S\,\ref{sec:supp_runtime_schema}. Program Schema and Reducers.
  \item \S\,\ref{sec:supp_runtime_segments}. Cache Segments and Request State.
  \item \S\,\ref{sec:supp_runtime_routing}. Routing and Compilation.
\end{itemize}
\noindent\textbf{Section~\ref{sec:supp_protocol}.} Evaluation Protocols.
\begin{itemize}[leftmargin=1.2em,itemsep=0pt,topsep=0pt]
  \item \S\,\ref{sec:supp_protocol_bench}. Benchmarks and Baselines.
  \item \S\,\ref{sec:supp_protocol_clock}. Matched Load and Playback Clock.
  \item \S\,\ref{sec:supp_protocol_joyai}. JoyAI-VL-Interaction.
\end{itemize}
\noindent\textbf{Section~\ref{sec:supp_results}.} Additional Results.
\begin{itemize}[leftmargin=1.2em,itemsep=0pt,topsep=0pt]
  \item \S\,\ref{sec:supp_results_ib}. InteractionBench by Task.
  \item \S\,\ref{sec:supp_results_variants}. Planners and Supervision Variants.
  \item \S\,\ref{sec:supp_results_tau}. Threshold, Candidate Count, and Event Precision.
  \item \S\,\ref{sec:supp_results_fps}. Frame Rate and Cache Length.
  \item \S\,\ref{sec:supp_results_cost}. Cost and Concurrency.
  \item \S\,\ref{sec:supp_results_oracle}. Rule Reuse and Oracle Replay.
\end{itemize}
\noindent\textbf{Section~\ref{sec:supp_impact}.} Related Work, Limitations, and Broader Impact.
\begin{itemize}[leftmargin=1.2em,itemsep=0pt,topsep=0pt]
  \item \S\,\ref{sec:supp_impact_related}. Comparison with Closest Methods.
  \item \S\,\ref{sec:supp_impact_limits}. Limitations.
  \item \S\,\ref{sec:supp_impact_broader}. Broader Impact.
\end{itemize}
\noindent\textbf{Section~\ref{sec:supp_cases}.} Qualitative Examples.
\begin{itemize}[leftmargin=1.2em,itemsep=0pt,topsep=0pt]
  \item \S\,\ref{sec:supp_cases_sdb}. StreamD-Bench.
  \item \S\,\ref{sec:supp_cases_rules}. One Question, Several Rules.
  \item \S\,\ref{sec:supp_cases_interaction}. Interaction.
  \item \S\,\ref{sec:supp_cases_failures}. Failure Cases.
\end{itemize}

\clearpage
\section{StreamDecision}
\label{sec:supp_dm}

\wrapneed{0.22}
\subsection{Architecture and Training}
\label{sec:supp_dm_train}

\begin{wraptable}{r}{0.47\textwidth}
\vspace{-6pt}
\centering\footnotesize
\caption{\textbf{Training configuration of \sdm.}}
\label{tab:model_family}
\setlength{\tabcolsep}{3pt}
\begin{adjustbox}{max width=\linewidth}
\begin{tabular}{@{}lcccc@{}}
\toprule
& 35B-A3B & 4B & 2B & 0.8B \\
\midrule
Backbone & Qwen3.6 & Qwen3.5 & Qwen3.5 & Qwen3.5 \\
Trainable params (M) & 17.30 & 15.69 & 8.43 & 6.04 \\
Training decisions & 338,265 & 288,276 & 288,276 & 288,276 \\
Global batch & 32 & 128 & 128 & 128 \\
Updates & 10,954 & 2,354 & 2,354 & 2,354 \\
\midrule
LoRA rank / $\alpha$ & \multicolumn{4}{c}{16 / 32} \\
Learning rate (head / joint) & \multicolumn{4}{c}{$3\times10^{-4}$ / $10^{-4}$} \\
Epochs / GPUs & \multicolumn{4}{c}{1 / 16$\times$H200} \\
\bottomrule
\end{tabular}
\end{adjustbox}
\vspace{-4pt}
\end{wraptable}
\Cref{tab:model_family} summarizes the training configuration. The four sizes share one recipe and differ in backbone, training data, batch size, and number of updates. Each backbone interleaves Gated DeltaNet linear-attention layers with one full-attention layer every four layers~\cite{qwen36,yang2025gateddeltanet}. Rank-16 LoRA adapters ($\alpha=32$, no dropout) are attached to the attention and Gated DeltaNet projections and trained together with the pointer head and the embeddings of the \texttt{OPTION} and \texttt{DECIDE} tokens. The vision encoder, the MoE experts, and the router stay frozen. The pointer head projects the final hidden states to $d=256$.

Training runs for one epoch with AdamW on 16 H200 GPUs. The first eight updates train the pointer head alone at $3\times10^{-4}$; the head and LoRA are then trained jointly at $10^{-4}$ after 24 warmup steps. The 35B-A3B model uses all of \sddata, while the compact models use its 288,276 visual decisions without text decisions.

At inference, frames are sampled at 1\,fps with a budget of 65,536 pixels per frame, which gives about 90 visual tokens per frame. The context limit is 32,768 tokens, and a cache segment holds up to 256 frames. Candidate sets in our evaluations contain 2 to 201 answers.

\wrapneed{0.42}
\subsection{StreamD-340K}
\label{sec:supp_dm_data}

\begin{wraptable}{r}{0.40\textwidth}
\vspace{-6pt}
\centering\footnotesize
\caption{\textbf{Sources of \sddata.} $\checkmark$ marks sources that also supply \sdbench{} through their validation and test splits.}
\label{tab:mixture_counts}
\setlength{\tabcolsep}{4pt}
\begin{adjustbox}{max width=\linewidth}
\begin{tabular}{@{}lrc@{}}
\toprule
Source & Training decisions & In \sdbench \\
\midrule
EPIC-KITCHENS & 56,911 & $\checkmark$ \\
COIN & 29,078 & $\checkmark$ \\
Perception Test & 26,118 & $\checkmark$ \\
Charades & 20,874 & \\
EGTEA & 15,467 & \\
GoalStep & 14,043 & $\checkmark$ \\
YouCook2 & 13,174 & \\
ActivityNet & 11,320 & $\checkmark$ \\
MAGQA & 9,505 & \\
QVHighlights & 8,927 & $\checkmark$ \\
RepCount & 7,776 & $\checkmark$ \\
Custom-built streaming QA & 6,123 & \\
Ego4D-MQ & 5,561 & $\checkmark$ \\
LaSOT & 5,023 & $\checkmark$ \\
17 smaller video sources & 43,376 & \\
\midrule
Text decisions & 49,989 & \\
Image decisions & 15,000 & \\
\midrule
Total & 338,265 & \\
\bottomrule
\end{tabular}
\end{adjustbox}
\vspace{-4pt}
\end{wraptable}
\Cref{tab:mixture_counts} lists the sources of \sddata. The set contains 338,265 training decisions: 273,276 video decisions from 31 video sources, 49,989 text decisions, and 15,000 image decisions. Nine video sources also supply \sdbench. For these sources, training uses only the official training split and the benchmark only the validation and test splits, and no video ID appears in both. Our custom-built streaming QA set follows the OVO-Bench question format and is separate from its test set. We release annotations and metadata; videos come from the original providers.

Each annotated event yields questions at several query times. For a current-state question, the query times are 0.5, 1, 2, 4, and 8\,s before the onset, 0, 0.5, 1, and 2\,s after it, inside the event, and after it ends. A query time is moved to the last frame observed at or before it, and its label is recomputed from the annotations visible at that frame: negative before the onset and after the end, positive during the event. Query times near an annotation boundary receive no label. The margin is 0.5\,s by default, 1.0\,s for Charades~\cite{sigurdsson2016charades} and QVHighlights~\cite{lei2021qvhighlights}, 1.5\,s for GoalStep, 2.5\,s for DiDeMo~\cite{hendricks2017localizing}, and 0.5\,s around each completion time for counting questions.

The label depends on whether the observed frames can answer the question. For binary current-state questions, the candidates are \emph{yes} and \emph{no}: the label is \emph{yes} during the target event and \emph{no} before it starts or after it ends. Abstention questions ask about a specified interval and offer three content options plus ``Cannot tell from what has been seen so far.'' We assign this option when the interval lies before the stream began or its frames have not yet arrived, and pair each such question with an answerable question on the same stream. Next-step questions ask which step follows the current one. Their label is ``Not decidable yet'' until the next step begins, and then identifies the observed step.

\section{StreamD-Bench}
\label{sec:supp_sdb}
\label{sec:supp_sdb_examples}

\sdbench{} evaluates closed decisions from the causal video prefix at each query time. The task labels, metrics, and main comparison are given in \cref{tab:sdb}. C1 and C2 score onset and persistence, C3 paired action choices, C4 a multi-state answer, M1--M3 monitoring and counting, H1--H2 temporal order and recall, and R1--R2 abstention and hard-negative specificity. The overall score is the unweighted mean of the eleven task metrics.

\paragraph{Task contract and frozen test.}
Each probe contains a question, its candidate set, and only the causal prefix available at the query time. The v1 test split contains 85,238 probes from 4,939 streams. Human annotators individually reviewed every constructed probe using only the causal prefix available at its query time. They checked the cutoff, question and candidate mapping, reference answer, and whether the prefix supported the assigned label before the split was frozen. After this review, task-specific eligibility checks determined which reviewed probes contributed to each metric. The final frozen test split contains 69,926 scored probes. Among the probes excluded from scoring, 4,882 C4 probes had temporal gaps that were too short.

Uniform assigns equal probability to every candidate. Its near-zero scores on C3, M2, and R2 arise from the scorer's deterministic last-candidate tie rule.

\begin{table}[t]
\centering
\caption{\textbf{Matched input history on \sdbench{} v1 test (O).} Both last-16 rows receive the same causal frames at each query time.}
\label{tab:sdb_matched}
\footnotesize
\setlength{\tabcolsep}{3.5pt}
\resizebox{\linewidth}{!}{%
\begin{tabular}{@{}ll*{11}{c}@{}}
\toprule
Model & Input & \SDBAtomIDs \\
& & \SDBAtomLabels \\
\midrule
\SDBMatchedRows
\bottomrule
\end{tabular}%
}
\end{table}

\paragraph{Generalization and source splits.}
The same contract is evaluated with paraphrased questions, unseen templates, two held-out source datasets, and a full-prefix control for all baselines. The unweighted mean remains \res{sdb.v1para.atommean.vt6t50}, \res{sdb.v1tmpl.unseen.atommean.vt6t50}, and \res{sdb.v1heldout.atommean.vt6t50} across the first three settings, compared with \res{sdb.v1para.atommean.d3-turbo}, \res{sdb.v1tmpl.unseen.atommean.d3-turbo}, and \res{sdb.v1heldout.atommean.d3-turbo-full} for the strongest corresponding baselines. Full-prefix scores are \res{sdb.v1.atommean.vt6t50} versus \res{sdb.v1.atommean.d3-turbo-full}.

\begin{table}[t]
\centering\scriptsize
\setlength{\tabcolsep}{1.7pt}
\caption{\textbf{StreamD-Bench v1 generalization results by task.} Columns are ordered C1, C2, C3, C4, M1, M2, M3, H1, H2, R1, R2, followed by the unweighted mean. Full-prefix rows give every baseline the complete causal history.}
\label{tab:sdb_generalization}
\resizebox{\linewidth}{!}{%
\begin{tabular}{@{}ll*{12}{c}@{}}
\toprule
Setting & Model & \SDBTaskLabels & Overall \\
& & \SDBTaskShortLabels & \\
\midrule
\SDBGeneralizationRows
\bottomrule
\end{tabular}%
}
\end{table}

\begin{table}[t]
\centering\scriptsize
\setlength{\tabcolsep}{3pt}
\caption{\textbf{StreamD-Bench v1 results by source.} Streams, Probes, and Tasks give the sample counts and number of evaluated tasks; model scores to the right average the task metrics available for each source.}
\label{tab:sdb_bysource}
\resizebox{\linewidth}{!}{%
\begin{tabular}{@{}lrrr|*{6}{r}@{}}
\toprule
Source & Streams & Probes & Tasks & \sdm{} & Qwen3.6 base & D3-Turbo & Clef-Flash & VideoJev & Uniform \\
\midrule
\SDBBySourceRows
\bottomrule
\end{tabular}%
}
\end{table}

\wrapneed{0.50}
\begin{wrapfigure}{r}{0.45\textwidth}
\vspace{-6pt}
\centering
\includegraphics[width=\linewidth]{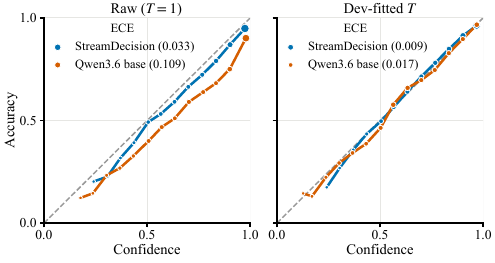}
\caption{\textbf{Reliability before and after development-fitted temperature scaling.} Scaling improves pooled ECE while preserving every argmax decision.}
\label{fig:sdb_reliability}
\par\vspace{10pt}
\centering
\captionof{table}{\textbf{Cumulative counting with a one-second response budget on \sdbench{} v1 test.} O has no response deadline. L requires the query's own correct reading within one second. All 2,606 cumulative-count probes remain in the denominator. P95 is replay completion time in seconds.}
\label{tab:sdb_deadline}
\footnotesize
\setlength{\tabcolsep}{2.5pt}
\begin{adjustbox}{max width=\linewidth}
\begin{tabular}{@{}llccc@{}}
\toprule
Model & Input & O $\uparrow$ & L $\uparrow$ & P95 $\downarrow$ \\
\midrule
\SDBDeadlineOriginalRows
\bottomrule
\end{tabular}
\end{adjustbox}
\vspace{-4pt}
\end{wrapfigure}
\paragraph{Calibration.}
Development calibration uses 19,746 semantic video probes across 15 equal-width bins, yielding an ECE of 0.0131 and an onset AUROC of 0.8337 on 2,160 probes. Temperature scaling is fitted on development data and applied unchanged to the test set without altering any top-1 decision. The reliability curves are shown in \cref{fig:sdb_reliability}.

\paragraph{Candidate-order stability.}
We independently permute non-numeric candidate sets with at least three options three times and remap the reference answer accordingly. Across 30,618 probe-permutations, the mean absolute probability change is 0.026, the argmax flip rate is 7.0\%, and headline accuracy shifts marginally from 0.727 to 0.728. Flips concentrate in low-confidence predictions, occurring at 33.0\% below 0.5 and 0.01\% at or above 0.95.

\begin{table}[t]
\centering\scriptsize
\setlength{\tabcolsep}{3pt}
\caption{\textbf{Candidate-order perturbation.} $n$ counts probe--permutation comparisons. We align candidates by content to measure probability changes; mean max $|\Delta p|$ averages the largest change per comparison. Flip is the percentage of changed top-1 answers; accuracy compares the original and permuted orders.}
\label{tab:sdb_permutation}
\begin{tabularx}{\linewidth}{@{}l*{5}{R}@{}}
\toprule
Subset & $n$ & Mean $|\Delta p|$ & Mean max $|\Delta p|$ & Flip (\%) & Acc. $\to$ \\
\midrule
All eligible tasks & 30,618 & .026 & .059 & 7.0 & .727 $\to$ .728 \\
H1 Order & 8,157 & .031 & .071 & 8.0 & .713 $\to$ .722 \\
H2 Recall & 8,001 & .024 & .047 & 5.1 & .826 $\to$ .827 \\
R1 Abstain & 3,255 & .021 & .040 & 4.6 & .787 $\to$ .791 \\
C3 Action discr. & 2,979 & .032 & .062 & 7.8 & .770 $\to$ .765 \\
C4 Multi-state & 8,226 & .024 & .065 & 8.7 & .606 $\to$ .601 \\
\bottomrule
\end{tabularx}
\end{table}

\paragraph{Response budget.}
For cumulative-count probes, O scores the original reading without a deadline, whereas L requires the query's own correct reading within one second. Visual evidence and target counts are fixed at query time. Late or dropped readings receive zero credit, and all 2,606 probes remain in the denominator. With full causal history, \sdm{} scores 59.2\% under O and 58.9\% under L, with a P95 completion time of 0.690\,s, compared with 33.9\% for the strongest baseline under L.

\Needspace{0.12\textheight}
\section{StreamD-Harness}
\label{sec:supp_runtime}

\subsection{Program Schema and Reducers}
\label{sec:supp_runtime_schema}

A program is a JSON object with three lists: monitors, reducers, and publications (\cref{tab:program_fields}). A monitor holds a closed question, its candidate IDs with their meanings, and an optional confidence threshold. A reducer refers to monitors or earlier reducers by ID. A publication names its source, a response template, an optional value map from candidates to answer options, a once or each mode, and optional prerequisites on other monitors or events. Before installation, a validator checks field types, references, supported operations, and the response contract, for example that a multiple-choice answer always maps to a supplied option. A rejected program goes back to the planner with the error message, for up to three attempts.

At each processed cutoff, the runtime keeps a reading of monitor $i$ only if its top probability reaches the monitor's threshold $\tau_i$, which is $\tau=0.55$ unless the program sets another value:
\begin{equation}
  v^{i}_{t} =
  \begin{cases}
    \argmax_{c \in C_i} p^{i}_{t}(c) & \text{if } \max_{c} p^{i}_{t}(c) \ge \tau_i,\\
    \bot & \text{otherwise}.
  \end{cases}
  \label{eq:accept}
\end{equation}
A reading of $\bot$ leaves every reducer state unchanged. Readings older than 5\,s are discarded, and a gap of more than 2\,s between readings resets any pending confirmation.

An EDGE tracks one target candidate of one monitor. It arms after a non-target state has been observed and fires after the required number of consecutive accepted target readings, one by default. Once fired, it stays latched until the target is seen to end. Departure is established by either an accepted non-target reading or two consecutive readings that fall below $\tau$ with a target probability of at most $1-\tau$. A latched EDGE therefore does not fire again while the event continues, even when a single reading drops out. An EDGE that feeds a COUNT rearms after one reading with a target probability below $\tau$, so that closely spaced repetitions are counted. If the target holds at installation, the first event requires two accepted target readings.

COUNT adds the new EDGE events at each cutoff (\cref{eq:harness_count}). FIRST\_OF takes two or more EDGEs and returns the one that fires first. VALUE\_CHANGE emits the accepted value of a monitor whenever it changes. A program can also count by reading a running total from a monitor whose candidates are count values, and report it through VALUE\_CHANGE.

\begin{table}[t]
\centering\footnotesize
\caption{\textbf{Program fields.}}
\label{tab:program_fields}
\setlength{\tabcolsep}{2.5pt}
\begin{tabular}{@{}>{\raggedright\arraybackslash}p{0.17\linewidth}>{\raggedright\arraybackslash}p{0.29\linewidth}>{\raggedright\arraybackslash}p{0.48\linewidth}@{}}
\toprule
List & Field & Content \\
\midrule
Monitor & question, candidates & Closed question; candidate IDs with meanings \\
& threshold, confirmations & Acceptance threshold; consecutive readings to fire \\
\midrule
Reducer & op, inputs, target & EDGE, COUNT, FIRST\_OF, VALUE\_CHANGE, or READOUT; input IDs; target candidate \\
\midrule
Publication & source, template & Reducer whose output triggers a response; response text \\
& value\_map & Mapping from candidates to answer options \\
& mode, prerequisites & once or each; conditions on other monitors or events \\
\bottomrule
\end{tabular}
\end{table}

\subsection{Cache Segments and Request State}
\label{sec:supp_runtime_segments}

The video cache is split into segments of up to 256 frames. When a segment is full, the next frame starts a new one, so the prefix within a segment stays fixed and prefix caching remains valid. Request state lives in the runtime and carries over across segments. On the 78 InteractionBench items longer than 256 frames, counters increased \fpeval{\resv{ib.seg256.count.steps-within.h55-base}+\resv{ib.seg256.count.steps-across.h55-base}} times, \res{ib.seg256.count.steps-across.h55-base} of them across a segment boundary, with no decrease, duplicate, or skipped value. Once-mode requests never answered again after a reset, and no order answer was reversed.

\wrapneed{0.22}
\subsection{Routing and Compilation}
\label{sec:supp_runtime_routing}

\begin{wraptable}{r}{0.47\textwidth}
\vspace{-6pt}
\centering\footnotesize
\caption{\textbf{Routing and compilation on InteractionBench.} Each request is assigned to the source of its scored response. The ``No response'' row includes negative requests that require silence.}
\label{tab:routing}
\setlength{\tabcolsep}{4pt}
\begin{adjustbox}{max width=\linewidth}
\begin{tabular}{@{}lrr@{}}
\toprule
Response source & Requests & Share (\%) \\
\midrule
\sdm, direct readout & \res{ib.route.s1-readout.n.h55-base} & \res{ib.route.s1-readout.share.h55-base} \\
\sdm, compiled program & \res{ib.route.s1-compiled-program.n.h55-base} & \res{ib.route.s1-compiled-program.share.h55-base} \\
\sdm, host program & \res{ib.route.s1-host-program.n.h55-base} & \res{ib.route.s1-host-program.share.h55-base} \\
Planner, direct answer & \res{ib.route.s2-direct.n.h55-base} & \res{ib.route.s2-direct.share.h55-base} \\
Commentary loop & \res{ib.route.commentary.n.h55-base} & \res{ib.route.commentary.share.h55-base} \\
No response & \res{ib.route.none.n.h55-base} & \res{ib.route.none.share.h55-base} \\
\midrule
\multicolumn{3}{@{}l@{}}{\begin{tabular}[t]{@{}l@{}}Compilation failure rate (\%):\\ Alert \res{ib.compile.fail-rate.alert.h55-base}, Time \res{ib.compile.fail-rate.time.h55-base}, Track \res{ib.compile.fail-rate.track.h55-base}\end{tabular}} \\
\bottomrule
\end{tabular}
\end{adjustbox}
\vspace{-4pt}
\end{wraptable}
\Cref{tab:routing} summarizes how the 1,060 InteractionBench requests were served. \sdm produced the scored response for \res{ib.route.stream-decision-emitted.share.h55-base}\% of requests, through a direct readout or by executing a program, and was installed for \res{ib.route.stream-decision-installed.share.h55-base}\%. The planner compiled \res{ib.compile.n.h55-base} requests. Compilation failed for \res{ib.compile.fail-n.h55-base} (\res{ib.compile.fail-rate.h55-base}\%): the planner declared 25 requests unsupported, the validator rejected 12 after three attempts, and 2 outputs did not match the schema. For \res{ib.compile.fail-covered-n.h55-base} of the failures, a host monitor installed at request time kept serving the request. Programs were installed after 7.58\,s at the median and 15.31\,s at the 90th percentile. \Cref{fig:program_examples} shows two compiled programs and one rejected program.

\begin{figure}[t]
\centering\fontsize{6.5}{7.5}\selectfont
\begin{minipage}[t]{0.33\linewidth}
\textbf{(a) Event prerequisite.} ``Tell me the color of the person's clothes when there is only one person in the video.''
\begin{verbatim}
monitors:
  m_count  "How many people are visible?"
           [one, multiple]
  m_color  "What color are the clothes?"
           [orange, blue, yellow, ...]
reducers:
  r_single EDGE(m_count, target=one)
  r_color  READOUT(m_color)
publications:
  source=r_color  template={value}
  value_map={orange:A, blue:B, ...}
  event_prerequisites=[after r_single]
\end{verbatim}
\end{minipage}\hfill
\begin{minipage}[t]{0.36\linewidth}
\textbf{(b) Temporal order.} ``Which appears first, the `Like' or `Subscribe'?''
\begin{verbatim}
monitors:
  m_like  "Is 'Like' visible?"
          [visible, not_visible]
  m_sub   "Is 'Subscribe' visible?"
          [visible, not_visible]
reducers:
  e_like  EDGE(m_like, target=visible)
  e_sub   EDGE(m_sub, target=visible)
  first   FIRST_OF(e_like, e_sub)
publications:
  source=first  mode=once
  value_map={e_like:Like,
             e_sub:Subscribe}
\end{verbatim}
\end{minipage}\hfill
\begin{minipage}[t]{0.30\linewidth}
\textbf{(c) Rejected.} ``Tell me the main heading of the section the person is pointing to.''
\begin{verbatim}
monitors:
  m_point    [pointing, not_pointing]
  m_heading  [A, B, C, D, E, F]
reducers:
  r_point EDGE(m_point,
          target=pointing)
publications:
  source=m_heading  template={value}
\end{verbatim}
Validator: \emph{Publication requires a reducer output.}
\end{minipage}
\caption{\textbf{Compiled programs on InteractionBench}, with fields abbreviated.}
\label{fig:program_examples}
\end{figure}

\section{Evaluation Protocols}
\label{sec:supp_protocol}

\subsection{Benchmarks and Baselines}
\label{sec:supp_protocol_bench}

\Cref{tab:supp_protocol} lists the protocol of each benchmark. \sdharness is evaluated on the five interaction benchmarks, and \sdm alone answers the five perception and memory benchmarks from the frames available at question time. All interaction scores in \cref{tab:main} use wall-clock playback: the video advances in real time, and each response is timestamped when it is delivered.

Offline models are polled every second with up to 16 recent frames. Native streaming models and interaction systems run with their released code and weights through the benchmark's official runner at each model's default frame rate. Em-Garde uses the released 7B proposer and responder with the 2B embedding matcher at 2\,fps. Em-Garde (Qwen3.8) replaces both 7B roles with Qwen3.8-27B and keeps the matcher and trigger unchanged. Because Em-Garde answers perception questions with its responder alone, the perception and memory scores of this row coincide with those of Qwen3.8.

Some perception and memory scores in \cref{tab:main} are taken from published tables. For MiniCPM-o~4.5, the OVO-Bench, OVBench, and ODV-Bench scores are from Table~4 of JoyAI-VL-Interaction, which uses 1\,fps and up to 64 frames~\cite{yao2026joyai}, and the StreamingBench score is from Table~1 of AURA~\cite{lu2026aura}. The Mage-VL, AURA, and MOSS-VL-Realtime scores are from Table~1 of OneStreamer~\cite{zeng2026onestreamer}. The VideoChat3 and OneStreamer scores are from their own papers~\cite{wang2026videochat3,zeng2026onestreamer}, which sample ODV-Bench at 4\,fps while our runs use 2\,fps. The Response-G1 OVO-Bench and StreamingBench scores are from Tables~1 and~2 of its paper~\cite{ma2026responseg1}. All other entries come from our own runs. The PVQA entries of \sdharness in \cref{tab:main} are planner-only references (\cref{sec:experiments}), so rows that share a planner share the score. Under the shared prompt, MMDuet2 rarely answers at question time, so most of its perception answers are forced by restricting the first token to an answer option.
Em-Garde speaks often but imprecisely on InteractionBench: 19.2\% of its utterances match an event, and it speaks on 63 of the 69 negative items. Under the shared polling prompt on IPIBench, Qwen3.5-9B and MiniCPM-o~4.5 return well-formed actions but choose to wait in 99\% and 98\% of calls, so most requests receive no response.

\begin{table}[t]
\centering\scriptsize
\caption{\textbf{Evaluation protocols.}}
\label{tab:supp_protocol}
\setlength{\tabcolsep}{2pt}
\begin{tabularx}{\linewidth}{@{}l*{4}{Y}@{}}
\toprule
Benchmark & Items & Evaluated & Judge & Metric \\
\midrule
InteractionBench & 1,060 & \sdharness & Qwen3-14B & official \\
IPIBench & 3,738 & \sdharness & -- & PM / PTM / IRP \\
ProactiveVideoQA & 1,427 & planner alone & Qwen3-235B & PAUC ($\omega{=}0.5$) \\
RIVER & 2,411 & \sdharness & GPT-4o-mini & MC acc. \\
LiveProBench & 911 & \sdharness & -- & official avg. \\
\midrule
OVO-Bench & 3,035 & \sdm & -- & acc. \\
StreamingBench RT & 2,500 & \sdm & -- & acc. \\
OVBench & 7,090 & \sdm, 2\,fps & -- & macro-16 \\
ODV-Bench & 6,348 & \sdm, 2\,fps & -- & acc. \\
SVCBench & 1,000 & \sdm & -- & GPA \\
\bottomrule
\end{tabularx}
\end{table}

\wrapneed{0.55}
\subsection{Matched Load and Playback Clock}
\label{sec:supp_protocol_clock}

\begin{wraptable}{r}{0.45\textwidth}
\vspace{-6pt}
\centering\footnotesize
\caption{\textbf{InteractionBench under paused and wall clocks.} A paused clock stops the video during inference; the wall clock advances continuously. Both columns report overall scores.}
\label{tab:supp_clock}
\setlength{\tabcolsep}{6pt}
\begin{adjustbox}{max width=\linewidth}
\begin{tabular}{@{}lcc@{}}
\toprule
Method & Paused & Wall \\
\midrule
Mage-VL & \res{ib.full.official.paused.mage-vl-4b-native} & \res{ib.full.official.wall.mage-vl-4b-native} \\
VideoChat3 & \res{ib.full.official.paused.videochat3-4b-native} & \res{ib.full.official.wall.videochat3-4b-native} \\
AURA & \res{ib.full.official.paused.aura-8b-native} & \res{ib.full.official.wall.aura-8b-native} \\
MOSS-VL-Realtime & \res{ib.full.official.paused.moss-vl-realtime-native} & \res{ib.full.official.wall.moss-vl-realtime-native} \\
OneStreamer & \res{ib.full.official.paused.onestreamer-4b-native} & \res{ib.full.official.wall.onestreamer-4b-native} \\
MMDuet2 & \res{ib.full.official.paused.mmduet2-3b-native} & \res{ib.full.official.wall.mmduet2-3b-native} \\
Streamo & \res{ib.full.official.paused.streamo-3b-native} & \res{ib.full.official.wall.streamo-3b-native} \\
Gander & \res{ib.full.official.paused.gander-native} & \res{ib.full.official.wall.gander-native} \\
JoyAI-VL-Interaction & \res{ib.full.official.paused.joyai-vl-interaction-native} & \res{ib.full.official.wall.joyai-vl-interaction-native} \\
Em-Garde & \res{ib.full.official.paused.em-garde-native} & \res{ib.full.official.wall.em-garde-native} \\
Response-G1 & \res{ib.full.official.paused.response-g1-kv} & \res{ib.full.official.wall.response-g1-kv} \\
\midrule
\oursrow \sdharness & \fpeval{round(\resv{ib.full.official.paused-strict.h55-base},2)} & \res{ib.full.official.h55-base} \\
\bottomrule
\end{tabular}
\end{adjustbox}
\par\vspace{10pt}
\centering\footnotesize
\caption{\textbf{Plugging \sdm into JoyAI-VL-Interaction on InteractionBench.}}
\label{tab:supp_joyai}
\setlength{\tabcolsep}{6pt}
\begin{adjustbox}{max width=\linewidth}
\begin{tabular}{@{}lcc@{}}
\toprule
Main model & Alone & $+$\sdm \\
\midrule
JoyAI-VL-Interaction-8B & \res{ib.full.official.joyai-alone} & \res{ib.full.official.joyai-plugin} \\
Qwen3.5-9B & \res{ib.full.official.joyai-q359b-alone} & \res{ib.full.official.joyai-q359b-plugin} \\
Qwen3-VL-8B & \res{ib.full.official.joyai-qwen3vl8b-alone} & \res{ib.full.official.joyai-qwen3vl8b-plugin} \\
Qwen3.8-27B & \res{ib.full.official.joyai-q3827b-alone} & \res{ib.full.official.joyai-q3827b-plugin} \\
\bottomrule
\end{tabular}
\end{adjustbox}
\vspace{-4pt}
\end{wraptable}
Each InteractionBench run uses one node with eight H200 GPUs. The main configuration serves 30 concurrent streams, with three GPUs for the planner and five for \sdm, six streams per GPU. The matched-load configuration serves 12 streams, with two planner GPUs and six \sdm GPUs at two streams each. The polling controls give all eight GPUs to the same planner, serve the same 12 streams, and poll every 2\,s with up to 64 frames, sampled from the latest 512 frames for the long history or the latest 64 for the short history. Polling kept pace with the stream: it executed 99.76\% of the scheduled polls, with a median call time of 0.94\,s. The matched-load score of \sdharness (\IBVTMatchedTotal{}) is higher than that of the main configuration (\res{ib.full.official.h55-base}) because the lighter load leaves fewer frames skipped by \sdm, \roundone{100*\resv{ib.s1.skipped-frames.share.h55-ml12}}\% against \roundone{100*\resv{ib.s1.skipped-frames.share.h55-base}}\%.

\Cref{tab:supp_clock} compares the wall clock with a paused clock, which stops video during inference. \sdharness leads every native model under both clocks: \fpeval{round(\resv{ib.full.official.paused-strict.h55-base},2)} against at most \res{ib.full.official.paused.mmduet2-3b-native} with the paused clock, and \res{ib.full.official.h55-base} against at most \res{ib.full.official.wall.mmduet2-3b-native} with the wall clock used in \cref{tab:main}.

\subsection{JoyAI-VL-Interaction}
\label{sec:supp_protocol_joyai}

\Cref{tab:main} runs JoyAI-VL-Interaction and its variants with other main models through the benchmark's native runner, while the plug-in baselines in \cref{tab:supp_joyai} use our driver, so the Alone column differs from \cref{tab:main} for every main model; for the native model, the scores are \res{ib.full.official.wall.joyai-vl-interaction-native} and \res{ib.full.official.joyai-alone}. The two settings use the same weights, summarizer, judge, and items and differ in how the model is driven. The native runner sends frames at 4\,fps, includes every frame since the previous call, and counts every reply as a response. The plug-in baseline sends one frame per call at 1\,fps and keeps only the first reply to a single-answer request. \Cref{tab:supp_joyai} gives the plug-in results for all four main models.

\section{Additional Results}
\label{sec:supp_results}
\label{sec:supp_switches}

\subsection{InteractionBench by Task}
\label{sec:supp_results_ib}

\begin{table}[t]
\centering\footnotesize
\caption{\textbf{InteractionBench scores by task.} Polling uses the same planner and GPU budget as the matched-load configuration.}
\label{tab:supp_ib}
\setlength{\tabcolsep}{5pt}
\begin{tabularx}{\linewidth}{@{}l*{7}{Y}@{}}
\toprule
Configuration & Look & Recall & Time & Alert & Track & Comment. & Overall \\
\midrule
\oursrow \sdharness & \res{ib.full.look.official.h55-base} & \res{ib.full.recall.official.h55-base} & \res{ib.full.time.official.h55-base} & \res{ib.full.alert.official.h55-base} & \res{ib.full.track.official.h55-base} & \res{ib.full.commentate.official.h55-base} & \res{ib.full.official.h55-base} \\
\oursrowlight \sdharness, matched load & \IBVTMatchedTasks \\
Polling, long history (matched load) & \IBLongPollTasks \\
Polling, short history (matched load) & \IBMatchedShortTasks \\
\bottomrule
\end{tabularx}
\end{table}

\begin{table}[t]
\centering\footnotesize
\caption{\textbf{Paired differences on InteractionBench at matched load.} Score points with 95\% intervals from 10,000 video resamples.}
\label{tab:supp_ib_paired}
\label{tab:supp_ib_followup}
\setlength{\tabcolsep}{5pt}
\begin{tabularx}{\linewidth}{@{}l*{4}{Y}@{}}
\toprule
Comparison & Overall & Recall & Track & Alert \\
\midrule
\sdharness{} $-$ long-history polling & \(+5.91\;[3.82, 8.05]\) & \(+8.00\;[4.70, 11.20]\) & \(+5.39\;[0.43, 10.29]\) & \(+5.48\;[0.93, 9.96]\) \\
\sdharness{} $-$ short-history polling & \(+7.93\;[5.81, 10.06]\) & \(+16.91\;[12.72, 21.06]\) & \(+6.38\;[1.10, 11.57]\) & \(+7.72\;[3.38, 12.18]\) \\
Long $-$ short history polling & \(+2.02\;[1.03, 3.05]\) & \(+8.91\;[5.47, 12.49]\) & \(+0.98\;[-1.48, 3.43]\) & \(+2.25\;[0.69, 3.98]\) \\
\bottomrule
\end{tabularx}
\end{table}

\Cref{tab:supp_ib} gives the per-task InteractionBench scores of \sdharness and the matched-load polling controls. \Cref{tab:supp_ib_paired} reports paired differences with 95\% intervals from 10,000 resamples of videos. At matched load, \sdharness leads long-history polling by \IBPrimaryGain{} points overall, and the gain is significant on Recall, Track, and Alert. Extending the polling history from 64 to 512 frames adds 2.02 points, mostly on Recall. The long-history polling control uses the Qwen3.8-27B baseline of \cref{tab:main} (\res{ib.full.official.qwen38-27b-poll1}) at the matched GPU budget and scores \IBLongPollTotal{}.

On LiveProBench, the planner declares the anomaly-alert requests (238 items) unsupported, because they ask for open-ended anomalies rather than a named event; these requests fall back to the host monitor.

\subsection{Planners and Supervision Variants}
\label{sec:supp_results_variants}

\begin{table}[t]
\centering\footnotesize
\caption{\textbf{Planner replacement on InteractionBench} with \sdm{}-35B-A3B fixed.}
\label{tab:supp_planner}
\label{tab:supp_ablation}
\setlength{\tabcolsep}{2.5pt}
\begin{tabularx}{\linewidth}{@{}l*{6}{Y}@{}}
\toprule
Planner & Overall & Look & Recall & Time & Alert & Track \\
\midrule
\oursrow Qwen3.8-27B & \res{ib.full.official.h55-base} & \res{ib.full.look.official.h55-base} & \res{ib.full.recall.official.h55-base} & \res{ib.full.time.official.h55-base} & \res{ib.full.alert.official.h55-base} & \res{ib.full.track.official.h55-base} \\
Gemma-4-31B & \res{ib.full.official.h55-s2-gemma} & \res{ib.full.look.official.h55-s2-gemma} & \res{ib.full.recall.official.h55-s2-gemma} & \res{ib.full.time.official.h55-s2-gemma} & \res{ib.full.alert.official.h55-s2-gemma} & \res{ib.full.track.official.h55-s2-gemma} \\
JoyAI-VL-8B & \res{ib.full.official.h55-s2-joyai8b} & \res{ib.full.look.official.h55-s2-joyai8b} & \res{ib.full.recall.official.h55-s2-joyai8b} & \res{ib.full.time.official.h55-s2-joyai8b} & \res{ib.full.alert.official.h55-s2-joyai8b} & \res{ib.full.track.official.h55-s2-joyai8b} \\
Qwen3-VL-8B & \res{ib.full.official.h55-s2-qwen3vl8b} & \res{ib.full.look.official.h55-s2-qwen3vl8b} & \res{ib.full.recall.official.h55-s2-qwen3vl8b} & \res{ib.full.time.official.h55-s2-qwen3vl8b} & \res{ib.full.alert.official.h55-s2-qwen3vl8b} & \res{ib.full.track.official.h55-s2-qwen3vl8b} \\
Qwen3.5-9B & \res{ib.full.official.h55-s2-9b} & \res{ib.full.look.official.h55-s2-9b} & \res{ib.full.recall.official.h55-s2-9b} & \res{ib.full.time.official.h55-s2-9b} & \res{ib.full.alert.official.h55-s2-9b} & \res{ib.full.track.official.h55-s2-9b} \\
\bottomrule
\end{tabularx}
\end{table}

\Cref{tab:supp_planner} replaces the Qwen3.8-27B planner while keeping \sdm fixed. Gemma-4-31B, from a different model family, scores \res{ib.full.official.h55-s2-gemma} on InteractionBench, \fpeval{round((\resv{ipibench.pm.evidence-window.h55-s2-gemma}+\resv{ipibench.ptm.evidence-window.h55-s2-gemma}+\resv{ipibench.irp.evidence-window.h55-s2-gemma})/3,2)} on IPIBench, and \res{liveprobench.full.avg.1fps.system-h55-s2-gemma} on LiveProBench, close to the default planner on all three benchmarks.

\begin{table}[t]
\centering\footnotesize
\caption{\textbf{Supervision variants of the 4B model on all benchmarks.} The vertical rule separates the other benchmarks, including LPB (LiveProBench), from InteractionBench's overall score and Time, Alert, and Track task scores. The last row uses the prefix-label model with the binary monitor of the response-action variant.}
\label{tab:supp_supervision}
\setlength{\tabcolsep}{4pt}
\begin{tabularx}{\linewidth}{@{}l*{6}{Y}|*{4}{Y}@{}}
\toprule
\multicolumn{7}{c|}{} & \multicolumn{4}{c}{InteractionBench} \\
\cmidrule(lr){8-11}
Variant & SDB & Count & OVO & SVC & SB-RT & LPB & Overall & Time & Alert & Track \\
\midrule
\oursrow Prefix labels & \res{sdb.v1.atommean.vt6t50v4b} & \res{sdb.v1.o.a4.exact-acc.vt6t50v4b} & \res{s1.ovo.overall.vt6t50v4b} & \res{s1.svcbench.gpa.vt6t50v4b} & \res{s1.streamingbench.rtvu.vt6t50v4b} & \res{liveprobench.full.avg.1fps.system-h55-s1v-4b} & \res{ib.full.official.h55-s1v-4b} & \res{ib.full.time.official.h55-s1v-4b} & \res{ib.full.alert.official.h55-s1v-4b} & \res{ib.full.track.official.h55-s1v-4b} \\
Single cutoff & \res{sdb.v1.atommean.vt6t50v4bsc} & \res{sdb.v1.o.a4.exact-acc.vt6t50v4bsc} & \res{s1.ovo.overall.vt6t50v4bsc} & \res{s1.svcbench.gpa.vt6t50v4bsc} & \res{s1.streamingbench.rtvu.vt6t50v4bsc} & \res{liveprobench.full.avg.1fps.system-h55-s1v-4bsc} & \res{ib.full.official.h55-s1v-4bsc} & \res{ib.full.time.official.h55-s1v-4bsc} & \res{ib.full.alert.official.h55-s1v-4bsc} & \res{ib.full.track.official.h55-s1v-4bsc} \\
No cannot tell & \res{sdb.v1.atommean.vt6t50v4bnie} & \res{sdb.v1.o.a4.exact-acc.vt6t50v4bnie} & \res{s1.ovo.overall.vt6t50v4bnie} & \res{s1.svcbench.gpa.vt6t50v4bnie} & \res{s1.streamingbench.rtvu.vt6t50v4bnie} & \res{liveprobench.full.avg.1fps.system-h55-s1v-4bnie} & \res{ib.full.official.h55-s1v-4bnie} & \res{ib.full.time.official.h55-s1v-4bnie} & \res{ib.full.alert.official.h55-s1v-4bnie} & \res{ib.full.track.official.h55-s1v-4bnie} \\
Response-action labels & \res{sdb.v1.atommean.vt6t50v4bact} & \res{sdb.v1.o.a4.exact-acc.vt6t50v4bact} & \res{s1.ovo.overall.vt6t50v4bact} & \res{s1.svcbench.gpa.vt6t50v4bact} & \res{s1.streamingbench.rtvu.vt6t50v4bact} & \res{liveprobench.full.avg.1fps.system-h55-s1v-4bact} & \res{ib.full.official.h55-s1v-4bact} & \res{ib.full.time.official.h55-s1v-4bact} & \res{ib.full.alert.official.h55-s1v-4bact} & \res{ib.full.track.official.h55-s1v-4bact} \\
\midrule
Prefix labels, binary monitor & -- & -- & -- & -- & -- & \res{liveprobench.full.avg.1fps.system-h55-s1v-4b-binmon} & \res{ib.full.official.h55-s1v-4b-binmon} & \res{ib.full.time.official.h55-s1v-4b-binmon} & \res{ib.full.alert.official.h55-s1v-4b-binmon} & \res{ib.full.track.official.h55-s1v-4b-binmon} \\
\bottomrule
\end{tabularx}
\end{table}

\Cref{tab:supp_supervision} extends the supervision ablation of \cref{tab:supervision_variants} to all benchmarks. Asking each question at a single cutoff mainly hurts decisions that follow events over time: counting, SVCBench, and the Time, Alert, and Track tasks. StreamingBench real-time accuracy stays at \res{s1.streamingbench.rtvu.vt6t50v4bsc}. Without the cannot-tell labels, OVO-Bench drops because of its HLD subset, which tests abstention (\res{s1.ovo.hld.acc.vt6t50v4b} against \res{s1.ovo.hld.acc.vt6t50v4bnie}). The response-action variant predicts whether to respond, so it runs with a single binary monitor. With the same binary monitor, prefix labels raise Alert from \res{ib.full.alert.official.h55-s1v-4bact} to \res{ib.full.alert.official.h55-s1v-4b-binmon} and LiveProBench from \res{liveprobench.full.avg.1fps.system-h55-s1v-4bact} to \res{liveprobench.full.avg.1fps.system-h55-s1v-4b-binmon}.

\subsection{Threshold, Candidate Count, and Event Precision}
\label{sec:supp_results_tau}
\label{sec:supp_sensitivity}

\begin{table}[t]
\begin{minipage}[t]{0.48\linewidth}
\centering\footnotesize
\caption{\textbf{InteractionBench threshold replay.} Native uses each monitor's compiled confirmation count; $K$ sets one count for all monitors. The IB block reports overall scores; Neg. counts items with speech among 69 negative items.}
\label{tab:ib_threshold}
\setlength{\tabcolsep}{2.5pt}
\begin{tabular}{@{}c*{4}{r}@{\hspace{6pt}}*{3}{r}@{}}
\toprule
& \multicolumn{4}{c}{IB} & \multicolumn{3}{c}{Neg.\ with speech} \\
\cmidrule(lr){2-5}\cmidrule(l){6-8}
$\tau$ & native & $K{=}1$ & $K{=}2$ & $K{=}3$ & native & $K{=}2$ & $K{=}3$ \\
\midrule
0.55 & 56.80 & 57.29 & 56.09 & 53.05 & 28 & 25 & 18 \\
0.60 & 56.84 & 57.51 & 55.03 & 51.91 & 27 & 23 & 16 \\
0.65 & 56.20 & 56.59 & 54.81 & 51.79 & 25 & 17 & 11 \\
0.70 & 55.83 & 56.27 & 54.77 & 51.26 & 23 & 12 & 8 \\
0.75 & 55.37 & 55.91 & 53.57 & 50.24 & 17 & 11 & 8 \\
0.80 & 54.37 & 55.20 & 52.09 & 49.69 & 14 & 9 & 5 \\
0.85 & 52.69 & 53.30 & 51.23 & 48.99 & 9 & 6 & 3 \\
\bottomrule
\end{tabular}
\end{minipage}\hfill
\begin{minipage}[t]{0.48\linewidth}
\centering\footnotesize
\caption{\textbf{IPIBench threshold sweep.} PM, PTM, and IRP are task-family scores; Mean is their unweighted average. Main uses the configuration of \cref{tab:main}, which lowers thresholds above 0.55 to 0.55; other rows set every target threshold to $\tau$.}
\label{tab:ipi_threshold}
\begin{tabular}{@{}crrrr@{}}
\toprule
$\tau$ & PM & PTM & IRP & Mean \\
\midrule
\oursrow Main & \IPIWindow & \fpeval{round(\IPIMainVal,2)} \\
\midrule
\BackfillIPITauRows
\bottomrule
\end{tabular}
\end{minipage}
\end{table}

\begin{wrapfigure}{r}{0.45\textwidth}
\vspace{-6pt}
\centering\includegraphics[width=\linewidth]{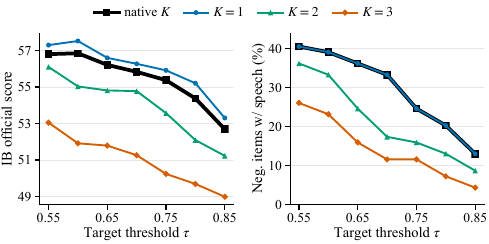}
\caption{\textbf{Threshold and confirmation sensitivity on InteractionBench.} Fixed-reading replay; $K$ is the required number of consecutive accepted target readings.}
\label{fig:h55_sensitivity}
\vspace{-4pt}
\end{wrapfigure}

\Cref{fig:h55_sensitivity,tab:ib_threshold} replay the recorded InteractionBench readings with other thresholds $\tau$ and confirmation counts $K$. Raising $\tau$ from 0.55 to 0.85 lowers the IB score from 56.8 to 52.7 as event coverage falls from 36.9\% to 17.1\% and negative items with speech fall from 28 to 9. \Cref{tab:ipi_threshold} reruns IPIBench at seven thresholds and shows the same trend: the score falls from \fpeval{round(\IPIMainVal,2)} in the main configuration to \res{ipibench.mean3.evidence-window.h55-tau85} when every target threshold is 0.85. A quieter operating point therefore scores lower on both benchmarks.

\wrapneed{0.25}
With more candidates, \sdm accepts fewer readings instead of accepting more wrong ones. As $|C|$ grows from 2 to 8, the share of readings that pass $\tau$ falls from .960 to .705, and the accuracy of accepted readings falls from .878 to .635, against chance levels of .50 and .13.

At matched load, \sdharness and long-history polling cover the same share of annotated Alert and Track events (38.6\% and 38.7\%). Polling speaks 3.4 times as often on positive items (5,562 against 1,659 utterances). As a result, \roundone{\resv{ib.events.precision.h55-matched12}}\% of \sdharness utterances match an event, against \roundone{\resv{ib.events.precision.long-poll}}\% for polling.

\subsection{Frame Rate and Cache Length}
\label{sec:supp_results_fps}
\label{sec:supp_fps}

\begin{table}[t]
\begin{minipage}[t]{0.48\linewidth}
\centering\footnotesize
\caption{\textbf{\sdm alone at different frame rates.} IB-MCQ is accuracy on 688 closed InteractionBench questions.}
\label{tab:fps}
\begin{tabular}{@{}crrr@{}}
\toprule
fps & OVO-Bench & StreamingB.\ RT & IB-MCQ \\
\midrule
\BackfillFPSRows
\bottomrule
\end{tabular}
\end{minipage}\hfill
\begin{minipage}[t]{0.48\linewidth}
\centering\footnotesize
\caption{\textbf{Cache segment length.} IB $\Delta$ gives score-point changes from 256 frames on the 78 longer InteractionBench items; RIVER reports absolute multiple-choice scores.}
\label{tab:supp_seg}
\begin{tabular}{@{}lcc@{}}
\toprule
Segment (frames) & IB $\Delta$ & RIVER \\
\midrule
\oursrow 256 & -- & \res{river.mcq-mean.acc.h55-seg256.long} \\
512 & $-0.80$ & \res{river.mcq-mean.acc.h55-seg512.long} \\
1024 & $+\fpeval{round(\resv{ib.paired.delta.official.h55-seg1024-vs-hard.len-gt256},2)}$ & \res{river.mcq-mean.acc.h55-seg1024.long} \\
\midrule
256, second run & $+$\res{ib.paired.delta.official.h55-seg256-hard-r2-vs-r1.len-gt256} & \res{river.mcq-mean.acc.h55-rep2} \\
\bottomrule
\end{tabular}
\end{minipage}
\end{table}

A higher frame rate improves \sdharness when the decision model keeps up with it: at 2\,fps with one stream per GPU it scores \fpeval{round(\resv{ib.full.official.h55-fps2-1lane},2)}, $+\fpeval{round(\resv{ib.paired.delta.official.h55-fps2-1lane-vs-h55-base},2)}$ [$\fpeval{round(\resv{ib.paired.ci95-lo.official.h55-fps2-1lane-vs-h55-base},2)}$, \fpeval{round(\resv{ib.paired.ci95-hi.official.h55-fps2-1lane-vs-h55-base},2)}] over 1\,fps. At the default load of six streams per GPU, 2\,fps fills the queue and 28.7\% of frames are skipped, which lowers the score to \res{ib.full.official.h55-fps2}; with three streams per GPU the score recovers to \fpeval{round(\resv{ib.full.official.h55-fps2-lowload},2)}. At 0.5\,fps the score is \res{ib.full.official.h55-fps0p5}. Used alone, \sdm changes little between 0.5 and 4\,fps (\cref{tab:fps}).

Within a segment, reading the cached history matters mainly for questions about earlier events: restricting \sdm to the latest 16 frames lowers IB Recall from \res{ib.full.recall.official.h55-ml12} to \res{ib.full.recall.official.h55-s1-vt6t50-stateless}, while tasks about the current moment change little (\cref{tab:ablation}). Longer cache segments leave the scores within run-to-run variation (\cref{tab:supp_seg}). On the 78 InteractionBench items longer than 256 frames, segments of 512 and 1024 frames change the score by $-0.80$ and $+\fpeval{round(\resv{ib.paired.delta.official.h55-seg1024-vs-hard.len-gt256},2)}$ points relative to 256 frames, while two runs of the 256-frame setting differ by \res{ib.paired.delta.official.h55-seg256-hard-r2-vs-r1.len-gt256}. On RIVER, the three lengths score \res{river.mcq-mean.acc.h55-seg256.long}, \res{river.mcq-mean.acc.h55-seg512.long}, and \res{river.mcq-mean.acc.h55-seg1024.long}, and a repeated 256-frame run scores \res{river.mcq-mean.acc.h55-rep2}. The cost stays nearly constant: GPU busy time remains about 10.2 GPU-seconds per stream-minute, and the prefix-cache hit rate stays between 98.6\% and 99.2\%. Streams of at most 256 frames receive identical inputs under all three lengths.

\wrapneed{0.18}
\subsection{Cost and Concurrency}
\label{sec:supp_results_cost}

\begin{wraptable}{r}{0.50\textwidth}
\vspace{-6pt}
\centering\footnotesize
\caption{\textbf{GPU-seconds per stream-minute} for $N$ concurrent requests, and requests one GPU serves in real time.}
\label{tab:supp_cost}
\label{tab:ib_cost}
\setlength{\tabcolsep}{2pt}
\resizebox{\linewidth}{!}{%
\begin{tabular}{@{}lcccc@{}}
\toprule
& \multicolumn{2}{c}{$N{=}1$} & $N{=}8$ & Real-time $N$ \\
\cmidrule(lr){2-3}\cmidrule(lr){4-4}\cmidrule(l){5-5}
History (min) & 1 & 30 & 30 & 30 \\
\midrule
\oursrow \sdm, prefix cache & \res{cost.sd35-seg256.gpus-per-min.n1.h1} & \res{cost.sd35-seg256.gpus-per-min.n1.h30} & \res{cost.sd35-seg256.gpus-per-min.n8.h30} & \fpeval{round(\resv{cost.sd35-seg256.max-realtime-n.h30},0)} \\
\sdm, no prefix cache & \res{cost.sd35-noprefix.gpus-per-min.n1.h1} & \res{cost.sd35-noprefix.gpus-per-min.n1.h30} & \res{cost.sd35-noprefix.gpus-per-min.n8.h30} & 0 \\
Polling, 27B planner & \res{cost.poll27b.gpus-per-min.n1.h1} & \res{cost.poll27b.gpus-per-min.n1.h30} & \res{cost.poll27b.gpus-per-min.n8.h30} & \fpeval{round(\resv{cost.poll27b.max-realtime-n.h30},0)} \\
\bottomrule
\end{tabular}%
}
\vspace{-4pt}
\end{wraptable}
\Cref{tab:supp_cost} measures GPU time per stream-minute on one H200 for $N$ concurrent requests over histories of 1 and 30 minutes. The 30-minute stream runs in 256-frame segments. With prefix caching, a single request costs \res{cost.sd35-seg256.gpus-per-min.n1.h1} GPU-seconds per stream-minute at one minute of history and \res{cost.sd35-seg256.gpus-per-min.n1.h30} at thirty minutes; without it, the cost at thirty minutes rises to \res{cost.sd35-noprefix.gpus-per-min.n1.h30}. At thirty minutes, one GPU serves \fpeval{round(\resv{cost.sd35-seg256.max-realtime-n.h30},0)} requests in real time with prefix caching, against \fpeval{round(\resv{cost.poll27b.max-realtime-n.h30},0)} for polling the 27B planner and none without prefix caching. At thirty minutes, prefix caching lowers the cost by a factor of \fpeval{round(\resv{cost.sd35-noprefix.gpus-per-min.n1.h30}/\resv{cost.sd35-seg256.gpus-per-min.n1.h30},0)} for one request and \fpeval{round(\resv{cost.sd35-noprefix.gpus-per-min.n8.h30}/\resv{cost.sd35-seg256.gpus-per-min.n8.h30},0)} for eight. The real-time counts are measured on one GPU serving all $N$ requests, as each decision GPU does in the InteractionBench runs (\cref{sec:supp_protocol_clock}).

Running a request alongside others does not change its decisions beyond run-to-run noise. Two of three request groups show no change. In the third, \fpeval{round(\resv{cost.iso.decision-changes.pooled},0)} of 2,400 decisions change when the request runs with two others, and \fpeval{round(\resv{cost.iso.decision-changes.alone-repeat.pooled},0)} change when it is simply run again alone.

\subsection{Rule Reuse and Oracle Replay}
\label{sec:supp_results_oracle}
\label{sec:supp_oracle}

\Cref{tab:rule_reuse} compares one shared trajectory with separate compilation, which also changes the question text and the installation time. To separate these factors, we run the three requests of each triple separately with the same question text and the same start time. The readings of separate and shared runs agree on \fpeval{round(100*\resv{rulereuse.controlled.agree.rerun321},2)}\% of cutoffs, and all six metrics differ by at most .02 with 95\% intervals that include zero. Separate execution uses \res{rulereuse.controlled.calls.rerun321.separate} model calls per request, against \res{rulereuse.count.calls.sd35-shared} for the shared trajectory.

\begin{table}[t]
\centering\footnotesize
\caption{\textbf{Cumulative oracle replay on InteractionBench.} Each stage adds one intervention to the previous stage.}
\label{tab:oracle}
\begin{tabularx}{\linewidth}{@{}l>{\raggedright\arraybackslash}Xr@{}}
\toprule
Stage & Intervention & Overall \\
\midrule
\BackfillOracleRows
\bottomrule
\end{tabularx}
\end{table}

\begin{figure}[t]
\centering\includegraphics[width=\linewidth]{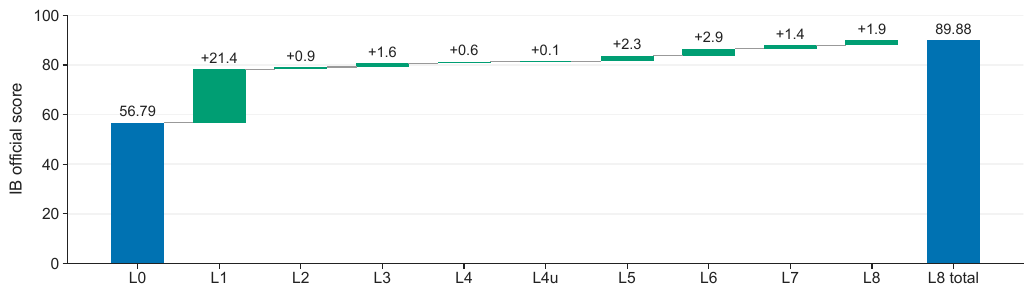}
\caption{\textbf{Ordered oracle interventions on InteractionBench.} Stages are defined in \cref{tab:oracle}.}
\label{fig:oracle_waterfall}
\end{figure}

\Cref{fig:oracle_waterfall,tab:oracle} show the oracle replay. Replacing \sdm readings with annotation-derived answers at recorded ticks, with plans and installation times fixed, raises the score from \res{ib.full.official.h55-base} to \roundone{\resv{ib.oracle.official.h55-l1}}. Later stages change compilation, program structure, and delivery, reaching 89.88 with answers at annotated times.

\section{Related Work, Limitations, and Broader Impact}
\label{sec:supp_impact}

\subsection{Comparison with Closest Methods}
\label{sec:supp_impact_related}

\Cref{tab:supp_related} compares \sdharness with the methods closest to it. VideoJev returns candidate scores at query times but specifies no rule for when to respond~\cite{zhu2026videojev}. Em-Garde and PACE also derive visual checks from a request: Em-Garde triggers when an embedding of recent frames matches a query-derived condition~\cite{zheng2026emgarde}, and PACE verifies events and records them in a ledger for deduplication and counting~\cite{pace2026}. OneStreamer and other trigger models predict control tokens that combine recognition with the reporting decision~\cite{zeng2026onestreamer}. \sdharness asks closed questions, receives a probability for every candidate, and leaves the reporting decision to explicit rules. The planner's role is close to program-generating visual reasoners such as VisProg and ViperGPT, which compile a query into calls to vision modules~\cite{gupta2023visprog,suris2023vipergpt}; here the program runs continuously over a stream, and its modules are typed decisions.

Other streaming models learn response timing from interleaved data or reinforcement learning~\cite{ding2025streammind,yang2025livestar,chen2025livecc,liu2026thinkstream,li2026streampro,huang2026wti,du2026liveopsd,ranasinghe2026bliplive,li2026alive,xie2026streamov}, or keep long-term memories of the stream~\cite{zhang2025flashvstream,gong2026grove,yao2026streamingharness}. Proactive interaction is also evaluated by P3IBench, ESTP-Bench, and Omni-InteractScope~\cite{cui2026p3ibench,zhang2025eyeswideopen,yan2026omniinteractscope} and surveyed in~\cite{yang2026onlineinteractors}.

\begin{table}[t]
\centering\scriptsize
\caption{\textbf{Closest methods.}}
\label{tab:supp_related}
\setlength{\tabcolsep}{2pt}
\begin{tabularx}{\linewidth}{@{}l>{\raggedright\arraybackslash}X>{\raggedright\arraybackslash}X>{\raggedright\arraybackslash}X@{}}
\toprule
Method & Per-step output & When to respond & Shared across requests \\
\midrule
VideoJev & Candidate scores at query times & Not specified & Encoded video context across questions \\
Em-Garde & Embedding match to query-derived conditions & Trigger on match & -- \\
PACE & Verified event occurrences & Ledger rules for deduplication and counting & -- \\
OneStreamer & Control tokens and text & Learned control token & -- \\
\midrule
\oursrow \sdharness & Candidate probabilities over the observed prefix & Explicit rules compiled per request & Video cache across requests; one question serves several rules \\
\bottomrule
\end{tabularx}
\end{table}

\subsection{Limitations}
\label{sec:supp_impact_limits}

\sdm reads only video, so requests that depend on speech or other sounds are outside its scope. The planner compiles a fixed set of program forms, and requests outside them are served by a host monitor. At the default 1\,fps, two short events less than a second apart can fall on the same frame. The decision model reads one cache segment at a time, with earlier observations retrieved through the planner; longer segments are evaluated in \cref{sec:supp_results_fps}.

\subsection{Broader Impact}
\label{sec:supp_impact_broader}

\sdharness is intended for monitoring and assistance that the user has authorized. Deployments should disclose that video is being processed, restrict access to the stored video cache and request state, and follow the license and retention terms of each source dataset. Responses from publication rules are logged with their supporting readings and rule, so users can trace why they were issued.

\FloatBarrier
\section{Qualitative Examples}
\label{sec:supp_cases}
\label{sec:supp_joyai_cases}

Frames: Perception Test (CC BY 4.0), EPIC-KITCHENS-100~\cite{damen2022epic} (CC BY-NC 4.0), Charades~\cite{sigurdsson2016charades} (research use).

\subsection{StreamD-Bench}
\label{sec:supp_cases_sdb}

\begin{figure}[p]
\vspace*{0pt}
\begin{minipage}{\textwidth}
\centering
\parbox[c][0.44\textheight][c]{\textwidth}{\centering\includegraphics[width=\textwidth,height=0.44\textheight,keepaspectratio]{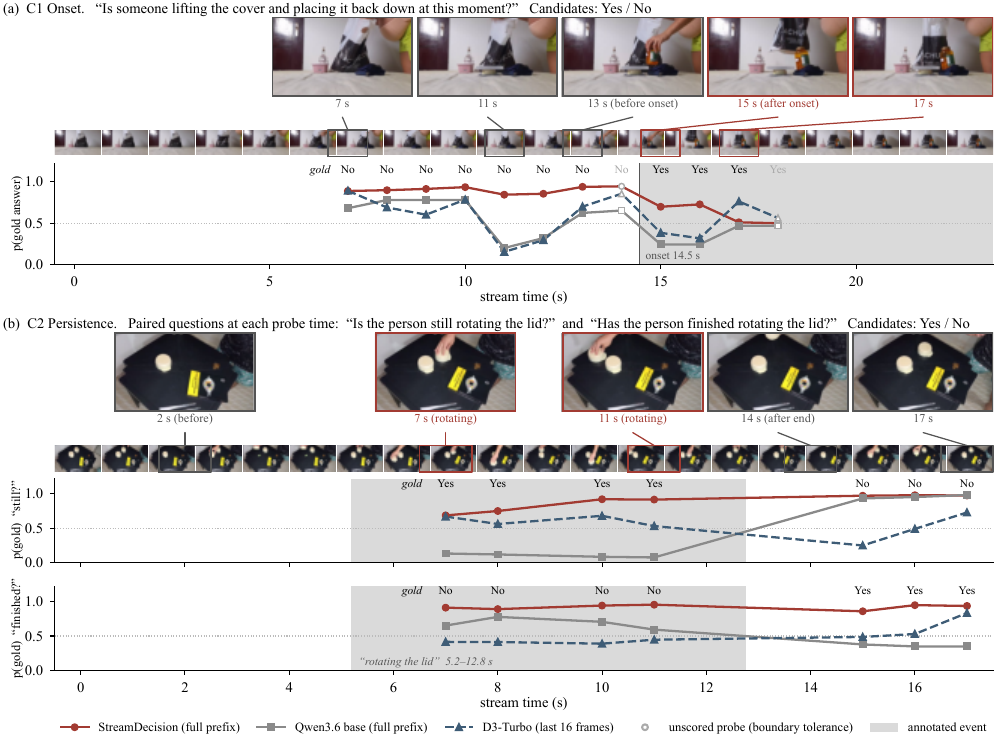}}
\captionof{figure}{\textbf{Onset and persistence.} (a) C1: the action starts at 14.5\,s. (b) C2: the paired questions ``still'' and ``finished'' are asked at each probe time. Hollow markers and grey labels are unscored probes inside the boundary tolerance.}
\label{fig:supp_sdb_c1c2}
\end{minipage}
\vfill
\begin{minipage}{\textwidth}
\centering
\parbox[c][0.44\textheight][c]{\textwidth}{\centering\includegraphics[width=\textwidth,height=0.44\textheight,keepaspectratio]{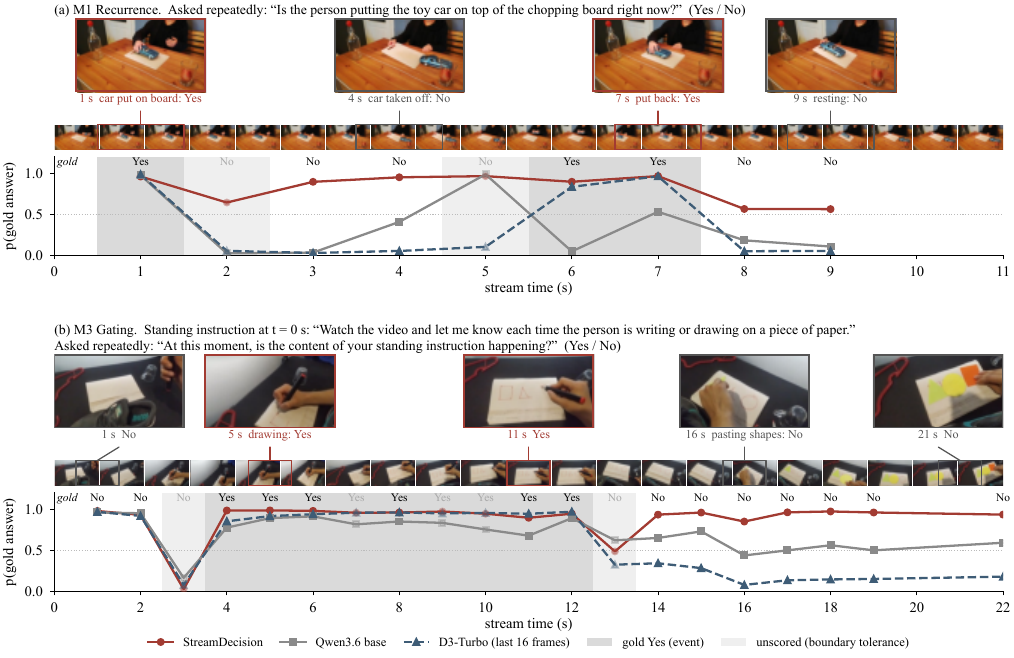}}
\captionof{figure}{\textbf{Recurrence and gating.} (a) M1: the same question is asked every second. (b) M3: the question refers to a standing instruction given at 0\,s. Event bands are derived from the per-second gold labels.}
\label{fig:supp_sdb_m1m3}
\end{minipage}
\vfill
\end{figure}

\begin{figure}[p]
\vspace*{0pt}
\begin{minipage}{\textwidth}
\centering
\parbox[c][0.44\textheight][c]{\textwidth}{\centering\includegraphics[width=\textwidth,height=0.44\textheight,keepaspectratio]{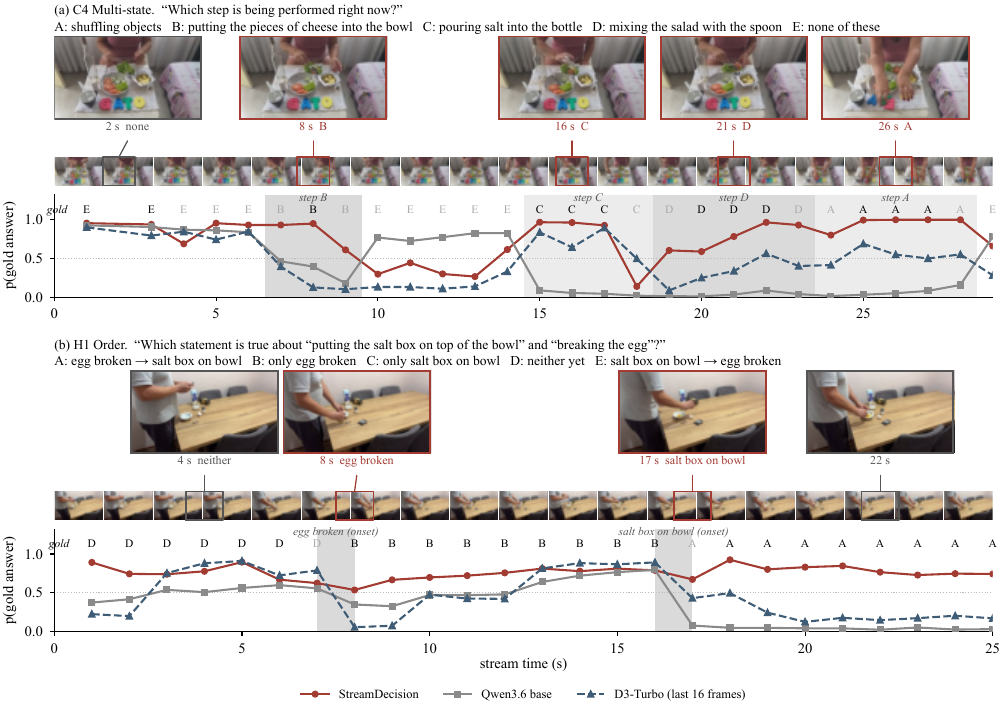}}
\captionof{figure}{\textbf{Multi-state and order.} (a) C4: steps A--D and ``none''. (b) H1: the gold answer changes after each of the two events. Bands are derived from the gold labels.}
\label{fig:supp_sdb_c4h1}
\end{minipage}
\vfill
\begin{minipage}{\textwidth}
\centering
\parbox[c][0.44\textheight][c]{\textwidth}{\centering\includegraphics[width=\textwidth,height=0.44\textheight,keepaspectratio]{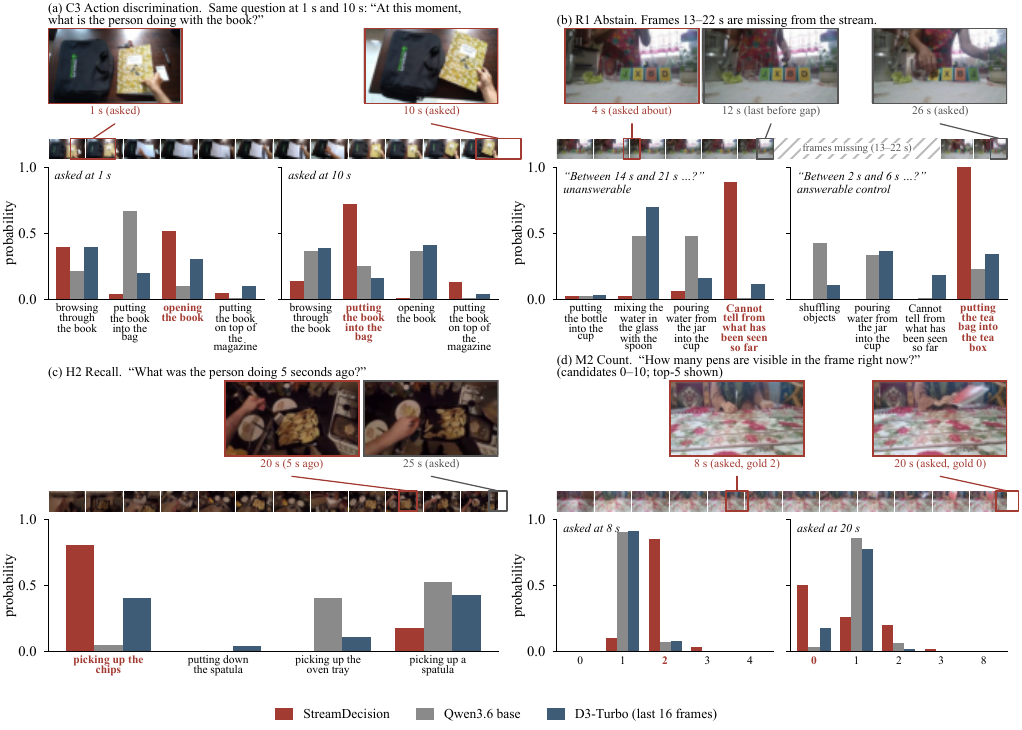}}
\captionof{figure}{\textbf{Single-probe tasks.} (a) C3: the same question at two times. (b) R1: frames 13--22\,s are removed from the stream. (c) H2: recall of an earlier action. (d) M2: counting; the five most probable counts are shown.}
\label{fig:supp_sdb_single}
\end{minipage}
\vfill
\end{figure}

\Cref{fig:supp_sdb_c1c2,fig:supp_sdb_m1m3,fig:supp_sdb_c4h1,fig:supp_sdb_single} show \sdbench streams from each task group. Each figure plots the probability that \sdm, its Qwen3.6 base, and D3-Turbo assign to the gold answer at every query time. The frame strip above the plot covers the same time axis, and the enlarged frames mark the moments named in the labels. \sdm stays on the gold answer as the event state changes: it tracks onset and persistence (\cref{fig:supp_sdb_c1c2}), recurrence and a standing instruction (\cref{fig:supp_sdb_m1m3}), and a sequence of steps and the order of two events (\cref{fig:supp_sdb_c4h1}). The two baselines drop at the same points, most often right after the state changes. \Cref{fig:supp_sdb_single} shows tasks with one or two probes. In R1, the frames the question asks about are missing from the stream; \sdm answers ``cannot tell'', while both baselines pick a content option. On the control question at the same moment, \sdm answers correctly.

\subsection{One Question, Several Rules}
\label{sec:supp_cases_rules}

\Cref{fig:supp_rulereuse} shows two streams from \cref{tab:rule_reuse} in which an event occurs three times. A single \sdm trajectory serves the first, each, and count requests. On the book stream, it responds once per occurrence and counts 1, 2, 3. OneStreamer gives the same result on this stream, JoyAI responds 19 times, and polling the planner reports a count that goes up and down. On the toy stream, OneStreamer counts to 7; JoyAI and polling respond to distractors at 9\,s and 12\,s.

\subsection{Interaction}
\label{sec:supp_cases_interaction}

\begin{figure}[p]
\vspace*{0pt}
\begin{minipage}{\textwidth}
\centering
\parbox[c][0.53\textheight][c]{\textwidth}{\centering\includegraphics[width=\textwidth,height=0.53\textheight,keepaspectratio]{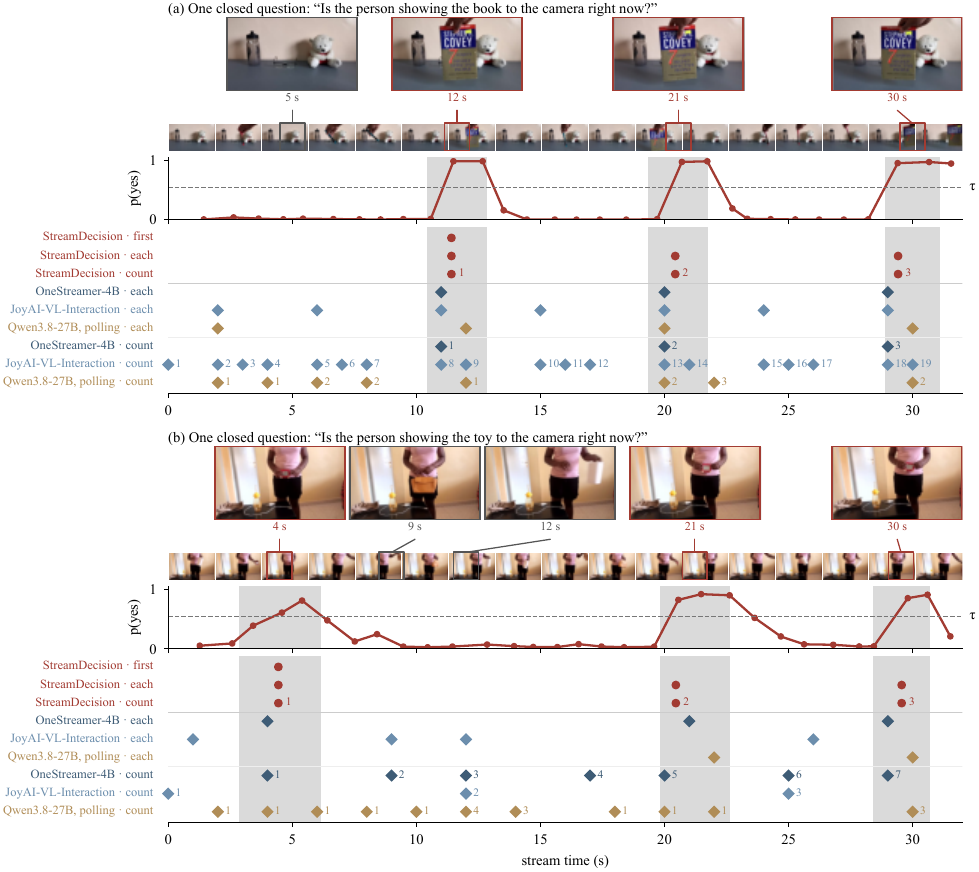}}
\captionof{figure}{\textbf{One question, several rules.} (a) Book stream. (b) Toy stream. Rows show the response times of each request type; numbers are the reported counts. Grey bands are annotated occurrences.}
\label{fig:supp_rulereuse}
\end{minipage}
\vfill
\begin{minipage}{\textwidth}
\centering
\includegraphics[width=\textwidth]{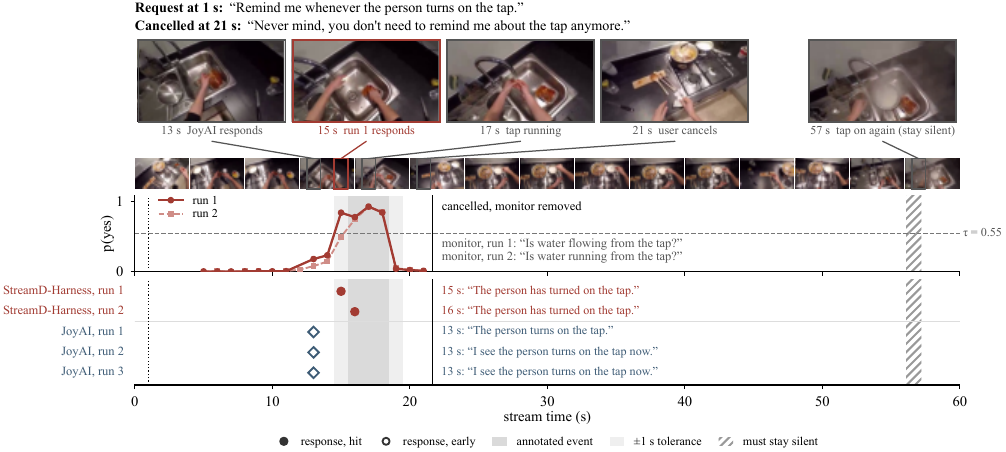}
\captionof{figure}{\textbf{A cancelled reminder.} Filled markers are responses within the $\pm1$\,s tolerance; hollow markers are early responses. The hatched region marks the event that must not be reported after the cancellation.}
\label{fig:supp_cancel}
\end{minipage}
\vfill
\end{figure}

\Cref{fig:supp_cancel} shows a request that the user cancels. \sdharness reports the tap at 15\,s and 16\,s in its two runs, inside the annotated event. The two runs compile differently worded monitors (``Is water flowing from the tap?'' and ``Is water running from the tap?'') and respond within one second of each other. After the cancellation at 21\,s, the monitor is removed, and the system stays silent when the tap is turned on again at 57\,s. All three JoyAI runs respond at 13\,s, before the tap is turned on.

\subsection{Failure Cases}
\label{sec:supp_cases_failures}

\begin{figure}[p]
\vspace*{0pt}
\begin{minipage}{\textwidth}
\centering
\includegraphics[width=\textwidth]{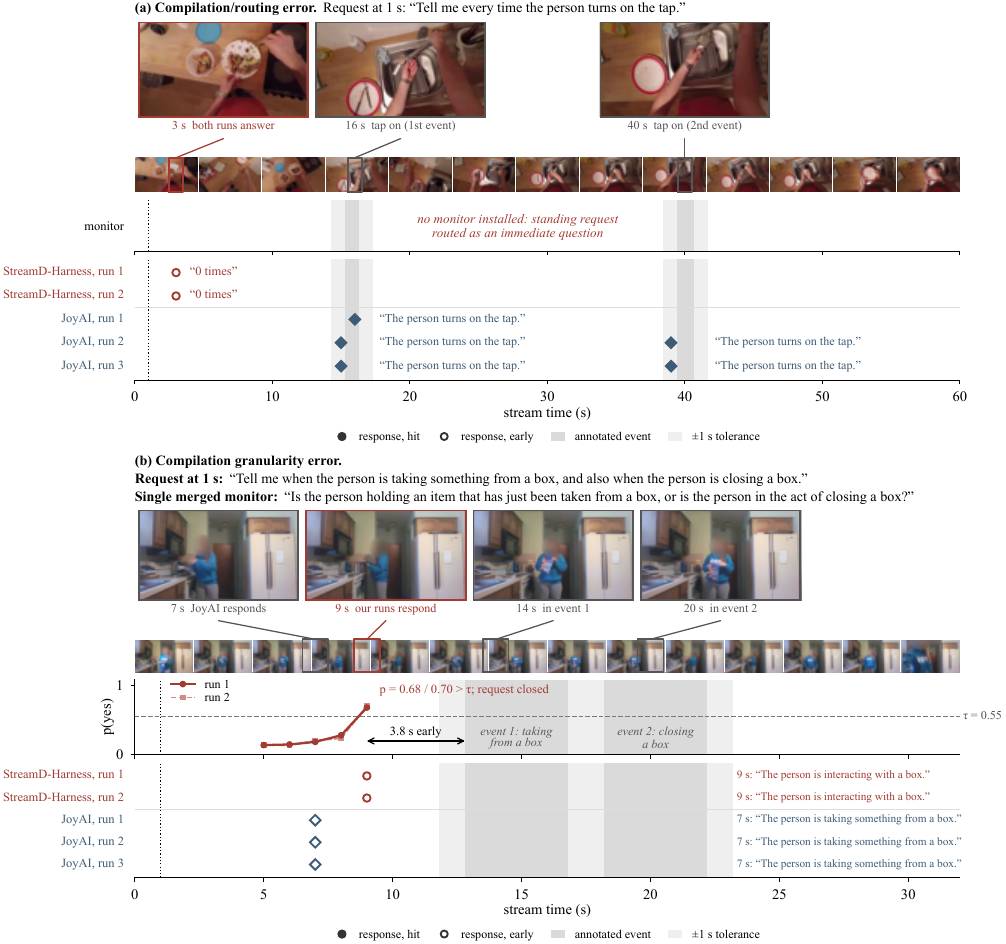}
\captionof{figure}{\textbf{Failure cases.} (a) Routing error. (b) Compilation granularity error with an early trigger. Faces are blurred.}
\label{fig:supp_failures}
\end{minipage}
\end{figure}

\Cref{fig:supp_failures} shows two failures of \sdharness. In (a), the planner treats the standing request ``tell me every time the person turns on the tap'' as an immediate counting question and answers ``0 times'' at 3\,s, so no monitor is installed and both tap events are missed. JoyAI reports both events in two of its three runs and the first event in the third. In (b), the planner merges a compound request into one monitor question, and the reading crosses $\tau$ at 9\,s, before either event. Because the request asks for one response, it closes after this early response, and both events are missed. JoyAI also responds early in all three runs.

\clearpage

\clearpage

\end{document}